%% file: main.tex
\RequirePackage{fix-cm}
\documentclass{nexus-preprint}
\usepackage{amsmath,amssymb,amsthm,mathtools,bm}
\usepackage{booktabs,tabularx,array,longtable,enumitem,placeins}
\newcommand{\tablestyle}{\renewcommand{\arraystretch}{1.12}\setlength{\tabcolsep}{4.5pt}}
\newcolumntype{Y}{>{\raggedright\arraybackslash}X}
\newtheorem{theorem}{Theorem}[section]
\newtheorem{proposition}[theorem]{Proposition}

\theoremstyle{definition}

\newcommand{\keyterm}[1]{\textcolor{NexusBlue}{\textbf{#1}}}
\newcommand{\R}{\mathbb R}
\newcommand{\diag}{\operatorname{diag}}
\newcommand{\polar}{\mathcal P}
\newcommand{\KL}{\operatorname{KL}}
\newcommand{\norm}[1]{\left\lVert#1\right\rVert}
\newcommand{\inner}[2]{\left\langle#1,#2\right\rangle}

\input{authors}
\begin{document}
\maketitle
\input{paper}

\input{references}
\clearpage
\appendix
\input{appendix}
\end{document}

%% file: authors.tex
\title{Same Function, Different Dynamics:\\Understanding Muon’s Response to Reparameterization}
\newcommand{\profile}[3]{\person{\href{https://openreview.net/profile?id=\string~#2}{\textcolor{black}{#1}}}{#3}}
\author{%
  \profile{Zixiang Ni}{Zixiang_Ni1}{1,2}, \profile{Weijie Ren}{Weijie_Ren2}{3}, \profile{Yang Liu}{Yang_Liu104}{1,4}, \profile{Haoxuan Jia}{Haoxuan_Jia1}{1,5}, \profile{Yingguang Yang}{Yingguang_Yang1}{1,4},\\
  \profile{Yancheng Chen}{Yancheng_Chen1}{1,6}, \profile{Renjie Cao}{Renjie_Cao1}{7}, \profile{Dezhen Lu}{Dezhen_Lu1}{8}, \profile{Chongyang Zhang}{Chongyang_Zhang3}{9},\\
  \profile{Hao Zheng}{Hao_Zheng37}{9}, \profile{Xu Kefu}{Xu_Kefu1}{4}, \profile{Congjing Ran}{Congjing_Ran1}{10}, \profile{Bin Chong}{Bin_Chong1}{\textdagger,1,4}%
}
\affiliations{%
  \institution{1}{Nexus Lab}\quad \institution{2}{Xi'an Jiaotong University}\quad \institution{3}{Zhejiang University}\quad \institution{4}{Peking University}\\
  \institution{5}{Nanyang Technological University}\quad \institution{6}{University of the Chinese Academy of Sciences}\\
  \institution{7}{Georgia Institute of Technology}\quad \institution{8}{Eberhard-Karls-Universität Tübingen}\\
  \institution{9}{Fullive Innovation (Beijing) AI Technology Co., Ltd.}\quad \institution{10}{Wuhan University}%
}
\authornotes{\textsuperscript{\textdagger}Corresponding author.}
\correspondence{Bin Chong (\href{mailto:chongbin@pku.edu.cn}{chongbin@pku.edu.cn})}
\institutionlogos{%
  \includegraphics[height=25.5bp]{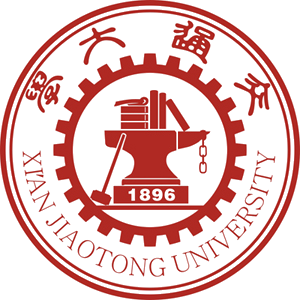}\hspace{5.5bp}%
  \includegraphics[height=25.5bp,trim=8bp 8bp 8bp 8bp,clip]{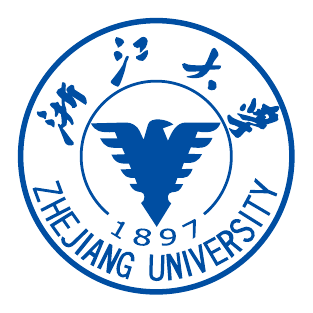}\hspace{5.5bp}%
  \includegraphics[height=25.5bp]{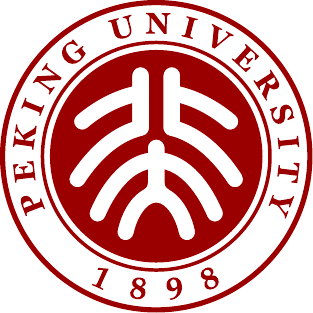}\hspace{5.5bp}%
  \includegraphics[height=25.5bp]{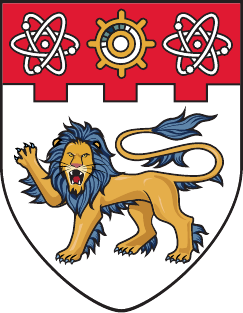}\hspace{5.5bp}%
  \includegraphics[height=25.5bp,trim=0bp 8bp 580bp 5bp,clip]{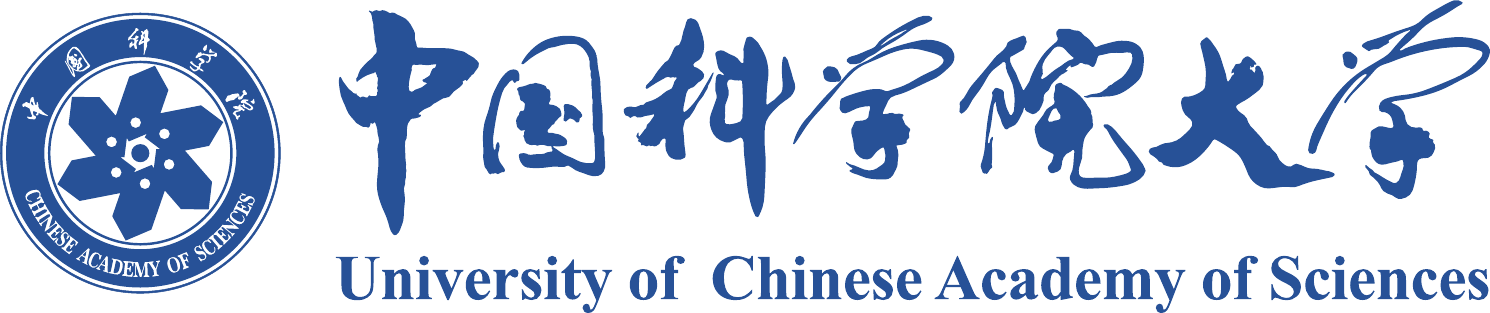}\hspace{5.5bp}%
  \includegraphics[height=25.5bp]{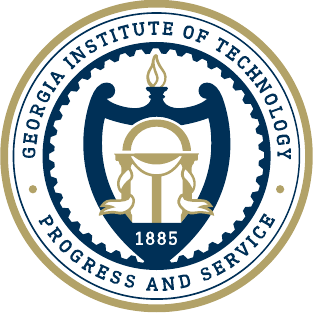}\hspace{5.5bp}%
  \includegraphics[height=25.5bp,trim=481bp 10bp 22bp 10bp,clip]{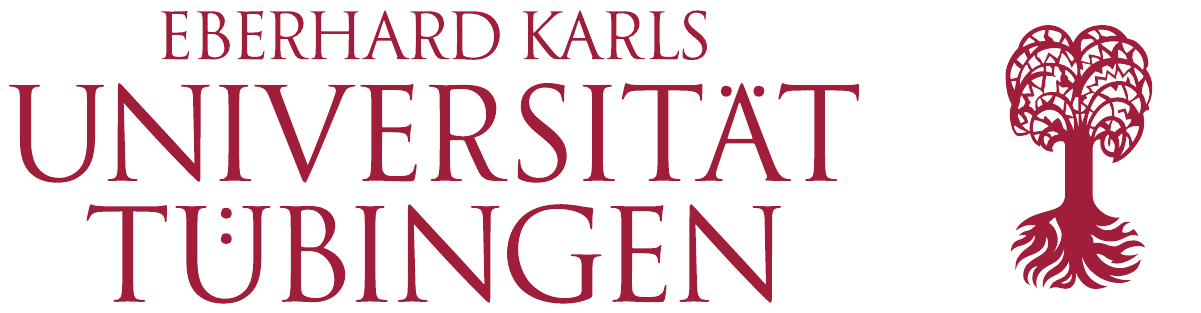}\hspace{5.5bp}%
  \includegraphics[height=25.5bp]{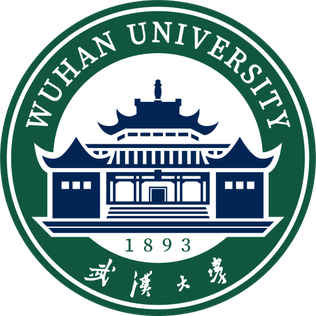}%
}
\hypersetup{
  pdftitle={Same Function, Different Dynamics: Understanding Muon’s Response to Reparameterization},
  pdfauthor={Zixiang Ni, Weijie Ren, Yang Liu, Haoxuan Jia, Yingguang Yang, Yancheng Chen, Renjie Cao, Dezhen Lu, Chongyang Zhang, Hao Zheng, Xu Kefu, Congjing Ran, Bin Chong}
}

%% file: paper.tex
\begin{abstract}
Understanding how parameter representation affects learning is important for optimizer design. Function-preserving reparameterizations reveal this dependence, but update differences alone do not explain how update geometry and optimizer history shape subsequent predictions. To investigate this connection, we develop Local Intervention-Based Response Analysis (Libra), a state-resolved framework for studying Muon's response to reciprocal channel scaling in SwiGLU language models. With consistently transported optimizer state, we show that the response to uniform scaling follows update homogeneity. After scale compensation, we decompose the derivative difference between exact-polar and finite Newton--Schulz updates into normal, amplitude, and off-diagonal components and connect these mechanisms to predictive changes through full-state propagation of original-rule update defects and Jacobian/Fisher readouts. In experiments on 106.57M-parameter language models, off-diagonal response dominates the derivative difference between five-step Newton--Schulz and exact-polar updates, accounting for $65.3$--$82.1\%$ of the difference energy in the tested random directions. After observable projection, the normal component is strongly suppressed, whereas both amplitude and off-diagonal responses contribute substantially to predictive differences. Independent experiments validate uncalibrated one- and four-step predictions with transported optimizer state. At the largest tested probe budget, retaining direction information roughly halves the one-step relative Kullback--Leibler (KL) error of calibrated magnitude-only predictions. Retained-state measurements reveal how memory and update responses reinforce or cancel each other. These findings characterize how update geometry and optimizer history jointly shape local, short-horizon predictive responses. Our code is publicly available at \url{https://github.com/Camellia86/Libra}.
\end{abstract}

\section{Introduction}
\label{sec:intro}

Different parameter settings can represent the same network function yet lead to different subsequent optimization trajectories. Understanding this dependence matters for optimizer design: rescaling-invariant updates and function-preserving weight balancing seek to control how parameter representation affects learning \citep{neyshabur2015path,saul2023weight}. Symmetry teleportation uses this freedom to improve optimization \citep{zhao2022teleportation,zhao2024improving}. Function-preserving interventions isolate \keyterm{representation dependence} by holding initial predictions fixed. However, uniform-scaling responses may merely reflect update homogeneity shared across optimizers, and equal-magnitude update defects can still induce distinct predictive changes. Because endpoint KL measures only the net outcome without resolving its dependence on update direction or optimizer history, a useful diagnostic must disentangle these factors and link them directly to predictions.

\begin{figure}[htbp]
  \centering
  \includegraphics[width=\linewidth]{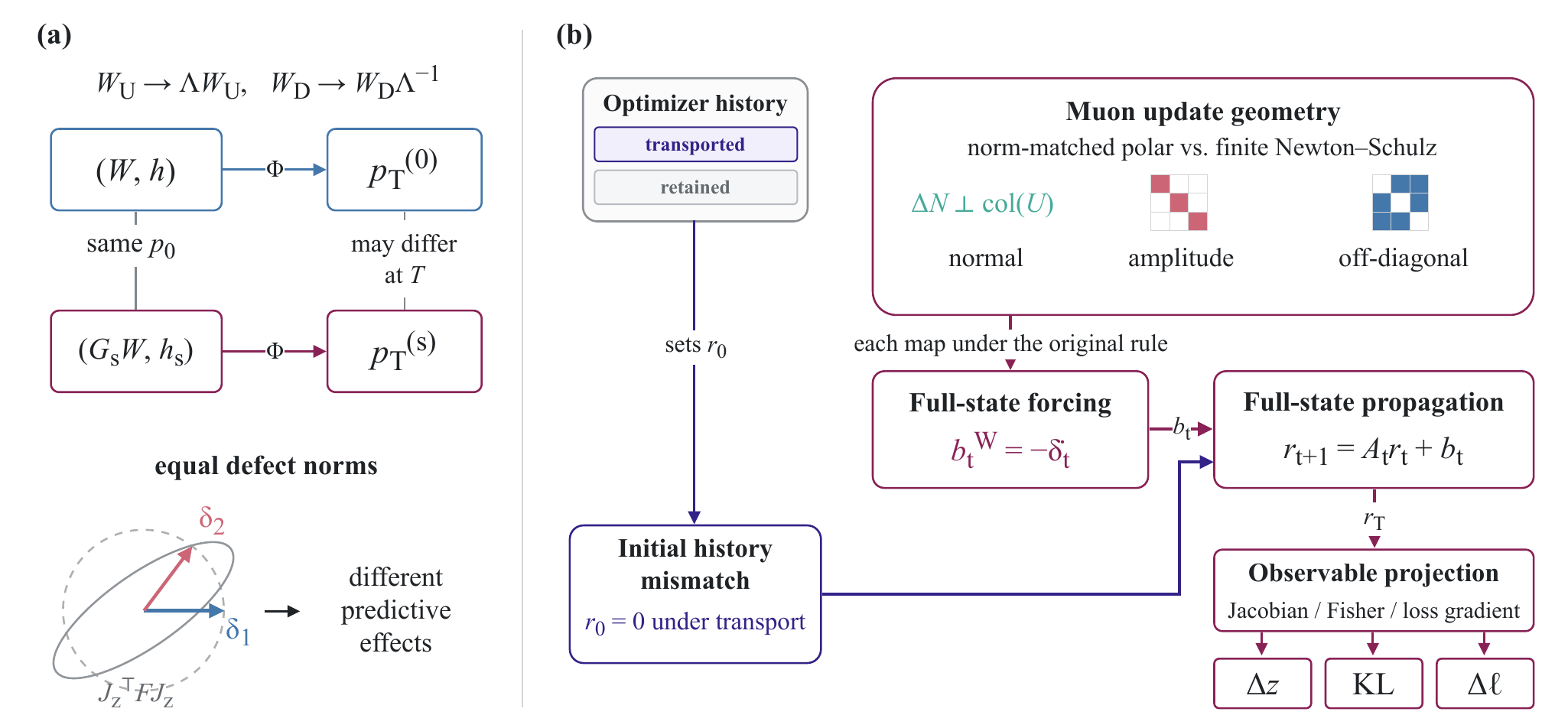}

  \caption{Overview of Libra. (a) Reciprocal channel scaling preserves the initial prediction but can change subsequent predictions under the same continuation. In the schematic inset, the dashed circle denotes equal Euclidean defect norms and the ellipse a contour of the Fisher quadratic form $J_z^\top FJ_z$; equal norms need not imply equal predictive effects. (b) Scale compensation isolates the normal, amplitude, and off-diagonal components of the finite-NS versus norm-matched polar derivative gap. Each update map's response is related to its original-rule full-state forcing, whose weight part is shown. This forcing and the initial history mismatch propagate through the complete parameter--optimizer state. Jacobian, Fisher, and loss-gradient readouts yield local logit, KL, and signed-loss changes.}

  \label{fig:libra-overview}

\end{figure}

We develop Local Intervention-Based Response Analysis (\keyterm{Libra}) for this purpose: a state-resolved framework that links representation-dependent update mechanisms to local predictive changes under paired interventions. We focus on Muon's response to reciprocal channel scaling in SwiGLU language models. Muon applies a polar or approximate-polar map to a momentum-derived matrix \citep{jordan2024muon,liu2025muon}. Reciprocal scaling of the SwiGLU up/down channels changes their norms without changing the block's function \citep{shirodkar2026ddc}. Together, these properties let us study how both the idealized update map and its finite Newton--Schulz implementation respond to function-preserving scaling. At a checkpoint with accumulated optimizer history, the intervention must also specify whether that history is retained or transported consistently with the transformed gradients. Following earlier comparisons of momentum conventions \citep[Appendix F.1]{zhao2024improving}, we make that choice explicit in the update and training responses. Figure~\ref{fig:libra-overview} summarizes the intervention and response analysis.

Our analysis first separates shared scale behavior from the heterogeneous matrix response to nonuniform channel scaling. With consistent state transport, Muon's uniform-scale defect follows degree-zero homogeneity, as does Frobenius-normalized momentum. Uniform scaling alone therefore cannot identify a polar-specific mechanism. \keyterm{Learning-rate compensation} removes this scale effect. For full-rank inputs, classical polar differentiation \citep{gawlik2016polar} then separates the heterogeneous response into column-space motion and singular-frame rotation. Finite Newton--Schulz updates can additionally change spectral amplitudes and reweight the geometric terms. We decompose the derivative difference between exact-polar and finite Newton--Schulz updates into normal, amplitude, and off-diagonal components to show why matching update norms and uniform-scale behavior does not determine the heterogeneous response.

Even after separating these matrix mechanisms, non-equivariance alone does not determine the predictive response: identical commutators can accompany different orders of function change, and optimizer memory can affect later weights while leaving current logits unchanged. To bridge update mechanics and predictions, Libra relates the compensated derivative to the original-rule update defect and adapts tangent sensitivity \citep{franceschi2017forward} to propagate the full parameter--optimizer state response along a fixed control trajectory with matched checkpoints, data orders, and random streams. This propagation separates the \keyterm{initial state mismatch} from \keyterm{update non-equivariance} accumulated along the trajectory. Projecting the resulting state tangent through the network Jacobian yields local logit changes, which predictive Fisher and loss-gradient readouts translate into KL and signed-loss responses while retaining direction information omitted by defect norms.

Experiments on 106.57M-parameter language models test both the update decomposition and its connection to predictive response. Off-diagonal response accounts for $65.3$--$82.1\%$ of NS5--polar derivative-difference energy across checkpoint groups in the tested random directions. After observable projection, the normal component is strongly suppressed, while amplitude and off-diagonal responses both contribute substantially to predictive differences. Under an independent protocol fixed before execution, evaluation over three held-out runs gives raw median relative KL errors of $0.07365$ at one step and $0.05728$ at four steps with transported optimizer state. Retained-state measurements reveal how memory and update responses reinforce or cancel each other. With matched scalar baselines and resampled probes, projection lowers mean median relative KL error for transported one-step responses across all tested run--budget combinations, although absolute-error results are mixed. In the separate larger-dose exploratory cohort, transported one-step median relative KL error falls from $1.53$ for a calibrated commutator proxy to $0.428$ for projection. Comparisons across history conventions, horizons, and arithmetic precision establish the state dependence and reliable local range of these responses.

Our contributions are threefold:
\begin{enumerate}[leftmargin=*]
\item We analyze Muon's response to function-preserving channel scaling, separating scale effects governed by update homogeneity from responses to nonuniform scaling. After learning-rate compensation, we decompose the derivative difference between exact-polar and finite Newton--Schulz updates into normal, amplitude, and off-diagonal components.
\item We develop Libra to connect update responses to local changes in logits, KL divergence, and task loss, accounting for whether optimizer history is retained or transformed with the parameters. The analysis distinguishes the effect of the initial history mismatch from subsequent update differences and captures how their predictive effects reinforce or cancel.
\item We show that the components dominating matrix-level differences need not dominate predictive changes: the normal component is strongly suppressed after projection through the network, while amplitude and off-diagonal responses both remain important. Independent experiments on SwiGLU language models validate one- and four-step predictions without calibration. Matched comparisons further show that incorporating direction information yields lower relative KL error than predictions based only on the magnitude of update differences.
\end{enumerate}

\section{Libra's Research Question and Contribution}
\label{sec:positioning}
Muon research has established several neighboring perspectives. The original optimizer and its scalable LLM implementation study matrix orthogonalization and finite Newton--Schulz updates \citep{jordan2024muon,liu2025muon}. Convergence analyses compare finite Newton--Schulz iterations with exact polar updates \citep{kim2026muonns,do2026muon}. Symmetry-aware optimizers and teleportation methods use parameter symmetries to construct or modify optimization trajectories \citep{shirodkar2026ddc,lau2026symmetry,zhao2022teleportation,zhao2024improving}. Other studies examine quadratic polar geometry or model optimizer memory \citep{shulgin2026quadratic,hu2026memory}. Libra asks a different question. At a populated checkpoint with the current function fixed, how does a prescribed representation-preserving intervention change a fixed continuation when optimizer history is transported or retained, and which part of that response reaches the model's predictions?

This question arises because endpoint comparisons confound several mechanisms. Uniform scaling can reveal homogeneity shared by different update rules. Equal update-defect norms can produce different functional changes because the network Jacobian weights directions differently. Current logits also omit optimizer buffers that can affect later weights. Libra therefore fixes the intervention, state action, continuation, and observable together. It compares transported and retained states, pulls the intervened trajectory back to control coordinates, propagates the full parameter--optimizer tangent, and projects the result through the logit Jacobian and predictive Fisher. Section~\ref{sec:response} formalizes this construction. The resulting estimand makes representation-dependent response identifiable under a specified state convention and finite horizon.

This positioning also defines the boundary with recent Muon analyses. Convergence work characterizes stationarity and finite-NS approximation error \citep{kim2026muonns,do2026muon}, whereas Libra characterizes the conditional response to a function-preserving intervention along a fixed network trajectory. Symmetry-compatible optimizer work seeks update rules that respect a symmetry group \citep{shirodkar2026ddc,lau2026symmetry}, while Libra measures the response of a chosen implementation when its equivariance is incomplete. Teleportation changes optimization through symmetry transformations \citep{zhao2022teleportation,zhao2024improving}. Libra holds the continuation fixed to identify the roles of representation, state history, and update geometry. Quadratic analyses study polar-update geometry, and memory models propose alternative dynamical mechanisms \citep{shulgin2026quadratic,hu2026memory}. Libra connects these factors to observable logit and KL responses under the same paired intervention.

The experiments instantiate this estimand in SwiGLU language models. They separate shared scale behavior from heterogeneous NS5--polar response, propagate normal, amplitude, off-diagonal, and memory terms through the full state, and identify the short-horizon range in which local responses predict finite interventions. Libra's primary contribution is a state-resolved analysis of representation-dependent dynamics and their predictive consequences.

\section{Preliminaries and Problem Setup}
	\label{sec:libra}
	\paragraph{Function-preserving scaling.}
	For a bias-free SwiGLU block,
	\begin{equation}
		\begin{aligned}
		f_{\rm MLP}(x)&=W_D[\operatorname{SiLU}(W_Gx)\odot(W_Ux)],\\
		G_s(W_U,W_D)&=(\Lambda W_U,W_D\Lambda^{-1}),
		\end{aligned}
		\label{eq:gauge}
	\end{equation}
	where $\Lambda=\diag(e^{s_i})$. The factors cancel for every input; the gate is unchanged. Gradients transform as $g_U'=\Lambda^{-1}g_U$ and $g_D'=g_D\Lambda$. This symmetry is described in DDC \citep{shirodkar2026ddc}. The norm-ratio coordinate $\theta_i=\log\norm{W_{U,i:}}_2-\log\norm{W_{D,:i}}_2$ changes by $2s_i$.
	
	\paragraph{Optimizer-state conventions.}
	Let $S=(W,h)$ denote the parameters and all continuous optimizer buffers. The transported action $\rho_s$ applies $G_s$ to weights and the corresponding covector map to gradient-like state. For Muon momentum,
	\begin{equation}
		B_U'=\Lambda^{-1}B_U,\qquad B_D'=B_D\Lambda.
		\label{eq:state-map}
	\end{equation}
	Adam first moments receive these factors and second moments their squares. A transported pulse is $I_s^{\rm cov}S=\rho_sS$; a retained-state pulse is $I_s^{\rm ret}(W,h)=(G_sW,h)$. Both preserve the current function, but generally lie on different extended-state orbits. Resetting buffers defines a third treatment. We compare retention and transport under the same continuation.
	
	\paragraph{Paired intervention response.}
	We condition on step maps $\Phi_t$ with a fixed data sequence, random stream, schedule, precision, and preprocessing. For an observable $Y$, the paired estimand is
	\begin{equation}
		\begin{aligned}
		\Delta_{s,T}^{I,\Phi}Y&=
		Y(\Phi_{T-1}\circ\cdots\circ\Phi_0(I_sS_0))\\
		&\quad-Y(\Phi_{T-1}\circ\cdots\circ\Phi_0(I_0S_0)).
		\end{aligned}
		\label{eq:estimand}
	\end{equation}
	This conditional response fixes both the intervention and the implemented continuation. Normalization floors, skipped zero-norm channels, clipped doses, and gradient preprocessing belong to $\Phi_t$. Transport makes the input state representation-consistent; the update map determines whether subsequent dynamics preserve that relation.
	
	\section{Muon: Separating Update Scale from Matrix Shape}
	\label{sec:muon-theory}
	Muon applies a polar or approximate-polar map to its momentum-derived matrix \citep{jordan2024muon,liu2025muon}. We use the recurrence
	\begin{equation}
		B^+=\beta B+(1-\beta)g,\qquad Z=(1-\beta)g+\beta B^+.
		\label{eq:muon-recurrence}
	\end{equation}
	Without noncovariant preprocessing, transported state gives $Z_U'=\Lambda^{-1}Z_U$ and $Z_D'=Z_D\Lambda$. The update map must still convert those covectors into parameter increments.
	
	\subsection{Calibrating the uniform-scale response}
	\begin{proposition}[Homogeneous update and compensating rate]
		\label{prop:homogeneous}
		Suppose $\mathcal A(aZ)=a^h\mathcal A(Z)$ for $a>0$ and $\mathcal A(Z)\ne0$. Under uniform scaling $c=e^s$, the symmetric per-side commutator is
		\begin{equation}
			\begin{aligned}
			\kappa_h(s)&=\frac{2\norm{\mathcal A(c^{-1}Z)-c\mathcal A(Z)}_F}
			{\norm{\mathcal A(c^{-1}Z)}_F+c\norm{\mathcal A(Z)}_F}
			\\&=2\tanh\!\left(\frac{|(h+1)s|}{2}\right).
			\end{aligned}
			\label{eq:homogeneity}
		\end{equation}
		It is canceled by $\eta_U'=c^{h+1}\eta_U$ and $\eta_D'=c^{-(h+1)}\eta_D$.
	\end{proposition}
	Exact polar and Frobenius-normalized momentum both have $h=0$; ordinary gradient/momentum updates have $h=1$. With covariant recurrences, an invariant objective, consistently rescaled schedules, and exact arithmetic, the compensated trajectories remain related by $G_s$ at every step. Decay must preserve its actual multiplier; global clipping, fixed $\epsilon$, and normalization floors can invalidate the assumptions. Compensation defines a calibration control with a modified learning rule. Proofs and the Adam-specific extension are in Appendix~\ref{app:proofs}.
	
	\subsection{The compensated heterogeneous polar response}
	After removing the uniform-scale effect, we examine nonuniform channel scaling. For full-column-rank $Z\in\R^{m\times n}$, $m\ge n$, write $Z=QH$, $Q^\top Q=I$, $H\succ0$. Let $\polar(Z)=Q$ and $q$ be a channel direction. For $D=\diag(q)$ set
	\begin{equation}
		L_D(Z)=\left.\frac{d}{ds}\polar(e^{-sD}Z)\right|_{s=0},\qquad C=Q^\top DQ.
		\label{eq:polar-susceptibility}
	\end{equation}
	Up-side row-rate compensation left-multiplies the update by $\eta e^{sD}$. Pullback by $e^{-sD}$ then gives $\eta\polar(e^{-sD}Z)$, whose residual derivative is $\eta L_D(Z)$.
	\begin{theorem}[Scale-compensated spectral decomposition]
		\label{thm:polar}
		Let $H=V\diag(\sigma_i)V^\top$ and $\widetilde C=V^\top CV$. Then
		\begin{align}
			L_D&=-(I-QQ^\top)DQ+Q\Omega,\label{eq:polar-derivative}\\
			H\Omega+\Omega H&=HC-CH,\qquad \Omega^\top=-\Omega,\label{eq:sylvester}\\
			\norm{L_D}_F^2&=\underbrace{\norm{(I-QQ^\top)DQ}_F^2}_{\text{column-space motion}}\notag\\
			&\quad+\underbrace{\sum_{i,j}\left(\frac{\sigma_i-\sigma_j}{\sigma_i+\sigma_j}\right)^2
				|\widetilde C_{ij}|^2}_{\text{singular-frame rotation}}.\label{eq:polar-energy}
		\end{align}
		The residual is zero exactly when $(I-QQ^\top)DQ=0$ and $HC=CH$. Moreover,
		\begin{equation}
			\begin{aligned}
			\norm{L_D}_F&\leq\norm{DQ}_F,\\
			L_{D+aI}(Z)&=L_D(Z),\\
			L_D(\alpha Z)&=L_D(Z)\quad(\alpha>0).
			\end{aligned}
			\label{eq:polar-bound}
		\end{equation}
		For a wide down projection, transpose the matrix and reverse the sign of $D$; the energy is unchanged.
	\end{theorem}
	The derivative specializes classical polar calculus \citep{gawlik2016polar}. Uniform scaling leaves no residual after compensation. Equal singular values remove the rotation term, but a tall matrix can retain column-space motion. The bounded spectral ratios characterize this full-rank multiplicative perturbation. A five-step Newton--Schulz (NS5) map has a different spectral response, derived next.
	
	\subsection{Finite Newton--Schulz response beyond scale}
Write the singular value decomposition as $Z=U\diag(\sigma_i)V^\top$. Above the normalization floor, the five-step polynomial map has output $\mathcal A_5(Z)=U\diag(y_i)V^\top$, where $y_i=\gamma p_5(x_i)$ and $x_i=\sigma_i/\norm{Z}_F$. Here $p_5$ is the polynomial after five NS iterations, and $\gamma$ is a fixed update-scale factor \citep{jordan2024muon}. With $C=U^\top DU$ and $\mu=\sum_jx_j^2C_{jj}$, the path $Z(s)=e^{-sD}Z$ gives
\begin{equation}
\dot y_i=-\gamma x_i p_5'(x_i)(C_{ii}-\mu).
\label{eq:ns-amplitude-main}
\end{equation}
Uniform scaling makes this amplitude response zero. Heterogeneous scaling can change both the output amplitudes and the singular vectors, whereas exact polar has constant output singular values.

For positive, distinct singular values, write the finite-NS derivative as $(N+UB)V^\top$: $N$ is normal to the column space, $B_{ii}=\dot y_i$, and the off-diagonal entries of $B$ describe the vector response. Freeze $\alpha=\norm{\mathcal A_5(Z)}_F/\norm{Q}_F$ at zero dose, with $Q=UV^\top$, and denote the matched-polar components by $N^{\rm P},B^{\rm P}$, where $B^{\rm P}_{ii}=0$. Then
\begin{align}
\Delta\dot A&=D\mathcal A_5(Z)[-DZ]-\alpha L_D\notag\\
 &=[\Delta N+U(B-B^{\rm P})]V^\top,\label{eq:gap-main}\\
\norm{\Delta\dot A}_F^2&=\norm{\Delta N}_F^2+\sum_i|\dot y_i|^2\notag\\
 &\quad+\sum_{i\ne j}|B_{ij}-B^{\rm P}_{ij}|^2,\label{eq:gap-energy-main}
\end{align}
where $\Delta N=N-N^{\rm P}$. These three terms measure normal, amplitude, and off-diagonal contributions to the energy of the derivative difference. Appendix~\ref{app:ns-response} gives their entries and the normalizer correction. At repeated singular values we use invariant within-block energies; an SVD-free matrix derivative remains well defined at repeated or zero singular values on a fixed normalization branch (Appendix~\ref{app:ns-matrix-jvp}). Section~\ref{sec:mechanism} measures this decomposition on checkpoint matrices.

\section{Libra: State-Resolved Predictive Response}
	\label{sec:response}
Given a checkpoint with saved optimizer state, a channel direction, a state-handling convention, a fixed control continuation, and a probe set, Libra builds the update response, propagates the full parameter--state tangent, and returns local logit, KL, and signed-loss responses. The matrix analysis explains the update mechanism; the following recurrence carries it through the specified training trajectory.
	\subsection{Initial state mismatch and ongoing non-equivariance}
	For a fixed channel direction $q$ and scalar dose $s$, let $K_q$ be the generator of full-state transport. Pull the branch back using
	\begin{equation}
		\Phi_t^{(s)}=\rho_{-sq}\circ\Phi_t\circ\rho_{sq},\qquad \rho_{sq}=e^{sK_q}.
		\label{eq:conjugated}
	\end{equation}
	For the actual branch $\widehat S_t(s)$, define the pulled-back full state $\widetilde S_t(s)=\rho_{-sq}\widehat S_t(s)$ and its dose derivative $r_t=\left.\partial_s\widetilde S_t(s)\right|_{s=0}$, including weights and optimizer buffers. The transported branch starts at $S_0$ in these coordinates; the retained branch starts at $\rho_{-sq}I_{sq}^{\rm ret}S_0$.
	\begin{theorem}[State-resolved finite-horizon response]
		\label{thm:response}
		Assume the conditioned maps are continuously differentiable near the fixed finite control trajectory $S_{t+1}=\Phi_t(S_t)$. With $A_t=D\Phi_t(S_t)$ and $b_t(q)=A_tK_qS_t-K_qS_{t+1}$,
		\begin{align}
			r_{t+1}&=A_tr_t+b_t(q),\label{eq:forcing}\\
			r_T&=\underbrace{A_{T-1}\cdots A_0r_0}_{\text{initial state mismatch}}+
			\underbrace{\sum_{k=0}^{T-1}A_{T-1}\cdots A_{k+1}b_k(q)}_{\text{ongoing non-equivariance}}.
			\label{eq:response-sum}
		\end{align}
		Here $r_0=0$ for transport and $r_0=(K_q^{\rm ret}-K_q)S_0$ for retention, where $K_q^{\rm ret}$ acts only on weights. The first-order response of a smooth gauge-invariant $f$ is $Df(S_T)r_T$.
	\end{theorem}
	The state convention determines the initial term, and the weight--buffer blocks of $A_t$ allow optimizer history to affect later predictions. The recurrence specializes tangent sensitivity \citep{franceschi2017forward}; its forcing sum telescopes to the chain-rule response (Appendix~\ref{app:response-reading}). Differentiability is required along the specified control trajectory, with implementation branch conventions given in Appendix~\ref{app:supp-scope}.

\subsection{Connecting the compensated derivative to the implemented rule}
To use the matrix derivative in the state recurrence, restore the increment's transformation under the original learning rule. Let $u(S)$ include the full parameter increment and its learning rates, so $W^+=W-u(S)$, and define its pulled-back defect
\begin{equation}
 \delta_s=G_{-sq}u(\rho_{sq}S)-u(S).\label{eq:defect-definition}
\end{equation}
\begin{proposition}[From shape response to state forcing]
\label{prop:bridge}
For a transformed up/down pair without additional noncovariant preprocessing, let $\mathcal A_U,\mathcal A_D$ include fixed matrix-size and norm-matching multipliers. Define
\begin{equation}
 \begin{aligned}
 \mathcal L_U&=\left.\partial_s\mathcal A_U(e^{-sD}Z_U)\right|_0,\\
 \mathcal L_D^{\rm down}&=\left.\partial_s\mathcal A_D(Z_De^{sD})\right|_0.
 \end{aligned}
\end{equation}
For the original scalar rates $\eta_U,\eta_D$, the pulled-back increment defects satisfy
\begin{equation}
 \begin{aligned}
 \dot\delta_U&=\eta_U[\mathcal L_U-D\mathcal A_U(Z_U)],\\
 \dot\delta_D&=\eta_D[\mathcal L_D^{\rm down}+\mathcal A_D(Z_D)D].\label{eq:bridge-original}
 \end{aligned}
\end{equation}
With up-side row-rate compensation $\eta_Ue^{sD}$ and down-side column-rate compensation $\eta_De^{-sD}$, they instead satisfy
\begin{equation}
 \begin{aligned}
 \dot\delta_U^{\rm comp}&=\eta_U\mathcal L_U,\\
 \dot\delta_D^{\rm comp}&=\eta_D\mathcal L_D^{\rm down},\\
 b_t^W&=-\dot\delta_t\quad\text{(original rule)}.
 \end{aligned}\label{eq:bridge-comp}
\end{equation}
The last equality concatenates original-rule defects over parameter blocks and their actual rates. Compensation instead gives weight forcing $-\dot\delta_t^{\rm comp}$, with the dose-dependent rate derivative included.
\end{proposition}
The down-side derivative applies the tall-matrix formula to $Z_D^\top$ with $-D$ and transposes back. Differentiating the outer pullback factors gives Eq.~\eqref{eq:bridge-original}, while compensation cancels those factors. This restores the original-rule forcing from the isolated shape response. Additional preprocessing and buffer updates are differentiated within $\Phi_t$; even a block with zero direct forcing can respond later through $A_t$.

\paragraph{A direct full-state derivative route.}
Equivalently, express the tangent in the original state coordinates as $\xi_t=r_t+K_qS_t$. Theorem~\ref{thm:response} gives
\begin{equation}
 \begin{aligned}
 \xi_{t+1}&=A_t\xi_t,\qquad \xi_0=r_0+K_qS_0,\\
 Df(S_T)r_T&=Df(S_T)\xi_T.
 \end{aligned}\label{eq:direct-jvp}
\end{equation}
For transport $\xi_0=K_qS_0$; for retention $\xi_0=K_q^{\rm ret}S_0$. A Jacobian--vector product (JVP) computed by automatic differentiation (AD) along each control step therefore computes the same response without explicitly accumulating forcing. We compare the two routes with centered finite differences (FD) of the actual intervened paths, varying derivative step $h$ separately from dose $s$ (Appendix~\ref{app:convergence}).

\subsection{Logit, KL, and signed-loss readouts}
The propagated tangent becomes a predictive response only after projection through the network. If $z$ denotes the probe logits, their local change along $q$ is $sDz(S_T)r_T+O(s^2)$. For vector dose $s$, let $\mathcal R_T(x)$ map dose to first-order logits at position $x$ in the probe set $\mathcal X$, and let $p_T(x)$ and $p_T^{(s)}(x)$ be the control and intervened softmax probabilities. A twice continuously differentiable continued-logit family with locally bounded derivatives gives
\begin{equation}
\begin{aligned}
M_T&=\frac1{|\mathcal X|}\sum_{x\in\mathcal X}\mathcal R_T(x)^\top F_x\mathcal R_T(x),\label{eq:response-gram}\\
F_x&=\diag(p_T(x))-p_T(x)p_T(x)^\top,
\end{aligned}
\end{equation}
\begin{multline}
\frac1{|\mathcal X|}\sum_{x\in\mathcal X}\KL(p_T(x)\|p_T^{(s)}(x))
\\=\tfrac12s^\top M_Ts+O(\norm{s}^3).\label{eq:kl-response}
\end{multline}
For scalar dose along $q$ and smooth probe loss $\ell$, the signed readout is $\Delta\ell=sD\ell(S_T)r_T+O(s^2)$ and uses the loss gradient independently of KL calibration.

Projection supplies direction information absent from a defect norm. In the transported one-step case, the local KL is $\tfrac12\delta_s^\top H_z\delta_s$, where $H_z=\mathbb E_x[J_z^\top F_xJ_z]$ and $J_z$ is the logit Jacobian at the control's updated weights. The direction-dependent gain $\delta_s^\top H_z\delta_s/\norm{\delta_s}^2$ can vary at fixed norm. Indeed, the scalar model $f(u,d)=ud$ has the same commutator for balanced and imbalanced factors, yet its function change is respectively $O(s^2)$ and generically $O(s)$ (Proposition~\ref{prop:counterexample}). Appendix~\ref{app:projection-proof} gives the one-step remainder bound.

Projection also changes how components combine. Define $\langle v_i,v_j\rangle_F=\mathbb E_x[v_i(x)^\top F_xv_j(x)]$ for logit tangents propagated from separate state or matrix components. Then
\begin{equation}
\norm{\sum_jv_j}_F^2=\sum_j\norm{v_j}_F^2+2\sum_{i<j}\langle v_i,v_j\rangle_F.
\label{eq:component-fisher}
\end{equation}
Initial-memory and forcing responses can therefore reinforce or cancel. The Frobenius-orthogonal components in Eq.~\eqref{eq:gap-energy-main} need not remain orthogonal after state propagation and the logit Jacobian, so their matrix-energy shares are not shares of predictive KL.

\section{Experiments}
\label{sec:experiments}
The experiments test whether update-space differences survive observable projection and predict finite interventions. We first identify the matrix response to channel scaling, then measure its predictive projection and direction dependence, and finally evaluate local predictions against finite interventions.

\subsection{Experimental setup}
\label{sec:experimental-setup}
\paragraph{Model, data, and shared protocol.}
The main evaluations use a populated, bias-free, 106.57M-parameter SwiGLU decoder with ten layers, width 576, SwiGLU width 2048, twelve attention heads, GPT-2 vocabulary size 50,257, and zero dropout. The model is trained on a fixed GPT-2-tokenized 128M-token FineWeb-Edu shard with batch size eight and sequence length 256. Muon updates the transformer-block matrices. Auxiliary Adam updates the embedding, output, and gain parameters. Checkpoints preserve optimizer history and the data cursor. Paired branches start from the same checkpoint and share the data order, random stream, schedule, preprocessing, and arithmetic. Mechanism and local-response diagnostics use FP64 state and NS5. Precision controls are reported separately. We measure full-vocabulary natural-log KL and signed next-token loss on fixed probes.

Muon uses learning rate $0.02$, momentum $0.95$, and the original Nesterov rule on the transformer matrices. Auxiliary Adam uses learning rate $0.0003$, $(\beta_1,\beta_2)=(0.9,0.95)$, and $\epsilon=10^{-8}$. Diagnostics add no weight decay or clipping. NS5 uses five iterations with $(a,b,c)=(3.4445,-4.775,2.0315)$ and Frobenius normalizer $\max(\norm{Z}_F,10^{-7})$. All runs use the same fixed implementation. We also run a exploratory extension with a GEGLU decoder and two Muon variants. Its results are reported in Appendix~\ref{app:variant-check}. Hardware and software details are given in Appendix~\ref{app:core-experiments}.

\paragraph{Cohorts and reporting.}
An independent training run is the replication unit. Assignments, calibration locks, and evaluation splits are fixed before measurement. The mechanism cohort spans four training checkpoints; component propagation uses early and later checkpoints; independent confirmation compares transported and retained state at $T\in\{1,4\}$; direction-plane runs use two fixed directions on a $9\times9$ dose grid; and the matched direction-versus-magnitude comparison uses $B\in\{1,4,16,64\}$, with $B=64$ in the main table. Larger-dose, resolution, and split-assignment scans are reported in the appendix.

Within each run, matrix, direction, window, dose, and probe cases are reduced before aggregation. Unless stated otherwise, tables report across-run means and sample standard deviations, while pooled medians combine records within the named cohort.

\subsection{Heterogeneous scaling reveals finite-NS mechanisms}
\label{sec:mechanism}\label{sec:bridge-experiment}
Uniform-scale controls establish why heterogeneous scaling is needed. With zero-dose matrix update norms matched and matching factors frozen, the four update rules obey the shared homogeneity law at $|s|=0.5$. Rate compensation reduces the 16-step exact-polar and FP64 NS5 KL responses to the numerical floor (Appendix~\ref{app:supp-e1}). Removing this common scale effect isolates the heterogeneous shape response.

Off-diagonal response dominates the NS5--polar derivative difference in the tested directions. Across the four checkpoint stages, it accounts for $65.3$--$82.1\%$ of summed difference energy, with checkpoint-group median relative differences of $0.5752$--$0.9728$. Finite NS therefore departs from matched polar through its singular-vector response as well as its amplitude term in Eq.~\eqref{eq:ns-amplitude-main}. Controlled spectra show that this attribution depends on the input spectrum: distinct exponential spectra emphasize between-block response, whereas flat and gapped spectra concentrate the discrepancy within repeated-value blocks. Only aggregate energy within a repeated block is basis invariant (Appendix~\ref{app:core-experiments}).

\begin{figure}[htbp]
\centering
\includegraphics[width=\linewidth]{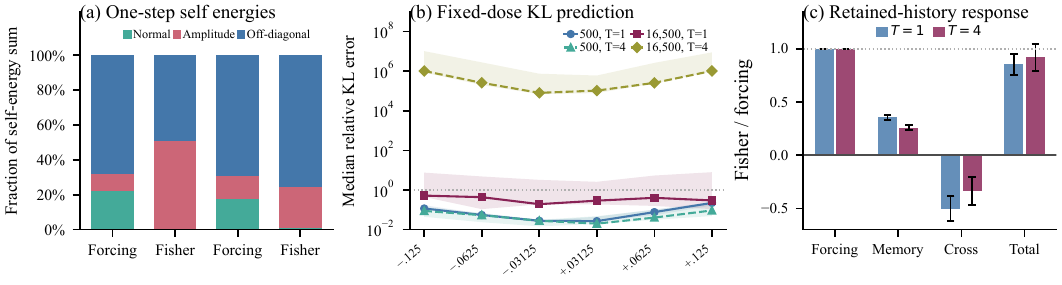}
\caption{Matrix components and their predictive effects. (a) Shares of weight-forcing energy and projected Fisher self energy. The latter excludes signed cross terms. Projection suppresses the normal component and increases the relative importance of amplitude response. (b) Raw transported finite-dose errors, with shading showing the observed range. (c) Retained-history response: forcing and initial-memory self energies, their signed cross term, and the total, normalized within each horizon by forcing energy. Protocols are defined in the experimental setup and Appendix~\ref{app:bridge-experiment}.}
\label{fig:component-bridge}
\end{figure}

The matrix decomposition alone cannot determine which NS5--polar differences matter to predictions. We therefore propagate the normal, amplitude, and off-diagonal forcing components through the same NS5 control states and logit Jacobians, retaining every signed Fisher cross term.

\keyterm{Observable projection} substantially reweights the one-step forcing components (Figure~\ref{fig:component-bridge}a). At 500 steps, the normal share falls from $21.9\%$ of forcing energy to $0.05\%$ of Fisher self energy, while the amplitude share rises from $10.1\%$ to $50.8\%$. These percentages have different denominators and are not a direct energy conversion. Omitting normal forcing leaves a $0.9\%$ relative Fisher error, whereas omitting amplitude or off-diagonal forcing gives $27.9\%$ or $29.0\%$. Matrix-energy dominance therefore does not determine predictive importance.

Finite-dose accuracy has a narrower scope (Figure~\ref{fig:component-bridge}b). At the early checkpoint, raw transported relative KL errors have pooled medians $0.0592$ at $T=1$ and $0.0433$ at $T=4$. At the later checkpoint, the one-step median is $0.4026$ and four-step predictions fail at the tested doses. Retained results and surrogate rankings remain mixed. Local information loss and finite-dose error are therefore distinct: omitting a component may change finite-dose error without recovering its tangent.

Figure~\ref{fig:component-bridge}c reflects signed local interference. It separates the retained-history response into forcing, memory, and their signed interaction. At both horizons, the negative interaction is larger in magnitude than the memory self energy, reducing the total response. In finite-dose prediction, including memory improves 74 of 96 cases at the smaller positive dose but only 11 of 96 cases at the largest negative dose. The local Fisher decomposition therefore does not by itself determine finite-dose accuracy.

\subsection{Local responses predict short-horizon functional change}
\label{sec:response-plane}\label{sec:direction-comparison}
We next test whether the full-state response quantitatively predicts actual finite interventions along the fixed control trajectory. The raw transported prediction has pooled median relative KL errors of $0.07365$ and $0.05728$ at one and four steps, compared with $0.1890$ and $0.09872$ when the optimizer history is retained without transport. The signed-loss readout also lowers absolute error relative to a zero predictor in every reported stratum, although the retained one-step improvement is small (Appendix~\ref{app:core-experiments}). Together, these comparisons show that the full-state response predicts short-horizon KL changes along the prescribed continuation, with transported optimizer history reducing relative error.

\begin{figure}[htbp]
\centering
\includegraphics[width=\linewidth]{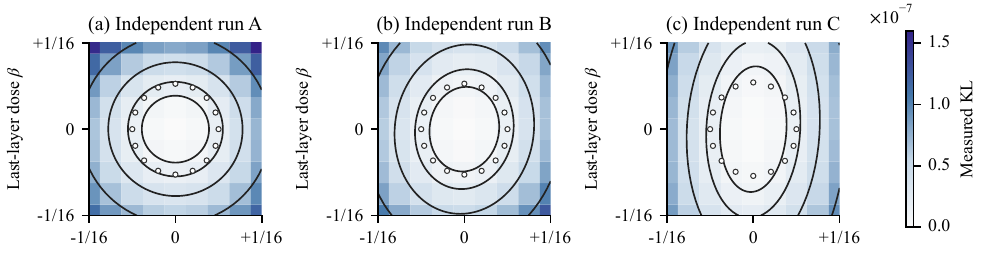}
\caption{Direction-dependent predictive geometry. (a--c) Measured one-step KL planes from the direction-plane cohort, with a shared color scale. The horizontal coordinate is the first-layer dose $\alpha$ and the vertical coordinate is the last-layer dose $\beta$. Black contours are raw local predictions; white circles mark directions matched by actual weight-defect norm. Details and complete error maps are in Appendix~\ref{app:response-plane}.}
\label{fig:response-plane}
\end{figure}

\begin{figure}[htbp]
  \centering
  \includegraphics[width=.56\linewidth]{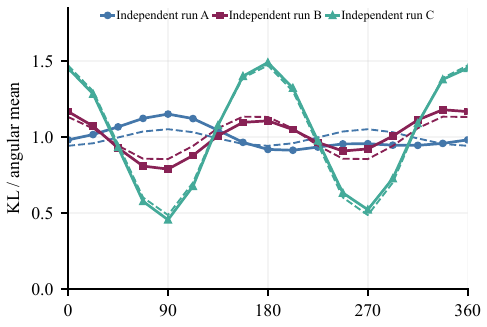}
  \caption{Equal actual update-defect norm. Curves are normalized by the within-run angular mean. The horizontal coordinate is direction angle in degrees; solid curves show measured KL and dashed curves show the local quadratic prediction.}
  \label{fig:response-plane-ring}
\end{figure}

\subsection{Direction information improves relative KL calibration}
To test whether equal update norms can still produce different predictive effects, we compare measured one-step KL surfaces with the raw quadratic readout in the pre-specified direction-plane cohort (Figure~\ref{fig:response-plane}a--c). Along the marked rings, actual defect norms match their targets within $0.051\%$, yet measured KL varies by factors of $1.26$--$3.28$ across directions. The local readout captures this angular structure, with finite-dose asymmetry visible in the lower-contrast ring (Figure~\ref{fig:response-plane-ring}). Because independently trained weights produce different absolute KL scales and anisotropy, this matched-norm directional variation is the common test, showing that equal update magnitudes can yield different predictive effects.

Evaluating the full grid gives the same relationship in prediction space. Across the independent direction-plane runs, median grid relative error ranges from $2.98\%$ to $9.51\%$, while the largest error ranges from $12.41\%$ to $20.62\%$. The generalized eigenvalue ratios of the local Fisher and defect-norm forms range from $1.12$ to $3.06$, and the predicted ring follows the measured angular pattern in Figure~\ref{fig:response-plane-ring}. \keyterm{Direction information} thus supplies the output sensitivity needed to explain angular variation at matched update magnitude.

For transported one-step responses, we test whether projection adds information beyond defect magnitude. Calibrated Jacobian/Fisher predictions are compared with calibrated squared commutator and squared weight-defect norm. All coefficients are locked before evaluation. The predictors share the same directions, doses, and probe draws, and predictions and actual KL are averaged over matched windows before errors are computed.

Projection has lower relative KL error than both scalar proxies at every tested probe budget (Table~\ref{tab:prediction-core} and Appendix~\ref{app:probe-robustness}). At the largest budget, its error is $8.4\%$, versus $17.5\%$ for the calibrated commutator and $18.2\%$ for the calibrated defect norm. Absolute-error results are mixed, so the stable advantage is the relative KL comparison. This supports the direction-dependent gain described after Eq.~\eqref{eq:kl-response}: a scalar defect magnitude omits output sensitivity along the defect direction. The separate larger-dose exploratory cohort shows the same direction of effect: projection reduces pooled transported one-step relative KL error from $1.53$ for a calibrated commutator proxy to $0.428$.

\subsection{Memory interference and the scope of local prediction}
\label{sec:confirmation}\label{sec:predictive-range}
\label{sec:memory-experiment}
Retained history changes the response through memory self energy and its signed cross term with forcing. In the independent confirmation cohort, these terms reduce the total Fisher response relative to forcing alone (Figure~\ref{fig:component-bridge}c). Including memory improves finite-dose prediction for smaller positive doses but helps much less at the largest negative dose (Appendix~\ref{app:supp-memory}).

\begin{table}[htbp]
\centering\small
\renewcommand{\arraystretch}{1.1}
\setlength{\tabcolsep}{9pt}
\caption{Relative KL prediction error (\%). The rows are grouped by protocol: (A) independent finite-intervention confirmation without calibration, and (B) matched transported one-step comparison at $B=64$ with coefficients locked on a separate calibration run. The two blocks are separate estimands and are not directly compared.}
\label{tab:prediction-core}
\begin{tabular}{lcr}
\toprule
Protocol / predictor & $T$ & Error (\%)\\
\midrule
\multicolumn{3}{l}{\textit{A. Independent confirmation (raw)}}\\
Transported & 1 & $7.3\pm2.8$\\
Transported & 4 & $5.7\pm0.4$\\
Retained & 1 & $19.3\pm1.9$\\
Retained & 4 & $9.7\pm0.9$\\
\midrule
\multicolumn{3}{l}{\textit{B. Direction versus magnitude (calibrated, $B=64$)}}\\
Jacobian/Fisher & 1 & $8.4\pm3.8$\\
Commutator $\kappa^2$ & 1 & $17.5\pm7.1$\\
Defect norm $\norm{\delta_s}^2$ & 1 & $18.2\pm8.1$\\
\bottomrule
\end{tabular}
\end{table}

The confirmed predictive range is limited by horizon, checkpoint, and arithmetic. The resolution scan finds agreement between direct AD and explicit forcing plus memory within $4.96\times10^{-13}$, but actual-path derivatives remain unresolved and finite-dose predictions fail at $T=16,64$ (Appendix~\ref{app:convergence}). The supported local-prediction range is the early-checkpoint confirmation through $T=4$. The later checkpoint and longer horizons mark the diagnostic boundary.

\section{Conclusion}
Libra provides a state-resolved analysis of how function-preserving channel rescaling changes Muon dynamics. By compensating the shared uniform-scale response, we isolate the heterogeneous response of finite Newton--Schulz updates and find that off-diagonal terms dominate their derivative difference from the exact-polar update. After projection through the network, the normal component is strongly suppressed, whereas amplitude and off-diagonal responses remain important. Propagating the full parameter--optimizer state connects these mechanisms to predictive change: transported-history responses achieve lower relative KL error than retained-history responses at one and four steps, and direction-aware Jacobian/Fisher readouts outperform magnitude-only proxies in matched comparisons. These findings show that update norms and matrix-space energy alone therefore do not determine functional change. Libra makes explicit how update geometry, optimizer history, and network sensitivity jointly shape local predictive responses under paired function-preserving interventions.

\FloatBarrier
\subsection*{LLM Usage Statement}
Generative AI tools (ChatGPT/Codex) assisted with language polishing and editing of the manuscript and with figure preparation. The authors are responsible for the technical content, experimental results, references, and the final manuscript.

%% file: appendix.tex
\section*{Appendix}
\label{appendix:start}
The appendix follows the order of the paper's argument. Appendix~\ref{app:proofs} proves the scale, polar, state-response, and projection results and explains how the state decomposition should be read. Appendix~\ref{app:ns-calculus} derives the finite Newton--Schulz derivative used in the mechanism study, including an SVD-free form that remains valid at repeated and rank-deficient spectra on a fixed normalization branch. Appendix~\ref{app:observable-resolution} shows how observable projection, memory interference, derivative resolution, and arithmetic error enter a predicted response. The experimental appendices begin with Appendix~\ref{app:visual-supplement}, which visualizes layer-level mechanism coverage, prediction parity, probe-budget dependence, and memory interference. Appendix~\ref{app:core-experiments} gives the protocols, metric definitions, and additional checks behind Section~\ref{sec:experiments}, and Appendix~\ref{app:bridge-experiment} reports the component-propagation study and the diagnostic's cost. Appendix~\ref{app:related} relates Libra to prior work and discusses the scope of the findings. Unless a caption states otherwise, experimental tables report means and SDs over training-run summaries, whereas pooled medians in the text combine cases across runs using each cohort's stated aggregation.
\section{Proofs and State Calculus}
\label{app:proofs}
\subsection{Symmetry and the state action}
Let $a_i=\norm{W_{U,i:}}_2$ and $b_i=\norm{W_{D,:i}}_2$ on the nonzero-norm stratum. Then $\theta_i=\log a_i-\log b_i$ changes by $2s_i$. Differentiating function invariance yields the orbit-gradient identity
\begin{equation}
 \inner{g_{U,i:}}{W_{U,i:}}=\inner{g_{D,:i}}{W_{D,:i}}.\label{eq:noether}
\end{equation}
	The contribution of channel $i$ to the block output is
	$W_{D,:i}\,\operatorname{SiLU}(W_{G,i:}x)(W_{U,i:}x)$. Scaling the up row by $\lambda_i$ and the down column by $\lambda_i^{-1}$ cancels exactly for every $x$. Differentiation of $\mathcal L(G_sW)=\mathcal L(W)$ gives Eq.~\eqref{eq:noether} and the covector transformation $\nabla\mathcal L(G_sW)=G_s^{-\top}\nabla\mathcal L(W)$. The action is diagonal and positive, so an elementwise second moment transforms by the square of each covector factor. This specifies a representation of historical gradient-like quantities; the correctness of future recurrences is a further property of the update implementation.
	
	A common decoupled decay multiplier preserves $\theta_i$; compensation must preserve that actual multiplier rather than rescale the decay substep inadvertently.
\subsection{Proof of Proposition~\ref{prop:homogeneous}}
	The covector-scaled update is $\mathcal A(c^{-1}Z)=c^{-h}\mathcal A(Z)$. Canceling its common nonzero norm in the symmetric commutator gives
	\[
	\frac{2|c^{-h}-c|}{c^{-h}+c}
	=\frac{2|1-c^{h+1}|}{1+c^{h+1}}
	=2\tanh\left(\frac{|(h+1)s|}{2}\right).
	\]
	For the compensated step,
	$\eta_U'\mathcal A(c^{-1}Z_U)=c^{h+1}\eta_Uc^{-h}\mathcal A(Z_U)=c\eta_U\mathcal A(Z_U)$, and similarly the down update has factor $c^{-1}$. Thus the weights remain related by $G_s$. If the full gradient and state recurrences transform covariantly, this relation re-establishes the transformed-gradient relation for the next batch. Induction gives full trajectory conjugacy. Covariant initial state, compatible decay, and all other stated preprocessing assumptions are essential to this induction.
	
	For elementwise Adam at $\epsilon=0$, transported bias-corrected moments satisfy $m'=t^{-1}m$, $v'=t^{-2}v$ for a positive parameter factor $t$, so $m'/\sqrt{v'}=m/\sqrt v$. Multiplying the coordinate learning rate by $t$ produces the required tangent update. At nonzero $\epsilon$, setting $\epsilon'=t^{-1}\epsilon$ preserves this ratio; retaining a scalar global $\epsilon$ generally does not. Exactly zero histories must use a defined, compatible zero-update convention rather than an undefined $0/0$.
	
	\subsection{Proof of Theorem~\ref{thm:polar}}
	Let $E=-DZ=-DQH$, and differentiate $Z=QH$ as $E=\dot QH+Q\dot H$. Differentiating $Q^\top Q=I$ gives $\Omega=Q^\top\dot Q$ skew-symmetric. Multiplication by $I-QQ^\top$ yields
	\[
	(I-QQ^\top)\dot Q=(I-QQ^\top)EH^{-1}=-(I-QQ^\top)DQ.
	\]
	Taking the skew part of $Q^\top E=\Omega H+\dot H$ yields
	\[
	H\Omega+\Omega H=Q^\top E-E^\top Q=HC-CH.
	\]
	This is the standard Sylvester representation of the polar derivative \citep{gawlik2016polar}. Since $H\succ0$, its solution is unique. In the eigenbasis of $H$,
	\[
	(V^\top\Omega V)_{ij}
	=\frac{\sigma_i-\sigma_j}{\sigma_i+\sigma_j}\widetilde C_{ij}.
	\]
	The normal component $-(I-QQ^\top)DQ$ is Frobenius-orthogonal to $Q\Omega$, and multiplication by $Q$ preserves the Frobenius norm of an $n\times n$ matrix. This proves Eq.~\eqref{eq:polar-energy}. Both terms vanish precisely under the two stated conditions. Because the spectral ratios have magnitude at most one,
	\[
	\norm{L_D}_F^2\leq\norm{(I-QQ^\top)DQ}_F^2+\norm C_F^2
	=\norm{DQ}_F^2.
	\]
	Uniform components of $D$ add $aI$ to $C$ and nothing to its commutator with $H$, and have no normal component. Overall rescaling of $Z$ scales all singular values equally and leaves $Q$ and every ratio unchanged. These observations prove Eq.~\eqref{eq:polar-bound}. For the uncompensated derivative, use
	$DQ=(I-QQ^\top)DQ+QC$ and $\inner{C}{\Omega}=0$ to obtain Eq.~\eqref{eq:uncompensated-energy}. Applying the same derivation to the transposed down matrix changes the sign, not the energy.
	
	The full-rank condition ensures a differentiable polar factor. At rank-deficient inputs, the finite-NS derivative is instead computed by the matrix recurrence in Appendix~\ref{app:ns-matrix-jvp}.
	
	\paragraph{Uncompensated response.}
	Without the row-rate compensation, the first-order pulled-back up-side defect is $L_D-DQ$. Orthogonality of the symmetric and skew-symmetric components gives
	\begin{equation}
		\norm{L_D-DQ}_F^2=4\norm{(I-QQ^\top)DQ}_F^2+\norm{C}_F^2+\norm{\Omega}_F^2.
		\label{eq:uncompensated-energy}
	\end{equation}
	This separates the tangent-scaling contribution from the polar shape response. Its effect on a network still requires the observable projection.
	
	\subsection{Proof of the canonicalized null}
Canonicalization uses $s_i^\star=-\theta_i/2$, transports the full state, and equalizes paired norms on the nonzero-norm stratum.
	Define $\mathcal C(S)=\rho_{-\theta(W)/2}S$ on the nonzero-norm stratum and
	\begin{equation}
		\Psi_t=\mathcal C\circ\Phi_t\circ\mathcal C.
		\label{eq:canonical-wrapper}
	\end{equation}
	This modified learning rule supplies an exact-arithmetic implementation null.
	
	On the nonzero-norm stratum, $\theta(G_sW)=\theta(W)+2s$ gives
	\[
	\mathcal C(\rho_sS)
	=\rho_{-\theta(G_sW)/2}\rho_sS
	=\rho_{-\theta(W)/2}S=\mathcal C(S).
	\]
	Therefore $\mathcal C\Phi_t\mathcal C(\rho_sS)=\mathcal C\Phi_t\mathcal C(S)$. Repeating this equality gives identical canonicalized states at every step. The statement requires full-state canonicalization both before the first update and at subsequent canonicalization calls. Retained buffers, clipped canonical doses, unmatched stochasticity, and finite arithmetic can each break the equality.
\subsection{Proof of Theorem~\ref{thm:response}}
	For a transported initial pulse, let $\widehat S_t(s)$ be the actual branch and set $\widetilde S_t(s)=\rho_{-sq}\widehat S_t(s)$. The dose is fixed along the continuation, so
	\[
	\widetilde S_{t+1}(s)=e^{-sK_q}\Phi_t(e^{sK_q}\widetilde S_t(s)),
	\qquad \widetilde S_0(s)=S_0.
	\]
	Differentiate the right-hand side at $s=0$ with its state argument fixed. The derivative is
	$-K_q\Phi_t(S_t)+D\Phi_t(S_t)K_qS_t=b_t(q)$. Differentiating through the varying state then gives $r_{t+1}=A_tr_t+b_t(q)$. Repeated substitution proves Eq.~\eqref{eq:response-sum}.
	
	For a retained-state pulse, the same conjugated step maps apply; only the initial condition differs:
	\[
	\widetilde S_0(s)=e^{-sK_q}e^{sK_q^{\rm ret}}S_0,
	\quad \partial_s\widetilde S_0(0)=(K_q^{\rm ret}-K_q)S_0.
	\]
	For example, in the up-side first moment this initial derivative is $+q_i m_{U,i:}$ and in the down-side first moment it is $-m_{D,:i}q_i$; second moments have twice the corresponding generator. Finally, gauge invariance gives $f(\widehat S_T(s))=f(\widetilde S_T(s))$, so its derivative is $Df(S_T)r_T$. This derivation is conditional on one exogenous input sequence. Exchanging the derivative and an expectation over sequences requires separate domination assumptions and is not needed for the paired estimand.
	
	\paragraph{Why state cannot be removed from the calculation.}
	Writing $A_t$ in weight--buffer blocks, a buffer perturbation $r_t=(0,r_t^h)$ produces a weight perturbation $A_t^{Wh}r_t^h$ at the next step. Current outputs ignore $h$, but later outputs can depend on it. Deleting the optimizer buffers from $S$ generally destroys the Markov description needed by the recurrence.
	
	\subsection{One-step projection and the KL expansion}
\label{app:projection-proof}
Write $J_f$ for the Jacobian of the observable $f$. Pulling the transported one-step branch back leaves the base weights unchanged and shifts the next weights by $-\delta_s$. Function invariance therefore gives
\begin{equation}
 \Delta f=f(W^+-\delta_s)-f(W^+).\label{eq:function-identity}
\end{equation}
	\begin{proposition}[Observable projection]
		\label{prop:observable}
		If $J_f$ is $L_J$-Lipschitz on the connecting segment,
		\begin{equation}
			\Delta f=-J_f(W^+)\delta_s+R_s,\qquad \norm{R_s}\leq\tfrac12L_J\norm{\delta_s}^2.
			\label{eq:observable-bound}
		\end{equation}
	\end{proposition}
	
	Linearity of $G_s$ and function invariance give Eq.~\eqref{eq:function-identity}. The fundamental theorem of calculus yields
	\[
	f(W^+-\delta)-f(W^+)=-\int_0^1J_f(W^+-t\delta)\delta\,dt.
	\]
	Subtract $-J_f(W^+)\delta$ and apply the Jacobian Lipschitz bound to obtain
	$\norm{R}\leq\int_0^1 L_Jt\norm{\delta}^2dt=\frac12L_J\norm{\delta}^2$.
	For logits $z$ and softmax probabilities $p$, the Hessian of log-sum-exp is
	$F=\diag(p)-pp^\top$. Hence
	\[
	\KL\bigl(\operatorname{softmax}(z)\,\|\,
	\operatorname{softmax}(z+\Delta z)\bigr)
	=\tfrac12\Delta z^\top F\Delta z+O(\norm{\Delta z}^3).
	\]
	Putting $\Delta z=\mathcal R_Ts+O(\norm{s}^2)$ and averaging over the fixed evaluation set proves Eq.~\eqref{eq:kl-response}. Smoothness through the finite training horizon and locally bounded derivatives are assumed. The KL includes the full vocabulary at each position of the fixed probe set.
	
	\subsection{A scalar counterexample}
\begin{proposition}[Identical commutator, different function-response order]
		\label{prop:counterexample}
		For $f(u,d)=ud$, $u,d>0$, let both scalar polar updates have the same nonzero sign $\sigma$, so $u^+=u-\eta\sigma$ and $d^+=d-\eta\sigma$. Reciprocal scaling gives the same per-side $\kappa=2\tanh(|s|/2)$ for every $u,d$, but
		\begin{equation}
			\Delta f=-\eta\sigma[(e^s-1)u+(e^{-s}-1)d].
			\label{eq:scalar-response}
		\end{equation}
		For $u=d=a$, this is $-2\eta\sigma a(\cosh s-1)=O(s^2)$; for $u\ne d$, it generally has a nonzero $O(s)$ term.
	\end{proposition}
	Thus the same commutator can accompany $O(s^4)$ or $O(s^2)$ predictive KL under a nondegenerate logit readout. Because any function of the commutator alone assigns both cases the same value, no such function can serve as a universal proxy for predictive change. Appendix~\ref{app:second-order} states the corresponding local expansion when the first-order readout vanishes.

	The transformed one-step product is $(e^su-\eta\sigma)(e^{-s}d-\eta\sigma)$, whereas the control product is $(u-\eta\sigma)(d-\eta\sigma)$. Subtraction proves Eq.~\eqref{eq:scalar-response}. Equal signs occur, for example, under the squared loss $\frac12(ud-y)^2$ when $u,d>0$ and $ud\ne y$, with zero initial momentum. Since the pulse preserves $ud$, it preserves both gradient signs.
	
	When $u=d=a$, the linear term cancels and the leading change is $-\eta\sigma a s^2$. For two-class logits $(f,0)$ with a nondegenerate base probability $p$, the KL leading term is
	$\frac12p(1-p)\eta^2a^2s^4$. For $u\ne d$, the generic leading KL term is quadratic in $s$. All cases share the same degree-zero parameter commutator. The shared commutator therefore leaves the order of predictive change undetermined.
\subsection{Interpreting the state decomposition}
	\label{app:response-reading}
	Let $P_{T:k}=A_{T-1}\cdots A_k$ with $P_{T:T}=I$. Substitution of $b_k=A_kK_qS_k-K_qS_{k+1}$ gives the telescoping identity
	\begin{align}
		\sum_{k=0}^{T-1}P_{T:k+1}b_k&=P_{T:0}K_qS_0-K_qS_T,\label{eq:telescope-response}\\
		r_T&=P_{T:0}(r_0+K_qS_0)-K_qS_T.\nonumber
	\end{align}
	For a gauge-invariant observable, $Df(S_T)K_qS_T=0$. Hence the observable response is exactly the chain rule applied to the initial extended-state perturbation followed by training. The time-resolved forcing terms locate noncommutation in pulled-back coordinates. The state distinction is explicit: transport and retention give different initial extended-state perturbations despite identical current weights in their treated coordinates.
	
\paragraph{Computational form of the telescoping identity.}
Adding $K_qS_{t+1}$ to $r_{t+1}=A_tr_t+A_tK_qS_t-K_qS_{t+1}$ gives Eq.~\eqref{eq:direct-jvp}. Thus the direct route initializes the actual intervention tangent and applies one full-state JVP per control step. The explicit route separately propagates initial memory and adds $b_t$ at each step; it subtracts quantities involving $K_qS_t$ and can exhibit different cancellation. Both routes use the same conditioned $\Phi_t$ and gauge-invariant terminal readout. Their comparison tests numerical consistency between two evaluations of the same mathematical response. The response checks also compare to actual paired paths and to a chain of finite-difference JVPs, with all denominators specified in Appendix~\ref{app:convergence}.

\begin{table}[!htbp]
\centering\small
\caption{Libra response computation. Every step fixes the state convention and the implemented training rule. The matrix decomposition diagnoses the update mechanism; the full-state calculation propagates its observable effect.}
\label{tab:workflow}
\begin{tabularx}{\linewidth}{@{}lX@{}}\toprule
Stage & Computation and output\\\midrule
1. Intervention & Specify $q$, dose $s$, retained/transported history, and paired data and arithmetic.\\
2. Update mechanism & Compute the compensated NS/polar derivative and restore original-rule defects with Eq.~\eqref{eq:bridge-original}.\\
3. State propagation & Along $S_{t+1}=\Phi_t(S_t)$, propagate $\xi_{t+1}=D\Phi_t(S_t)\xi_t$; independently accumulate $r_{t+1}=A_tr_t+b_t$.\\
4. Predictive readout & Project $r_T$ or $\xi_T$ through the logit Jacobian; use Fisher for KL and the loss gradient for signed loss.\\
5. Validation & Compare direct/forcing AD, path differences across $h$, finite doses across $s$, and matched numerical null controls.\\\bottomrule
\end{tabularx}
\end{table}
\FloatBarrier

\subsection{A vanishing first-order readout is a local degeneracy}
\label{app:second-order}
Let the scalar-dose continued logits $z_T(s)$ be three times continuously differentiable and suppose $z_T'(0)=0$ on the probe set. Then $z_T(s)-z_T(0)=\frac12s^2z_T''(0)+O(s^3)$, and
\begin{equation}
 \mathbb E_x\KL(p_T(x)\|p_T^{(s)}(x))
 =\frac{s^4}{8}\mathbb E_x[z_T''(0,x)^\top F_xz_T''(0,x)]+O(|s|^5).
\end{equation}
This expansion explains the scalar counterexample: a vanishing first-order logit response can leave a nonzero second-order response at finite dose.
\subsection{A dose-composition identity for implementation audits}
	For the linear extended-state action define the finite defect $\mathcal D_s(S)=\Phi^{(s)}(S)-\Phi(S)$. The abelian group law gives the exact identity
	\begin{equation}
		\mathcal D_{s+r}(S)=\rho_{-r}\mathcal D_s(\rho_rS)+\mathcal D_r(S).
		\label{eq:cocycle}
	\end{equation}
	Indeed, $\Phi^{(s+r)}=\rho_{-r}\Phi^{(s)}\rho_r$; substitute $\Phi^{(s)}=\Phi+\mathcal D_s$ and use linearity of $\rho_{-r}$. This is a standard conjugation identity specialized to the audit. Comparing a composed pulse with its combined-dose counterpart tests state-map composition without assuming that optimizer effects add linearly at finite dose.

\FloatBarrier
\section{Finite Newton--Schulz Response}
\label{app:ns-calculus}
\subsection{The heterogeneous response of a finite NS polynomial}
	\label{app:ns-response}
	The following calculation gives the finite-NS matrix derivative used in the mechanism evaluation, including the normalizer derivative. Its SVD-free form below extends computation to repeated spectra and rank-deficient inputs on a fixed branch.
	
	\begin{proposition}[Finite-polynomial response under a multiplicative intervention]
		\label{prop:finite-ns}
		Let $Z=U\Sigma V^\top\in\mathbb R^{m\times n}$, $m\ge n$, have positive, distinct singular values $\sigma_i$. Let $r=\norm{Z}_F$, and let $n(r)>0$ be a differentiable scalar normalizer near $r$. Define
		\begin{align}
			x_i&=\sigma_i/n(r),\qquad y_i=\gamma p_5(x_i),\qquad
			\mathcal A_5(Z)=U\diag(y_i)V^\top,\label{eq:ns-spectral-map}\\
			p_0(x)&=x,\qquad p_{k+1}(x)=a p_k(x)+b p_k(x)^3+c p_k(x)^5,
			\quad k=0,\ldots,4.\nonumber
		\end{align}
		The multiplier $\gamma$ is fixed along the intervention. For $Z(s)=e^{-sD}Z$, $D=\diag(q)$, put
		\begin{equation}
			C=U^\top DU,\qquad
			\mu=\sum_j\frac{\sigma_j^2}{r^2}C_{jj},\qquad
			\tau=\frac{r n'(r)}{n(r)}.
		\end{equation}
		Then
		\begin{align}
			\dot y_i&=-\gamma x_i p_5'(x_i)(C_{ii}-\tau\mu),\label{eq:ns-normalizer}\\
			\dot{\mathcal A}_5&=\bigl[N+UB\bigr]V^\top,
			\qquad N=-(I-UU^\top)DU\diag(y_i),\label{eq:ns-full-derivative}\\
			B_{ii}&=\dot y_i,\qquad
			B_{ij}=C_{ij}\frac{(\sigma_i^2+\sigma_j^2)y_j-2\sigma_i\sigma_j y_i}
			{\sigma_i^2-\sigma_j^2}\quad(i\ne j).\label{eq:ns-b-entries}
		\end{align}
		In particular, there is an orthogonal energy decomposition
		\begin{equation}
			\norm{\dot{\mathcal A}_5}_F^2
			=\norm{N}_F^2+\sum_i\dot y_i^2+\sum_{i\ne j}|B_{ij}|^2.
			\label{eq:ns-energy}
		\end{equation}
	\end{proposition}
	\begin{proof}
		Write $E=\dot Z=-DU\Sigma V^\top$. The singular-value differential is
		$\dot\sigma_i=(U^\top EV)_{ii}=-C_{ii}\sigma_i$ and
		$\dot r=\inner{Z}{E}/r=-r\mu$. Therefore
		$\dot x_i=-x_i(C_{ii}-\tau\mu)$, proving Eq.~\eqref{eq:ns-normalizer} by the chain rule.
		For the vector part, $U^\top EV=-C\Sigma$. The left-vector component normal to the column space is $-(I-UU^\top)DU$; multiplying it by the output amplitudes gives $N$. Let $A=U^\top\dot U$ and $G=V^\top\dot V$, both skew-symmetric. The off-diagonal part of the differentiated SVD gives
		\begin{equation}
			A_{ij}=C_{ij}\frac{\sigma_i^2+\sigma_j^2}{\sigma_i^2-\sigma_j^2},
			\qquad
			G_{ij}=C_{ij}\frac{2\sigma_i\sigma_j}{\sigma_i^2-\sigma_j^2}.
		\end{equation}
		Differentiating $U\diag(y)V^\top$ yields $B=A\diag(y)+\diag(\dot y)-\diag(y)G$, which gives Eq.~\eqref{eq:ns-b-entries}. Finally, $U^\top N=0$; inside $B$, diagonal and off-diagonal entries are Frobenius-orthogonal. This proves Eq.~\eqref{eq:ns-energy}.
	\end{proof}
	
	\paragraph{Normalizer and implementation scope.}
	The LM NS5 implementation and its FP64 JVP reference use $n(r)=\max(r,10^{-7})$. Thus $\tau=1$ for $r>10^{-7}$, where the main-text formula applies, and $\tau=0$ for $0<r<10^{-7}$; the switching boundary is excluded. An additive normalization constant instead gives $n(r)=r+\epsilon$ and $\tau=r/(r+\epsilon)$. Recomputing norm matching after the pulse would add a $\dot\gamma p_5(x_i)$ term and is not the frozen-factor control. For repeated singular values, the displayed SVD fractions should be replaced by a continuous matrix-derivative calculation, not evaluated with a zero denominator. The calculation is evaluated in FP64 on the specified smooth branch.
	
	\paragraph{Connection to the exact polar and the observed discrepancy.}
	For the frozen norm match, $N^{\rm P}=-\alpha(I-UU^\top)DU$ and $B^{\rm P}_{ij}=\alpha C_{ij}(\sigma_i-\sigma_j)/(\sigma_i+\sigma_j)$ with zero diagonal. Subtracting these components gives Eq.~\eqref{eq:gap-energy-main}, the energy of the derivative difference rather than a difference of energies.

Set all output amplitudes to $y_i=1$. Their derivatives vanish, and
	$B_{ij}=C_{ij}(\sigma_i-\sigma_j)/(\sigma_i+\sigma_j)$; Eqs.~\eqref{eq:ns-full-derivative}--\eqref{eq:ns-energy} reduce to the exact-polar formula. A finite polynomial instead has a spectral-amplitude response as well as different weights on the vector responses. Under $D=dI$ and $n(r)=r$, $C=dI$ and $\mu=d$, so every response term vanishes for both maps. The uniform control therefore tests a common invariance, while heterogeneous directions distinguish the two derivatives.
	
	\paragraph{Synthetic verification of the finite-NS derivative.}
	A deterministic float64 calculation checks the full derivative against symmetric differences on twenty $9\times5$ Gaussian matrices for each of $\epsilon\in\{0,10^{-7},0.2\}$, using $n(r)=r+\epsilon$, $\gamma=1.3$, five polynomial steps, and $h=2\times10^{-6}$. The coefficients are $(3.4445,-4.7750,2.0315)$. Maximum relative derivative error is $1.47\times10^{-9}$ and maximum energy residual is $2.85\times10^{-14}$ across these sixty checks. These synthetic checks verify the derivative calculation.

\subsection{An SVD-free derivative and the NS--polar difference}
\label{app:ns-matrix-jvp}
Let $E=\dot Z$ and $r=\norm{Z}_F$. Write the implemented normalizer as $n=\max(r,\varepsilon)$ with $\varepsilon>0$, and set
\begin{equation}
 X_0=Z/n,\qquad H_0=E/n-Z\dot n/n^2,\qquad
 \dot n=\begin{cases}\langle Z,E\rangle/r,&r>\varepsilon,\\0,&r<\varepsilon.\end{cases}\label{eq:ns-jvp-start}
\end{equation}
Below the floor this formula includes $Z=0$: normalization is locally constant, so $H_0=E/\varepsilon$. The branch boundary $r=\varepsilon$ is excluded. With fixed polynomial coefficients and a fixed scale $\gamma$, define for $k=0,\ldots,4$
\begin{align}
 G_k&=X_k^\top X_k,& \dot G_k&=H_k^\top X_k+X_k^\top H_k,\nonumber\\
 P_k&=aI+bG_k+cG_k^2,&
 \dot P_k&=b\dot G_k+c(\dot G_kG_k+G_k\dot G_k),\nonumber\\
 X_{k+1}&=X_kP_k,& H_{k+1}&=H_kP_k+X_k\dot P_k,\label{eq:ns-jvp-recur}\\
 \mathcal A_5(Z)&=\gamma X_5,&D\mathcal A_5(Z)[E]&=\gamma H_5.\nonumber
\end{align}
These formulas follow directly from the product rule, including both orders in the derivative of $G_k^2$. They can equivalently be evaluated with a left Gram matrix and transposition, as in the stored implementation. Each finite matrix step is polynomial; the normalization is smooth on either open branch. Consequently the total finite-NS derivative exists at repeated singular values and rank-deficient inputs on these branches. This conclusion concerns the real-valued finite-NS map, evaluated numerically in FP64. With a general differentiable positive normalizer $n(r)$, replace $\dot n$ by $n'(r)\langle Z,E\rangle/r$ away from $r=0$.

For the multiplicative direction use $E=-DZ$. Subtracting the frozen matched polar derivative from Proposition~\ref{prop:finite-ns} yields Eq.~\eqref{eq:gap-main}. Since $U^\top\Delta N=0$ and $U,V$ have orthonormal columns, its squared Frobenius norm is $\norm{\Delta N}_F^2+\norm{B-B^{\rm P}}_F^2$. The polar diagonal is zero. Splitting the remaining matrix into diagonal and off-diagonal entries proves Eq.~\eqref{eq:gap-energy-main}; differentiating $\alpha$ would invalidate this fixed-comparator identity.

\paragraph{Degenerate spectral blocks.}
For full-column-rank $Z$, partition indices into exact equal-singular-value blocks $I_a$. Compute the total derivative using Eq.~\eqref{eq:ns-jvp-recur}, subtract the polar derivative, and form $B^\Delta=U^\top\Delta\dot A V$ and the normal component $\Delta N=(I-UU^\top)\Delta\dot A V$. A basis-invariant split is
\begin{equation}
 \norm{\Delta\dot A}_F^2=\norm{\Delta N}_F^2+
 \sum_a\norm{B^\Delta_{I_aI_a}}_F^2+
 \sum_{a\ne b}\norm{B^\Delta_{I_aI_b}}_F^2.\label{eq:block-gap}
\end{equation}
Rotating singular vectors jointly inside any equal-value block applies orthogonal left/right factors to these blocks and preserves their Frobenius norms. Individual diagonal and off-diagonal shares inside a repeated block need not be invariant. The recorded numerical grouping uses $|\sigma_i-\sigma_j|\le10^{-10}\sigma_{\max}$; for the flat, gap, and repeated-tail constructions this groups the prescribed repeated values. Threshold grouping of merely nearby values is a numerical reporting convention, not an additional exact symmetry. The finite-NS total derivative also covers rank-deficient inputs; the matched-polar comparison uses full rank.

\FloatBarrier
\section{Observable Interference and Numerical Resolution}
\label{app:observable-resolution}
\subsection{Direction-sensitive projection and memory interference}
\label{app:observable-reading}
For a fixed probe, $H_f=\mathbb E_x[J_f^\top F_xJ_f]$ gives
\begin{equation}
 \KL=\tfrac12\delta^\top H_f\delta+O(\norm{\delta}^3)
 =\tfrac12\norm{\delta}^2g(\delta)+O(\norm{\delta}^3),\qquad
 g(\delta)=\frac{\delta^\top H_f\delta}{\norm{\delta}^2}.\label{eq:directional-gain}
\end{equation}
A zero eigenvalue of the response Gram matrix indicates first-order insensitivity on the fixed probe set. Signed loss uses its own gradient readout. A scalar proxy fitted to update norms replaces $g(\delta)$ by a constant fitted on its calibration directions. Applying this proxy across directions or checkpoints therefore requires revalidation. Appendices~\ref{app:supp-e3} and~\ref{app:probe-robustness} compare projection with calibrated scalar proxies on held-out independent runs, where a proxy can rank cases well yet misjudge their magnitude.

Let $a(x)$ and $b(x)$ be the forcing and initial-memory logit tangents, and $\langle a,b\rangle_F=\mathbb E_x[a(x)^\top F_xb(x)]$. Expanding the squared Fisher norm gives
\begin{equation}
 \KL_{\rm full}-\KL_{\rm forcing}
 =s^2\langle a,b\rangle_F+\tfrac12s^2\norm{b}_F^2+O(|s|^3).\label{eq:memory-interference}
\end{equation}
Because the cross term can take either sign, retained memory can decrease the local predictive distance as well as increase it. Memory belongs to the retained-state response whether or not it lowers a particular finite-dose error, so Appendix~\ref{app:supp-memory} reports the signed cross term and the full-versus-forcing prediction errors separately.

\subsection{Derivative resolution and finite-dose remainder}
\label{app:resolution-reading}
Let $z_T(s)$ be the exact-arithmetic logits under the specified rule, $v_T=z_T'(0)$, $\widehat v_{T,h}$ a numerical derivative, and $d_T(s)=z_T(s)-z_T(0)$. Then
\begin{equation}
 d_T(s)-s\widehat v_{T,h}=
 \underbrace{d_T(s)-sv_T}_{\text{finite-dose remainder}}+
 \underbrace{s(v_T-\widehat v_{T,h})}_{\text{derivative-estimation error}}.\label{eq:prediction-budget}
\end{equation}
A comparison with a finite-precision branch also includes its arithmetic discrepancy. Small derivative error does not remove the finite-dose remainder, while a large remainder alone cannot diagnose a faulty derivative.
A standard finite-difference bound further separates truncation from arithmetic. Suppose $z_T$ has third directional derivative norm bounded by $M_{3,T}$ on $[-h,h]$, and each evaluated endpoint has error at most $\varepsilon_{\pi,T}$. For the symmetric estimate,
	\begin{equation}
		\norm{\widehat v_{T,h}-v_T}
		\leq \frac{M_{3,T}}{6}h^2+\frac{\varepsilon_{\pi,T}}{h}.
		\label{eq:fd-resolution}
	\end{equation}
	Taylor's theorem bounds the symmetric-difference truncation; the two endpoint errors contribute at most $2\varepsilon_{\pi,T}/(2h)$. For positive constants independent of $h$, the upper bound is minimized at $h=(3\varepsilon_{\pi,T}/M_{3,T})^{1/3}$. Below this step the arithmetic term dominates the bound, so a smaller $h$ can increase the error, as the late-checkpoint checks in Appendix~\ref{app:bridge-experiment} show between $h=10^{-7}$ and $10^{-8}$. Because its constants are not fitted, the bound explains the competing truncation and arithmetic terms, while the response experiments choose step sizes by empirical scans. With $\norm{z_T''}\le M_{2,T}$,
	\begin{equation}
		\norm{d_T(s)-s\widehat v_{T,h}}
		\leq \tfrac12 M_{2,T}s^2+|s|\norm{v_T-\widehat v_{T,h}}.
		\label{eq:finite-dose-budget}
	\end{equation}
\subsection{Amplification and numerical controls}
	\label{app:numerical}
	Let the unperturbed reference satisfy $S_{t+1}=\Phi_t(S_t)$, and let the pulled-back perturbed implementation obey
	\[
	\widetilde S_{t+1}=\Phi_t^{(s)}(\widetilde S_t)+\nu_t,
	\qquad e_t=\widetilde S_t-S_t.
	\]
	The term $\nu_t$ represents the numerical discrepancy relative to this exact reference; in a paired finite-precision analysis both branches' injections must be tracked. Suppose $\Phi_t^{(s)}$ is $L_t$-Lipschitz on the relevant segment. Adding and subtracting $\Phi_t^{(s)}(S_t)$ gives
	\begin{equation}
		\norm{e_T}\leq\left(\prod_{j=0}^{T-1}L_j\right)\norm{e_0}
		+\sum_{k=0}^{T-1}\left(\prod_{j=k+1}^{T-1}L_j\right)
		\bigl(\norm{\mathcal D_{s,t=k}(S_k)}+\norm{\nu_k}\bigr).
		\label{eq:finite-bound}
	\end{equation}
	This deterministic bound is generally loose. Its role is logical: exact optimizer non-equivariance and arithmetic error are both injected into a dynamical amplifier, so a large endpoint difference cannot be attributed by comparing it only with the initial function error. A numerical null with the same error norm but a different direction may also amplify differently. The numerical evaluation therefore compares several matched controls with distinct perturbation directions.

\FloatBarrier
\clearpage
\section{Additional Visualizations of the Main Experiments}
\label{app:visual-supplement}
The four figures below re-plot measurements reported in Section~\ref{sec:experiments} so that the patterns behind the summary numbers become visible. The first locates the finite-NS mechanism across layers, and the other three follow its predictive consequences for finite interventions, probe budgets, and optimizer memory. Training seeds are the replication unit throughout.

\subsection{Layer variation in the finite-NS mechanism}
\label{app:visual-layer-reading}

\begin{figure}[!htbp]
\centering
\includegraphics[width=.94\linewidth]{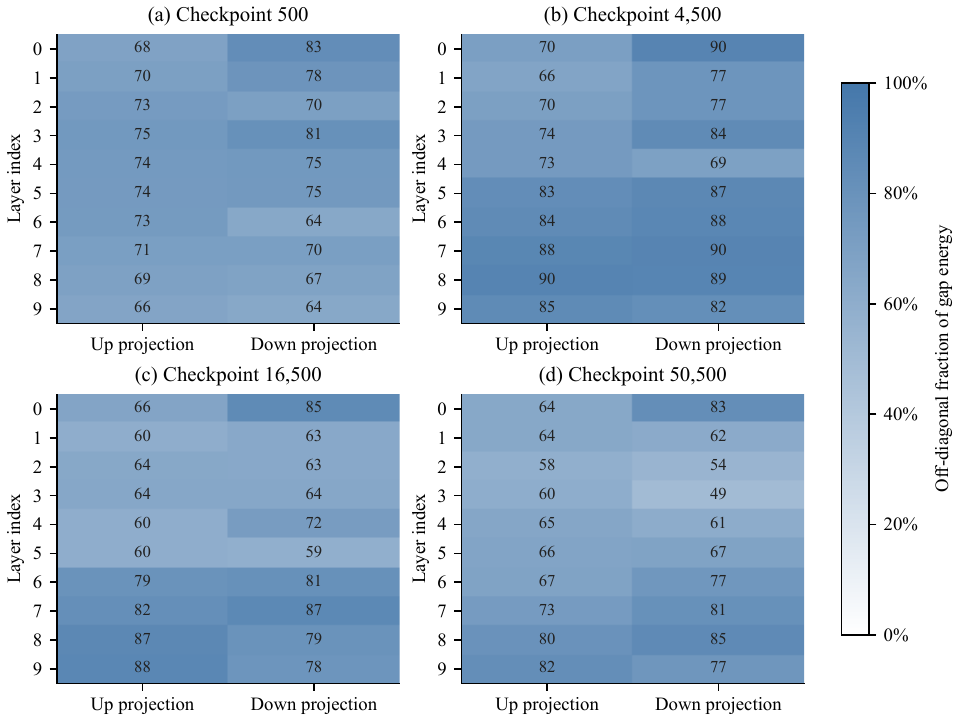}
\caption{Off-diagonal share of the NS5--polar derivative-difference energy by layer, projection, and checkpoint, in \%. Each cell divides summed off-diagonal energy by summed difference energy over three independent runs and 32 random directions (96 cases), and all panels share one color scale. The four checkpoints contain 7,680 cases.}
\label{fig:visual-layer}
\end{figure}

Compare cells across layers and between the up and down projections, then across checkpoints. The off-diagonal share appears in every layer and both projections, and its level shifts with the checkpoint. The seed--checkpoint range of $65.3$ to $82.1\%$ in Section~\ref{sec:mechanism} therefore reflects a network-wide pattern rather than a few dominant matrices. These shares remain matrix-space quantities. Figure~\ref{fig:component-bridge} shows how state propagation and observable projection reweight them.

\clearpage
\subsection{Agreement between local predictions and finite interventions}
\label{app:visual-parity-reading}
\begin{figure}[!htbp]
\centering
\includegraphics[width=\linewidth]{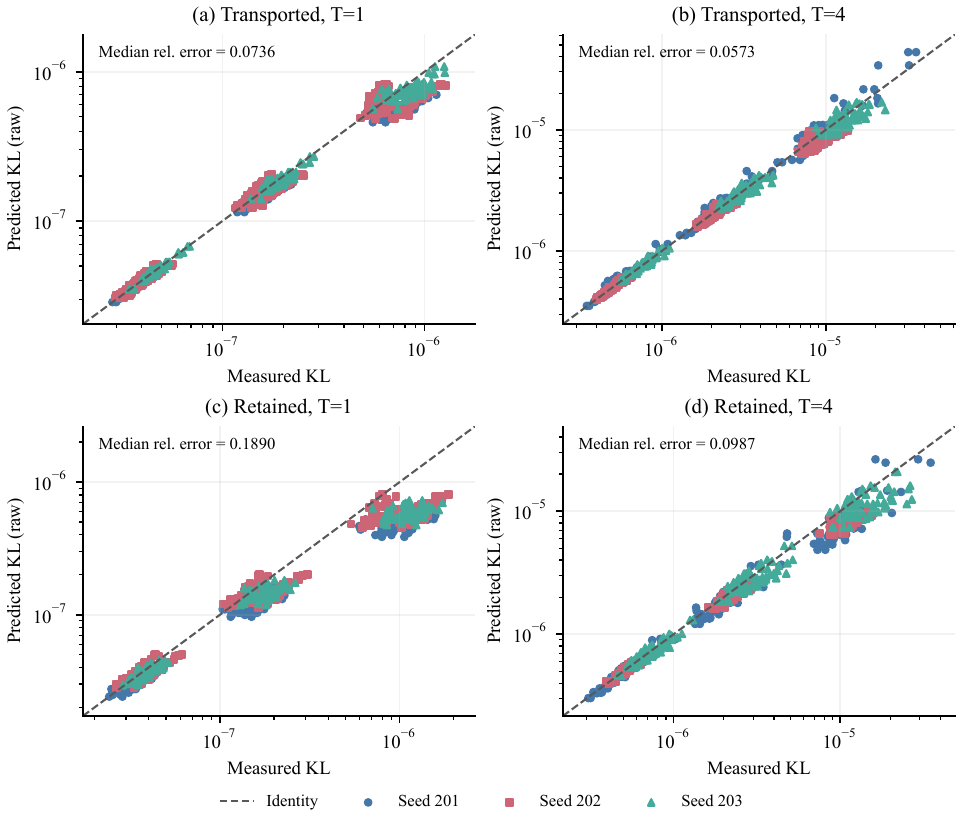}
\caption{Raw predicted versus measured KL in the independent confirmation cohort, with no calibration applied. Each panel contains 576 records from held-out independent runs 201--203, two directions, sixteen probe windows, and six signed doses, and windows and doses within a seed are dependent. The dashed line marks equality. Annotations give the pooled recordwise median relative error, which differs from the mean of run medians in Table~\ref{tab:confirmation-main}. All plotted KL values are positive.}
\label{fig:visual-parity}
\end{figure}

A point on the dashed line is an exact prediction, and its distance from the line is the raw prediction error. Transported predictions stay close to equality across the tested doses, with pooled median relative error $0.07365$ at one step, whereas retained history produces larger deviations, with $0.1890$. Without any fitted factor, full-state propagation (Eq.~\eqref{eq:direct-jvp}) and the Fisher readout (Eq.~\eqref{eq:kl-response}) thus predict finite interventions under the independent protocol of Section~\ref{sec:confirmation}. This agreement covers the 500-step checkpoints, the tested doses, and $T=1,4$. Section~\ref{sec:bridge-experiment} and Appendix~\ref{app:convergence} show where it breaks down at a later checkpoint and at longer horizons.

\clearpage
\subsection{Direction information across probe budgets}
\label{app:visual-budget-reading}
\begin{figure}[!htbp]
\centering
\includegraphics[width=\linewidth]{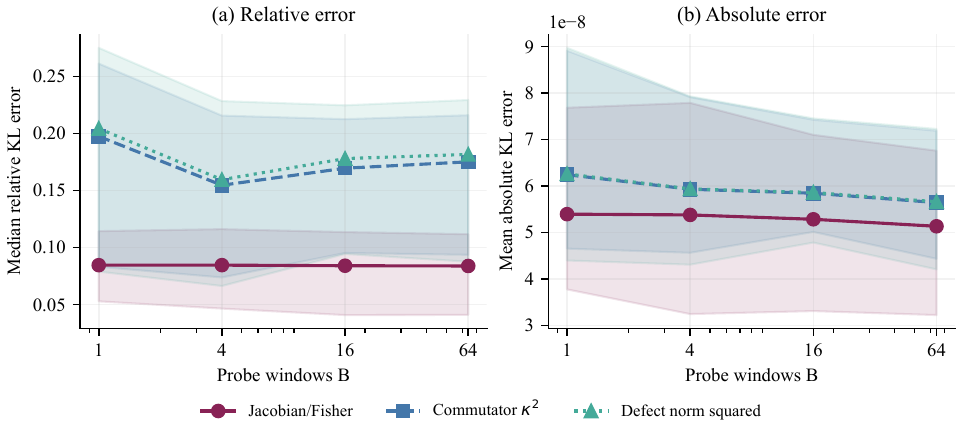}
\caption{Probe-budget dependence of transported one-step prediction for Jacobian/Fisher and two calibrated scalar proxies, each with its separately locked coefficient. For each run and budget, a metric is first averaged over five fixed probe draws. Lines average the three run summaries, and bands span their minimum and maximum as descriptive run ranges rather than confidence intervals. Panels report (a) median relative KL error and (b) mean absolute KL error under the same nested budgets.}
\label{fig:visual-budget}
\end{figure}

In panel (a), compare the Jacobian/Fisher line with the two proxy lines at each budget. Projection has the lowest seed-averaged error at every budget, and its error is almost flat from one window to 64 ($0.0845$ to $0.0838$), so the advantage is already present with a single 256-token window. At $B=64$, the seed-averaged errors are $0.0838$ for Jacobian/Fisher, $0.1751$ for the calibrated commutator, and $0.1816$ for the calibrated defect norm. The bands overlap at this budget because a held-out run is easier for every predictor, yet projection is lower within each run in all twelve seed--budget combinations. This gap is consistent with the direction-dependent gain $g(\delta)$ of Eq.~\eqref{eq:directional-gain}, which a scalar defect magnitude cannot represent. Panel (b) gives a weaker result. Projection has the lower seed-averaged MAE, but one held-out run at $B=64$ favors the commutator (Appendix~\ref{app:probe-robustness}), so the absolute-error advantage depends on seed and budget.

\clearpage
\subsection{Optimizer memory and signed interference}
\label{app:visual-memory-reading}

\begin{figure}[!htbp]
\centering
\includegraphics[width=\linewidth]{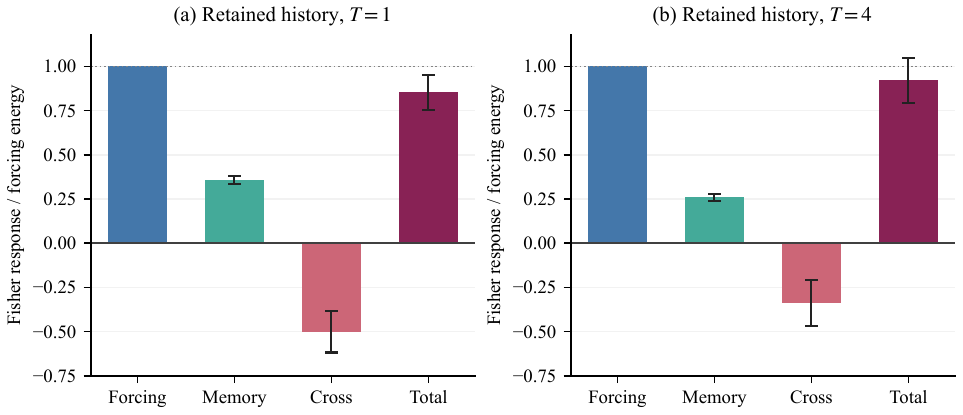}
\caption{Signed memory interference under retained history. Tangent measurements repeated across doses are deduplicated to give 32 direction--window observations per run and horizon. Within each run, each component is averaged over these observations and divided by the mean forcing energy. Bars show the mean of these ratios across three independent runs. Error bars indicate $\pm 1$ sample standard deviation. The signed cross term is $2\langle v_{\rm forcing},v_{\rm memory}\rangle_F$, and total equals forcing plus memory plus cross.}
\label{fig:visual-memory}
\end{figure}

Read the cross bar for its sign and the total bar against the forcing reference of one. The cross term is negative, so the propagated initial memory partly opposes the forcing response in Fisher geometry, and at $T=1$ it is negative in all 96 windows. This is the interference recorded by the cross term of Eq.~\eqref{eq:component-fisher}, and it arises because retention adds the initial-mismatch term of Eq.~\eqref{eq:response-sum} to the ongoing forcing. At $T=4$, the mean total remains below one, but in one run the memory self energy outweighs the negative cross term and raises the total above one. Lower local energy also does not imply a better finite-dose prediction. Including memory improves one-step prediction in 74/96 cases at $s=+0.03125$ but in only 11/96 at $s=-0.125$ (Appendix~\ref{app:supp-memory}). The memory term therefore changes the local retained-state response, whereas whether it improves a given finite-dose prediction depends on dose.
\FloatBarrier

\section{Core Experimental Protocols and Additional Checks}
\label{app:core-experiments}\label{app:repro}
This appendix first states the setup and reporting conventions shared by all experiments and then gives one protocol per evidence cohort, in the order of the claims they support.

\subsection{Shared setup, metrics, and reporting}
\paragraph{Model and data.}
The core experiments use a bias-free decoder with 106,568,640 parameters, ten layers, width 576, SwiGLU width 2048, twelve attention heads, the GPT-2 vocabulary of 50257 tokens, and zero dropout. Training batches come from a fixed GPT-2-tokenized FineWeb-Edu shard of 128M tokens with batch size eight and sequence length 256, and probe windows come from its 25000-window validation split. Checkpoints store the weights, all optimizer history, and the data cursor. one calibration run and three held-out runs provide 500-step training prefixes run with BF16 autocast and FP32 state. three independent runs provide checkpoints at total training cursors 500, 4500, 16500, and 50500, where the later cursors add 4000, 16000, and 50000 continuation steps to the 500-step prefix.

\paragraph{Optimizer.}
Muon updates the 48,660,480 transformer-block matrix parameters and treats Q, K, and V as separate logical matrices. It uses base learning rate $0.02$ with the original rectangular-matrix scale, momentum $0.95$, and the unchanged Nesterov rule. NS5 applies five iterations with coefficients $(a,b,c)=(3.4445,-4.775,2.0315)$ and Frobenius normalizer $\max(\norm{Z}_F,10^{-7})$. The remaining 57,908,160 embedding, LM-head, and gain parameters use auxiliary Adam with learning rate $0.0003$, $(\beta_1,\beta_2)=(0.9,0.95)$, and $\epsilon=10^{-8}$. Diagnostic continuations add no weight decay or clipping.

\paragraph{Diagnostic realization.}
Mechanism and local-response diagnostics keep the state and NS5 in FP64 and use high-precision RMSNorm, deterministic math attention, and disabled TF32. The numerical controls in Appendix~\ref{app:e4} add FP32, BF16, and FP16 strata. Paired branches share the data sequence, random stream, schedule, and arithmetic, so each measured response is the conditional estimand in Eq.~\eqref{eq:estimand}. Runs use NVIDIA H200 GPUs, Python 3.10.12, and PyTorch 2.6.0+cu124.

\paragraph{Metrics.}
All KLs use natural logarithms and the full vocabulary. KL averages all logit positions of a window, including the last, whereas signed next-token loss averages only positions with labels. A record's relative KL error divides its absolute error $|\widehat{\KL}-\KL|$ by $\max(|\KL|,10^{-20})$. MAE averages absolute errors over a group, and Spearman $\rho$ uses average ranks for ties. Median relative error is taken over window records in the confirmation, whereas the probe-robustness and component cohorts first average predicted and measured KL over windows within each case. The larger-dose exploratory cohort instead reports median absolute KL error and floors relative error by $\max(\KL,10^{-12})$. Signed-loss error is compared with a zero predictor, whose error is the absolute measured loss change, and KL calibration never enters this readout.

\paragraph{Replication unit and aggregation.}
Independent runs are the replication unit. Directions, windows, doses, and checkpoints index dependent cases within a run, so each table first reduces them within run as its caption states and then reports the mean and sample SD (denominator $n-1$) across runs. Relative error accordingly has two summaries. A pooled median takes one median over all evaluation records, whereas a mean of run medians averages the per-run medians. The text labels pooled values explicitly. For transported one-step confirmation, for example, the pooled median is $0.07365$ and the mean of run medians is $0.073$ (Table~\ref{tab:confirmation-main}).

\paragraph{Predictive-response cohorts.}
Table~\ref{tab:response-cohorts} lists the cohorts that measure predictive response. They answer different questions, follow their own fitting rules, and are never pooled. The memory analysis in Appendix~\ref{app:supp-memory} reuses retained-state records of the confirmation and exploratory cohorts.

\begin{table}[!htbp]
\centering\small
\setlength{\tabcolsep}{3pt}
\caption{Predictive-response cohorts. Independent runs are the replication unit, and directions, windows, and doses index dependent cases within a run. Doses are $s\in\pm\{0.03125,0.0625,0.125\}$ unless stated otherwise.}
\label{tab:response-cohorts}
\begin{tabularx}{\linewidth}{@{}>{\raggedright\arraybackslash}p{0.17\linewidth}YYYY@{}}
\toprule
Cohort & Independent runs and checkpoints & Directions and windows & Horizons and doses & Fitting rule\\\midrule
Independent confirmation (App.~\ref{app:e3}) & one calibration run and three held-out runs for evaluation, step 500 & 93001, 93002; windows 2048--2063 (calibration) and 4096--4111 (evaluation) & $T=1,4$ & Split fixed before execution; Fisher factors from the calibration run, locked before evaluation\\
Probe robustness (App.~\ref{app:probe-robustness}) & As in the confirmation & 93001, 93002; five draws of 64 validation windows, excluding the calibration and confirmation windows & $T=1,4$; budgets $B=1,4,16,64$ & Confirmation factors unchanged; proxy coefficients from the calibration run, locked before evaluation\\
Larger-dose exploratory (App.~\ref{app:supp-e3}) & one development run and two evaluation runs & 1729 (development), 2718 and 31415 (evaluation); sixteen disjoint windows per split & $T=1,4$; $s\in\pm\{0.125,0.25,0.5\}$ & Proxy coefficients from a diagnostic run; split imposed after execution\\
Convergence and dose range (App.~\ref{app:convergence}) & one diagnostic run, step 500 & 93001; windows 2048--2051 & $T=1,4,8,16,64$; $h=10^{-3},10^{-4},$ $10^{-5},10^{-6}$ & None\\
Component propagation (App.~\ref{app:bridge-experiment}) & three held-out runs at step 500; three independent runs at step 16500 & 95011--95014; windows 8192--8207 & $T=1,4$ & None\\
\bottomrule
\end{tabularx}
\end{table}

\paragraph{Records.}
The experiment record retains full-precision CSVs, raw traces, source versions, checkpoint and data hashes, the protocols, and the calibration lock; tables round values for display. Records are kept separately by cohort and by derivative step $h$. They include 780 step records and 131820 state-block records with input, label, cursor, and random-state hashes for the canonical audit, raw component energies for 960 layer/checkpoint/direction groups in the matrix evaluation, 960 window records covering all 240 state--$h$--$T$--dose combinations in the convergence scan, and within-run SDs across probe draws.

\subsection{Intervention, recurrence, and scale controls}
\label{app:e1}\label{app:supp-e1}
These controls verify three premises of the later measurements. The intervention must preserve the function, transport must make the optimizer recurrence consistent, and uniform-scale responses must follow Proposition~\ref{prop:homogeneous}.

\paragraph{Symmetry implementation.}
An architectural audit tests the reciprocal scaling on a 29.8M bias-free SwiGLU decoder (width 448, ten layers, seven heads, hidden width 1600, byte-level vocabulary) with a fixed TinyStories subset \citep{eldan2023tinystories}. Correct up/down scaling gives zero measured relative output error in float64, and the normalized residual of the orbit-gradient identity in Eq.~\eqref{eq:noether} has median $9.93\times10^{-16}$. The same recipe applied to the gate/down pair changes outputs by a median $24.3\%$ at factor two, with residual $0.279$, so the audit detects an incorrect symmetry. The reciprocal cancellation also holds with a GeGLU gate, because the gate is untouched.

\paragraph{Optimizer recurrence.}
The populated Muon audit separates the optimizer recurrence from the update map (Table~\ref{tab:recurrence-core}). At $s=0.5$, transport and zero momentum reduce the recurrence discrepancy from $0.358$ for heterogeneous and $0.33$ for uniform pulses under retention to $5.66$--$6.18\times10^{-8}$, whereas the joint polar and NS5 commutators lie between $0.485$ and $0.773$ in every row. The recurrence discrepancy thus reflects the initial state mismatch in Theorem~\ref{thm:response}, and the commutator reflects its ongoing non-equivariance. The joint commutator keeps the original joint normalization and is not the per-side quantity in Proposition~\ref{prop:homogeneous}. Immediately after the pulse, mean relative logit errors are $8.65\times10^{-16}$ (uniform) and $8.69\times10^{-16}$ (heterogeneous) in FP64, and $(1.68\pm0.18)\times10^{-7}$ and $(1.68\pm0.17)\times10^{-7}$ in isolated FP32 runs over three independent runs.
\begin{table}[!htbp]
\centering\small
\setlength{\tabcolsep}{3pt}
\caption{Populated-state recurrence audit at $s=0.5$ (mean $\pm$ sample SD across three independent runs). Recurrence reports the recurrence discrepancy. The polar and NS5 columns report joint update commutators with the original joint normalization and implemented arithmetic, which differ from the per-side quantity in Proposition~\ref{prop:homogeneous}. Zero-momentum rows also transport state.}
\label{tab:recurrence-core}
\begin{tabular}{llrrr}
\toprule
Profile & State & Recurrence & Polar joint & NS5 joint\\\midrule
Heterogeneous & Retained & $0.358\pm0.012$ & $0.605\pm0.00095$ & $0.61\pm0.0011$\\
Heterogeneous & Transported & $(6.18\pm0.016)10^{-8}$ & $0.722\pm0.002$ & $0.758\pm0.0012$\\
Heterogeneous & Zero momentum & $(5.67\pm0.022)10^{-8}$ & $0.727\pm0.0019$ & $0.773\pm0.0012$\\
Uniform & Retained & $0.33\pm0.01$ & $0.533\pm0.00045$ & $0.532\pm0.0015$\\
Uniform & Transported & $(6.16\pm0.02)10^{-8}$ & $0.485\pm2.9\times10^{-14}$ & $0.486\pm0.00018$\\
Uniform & Zero momentum & $(5.66\pm0.014)10^{-8}$ & $0.485\pm2.2\times10^{-13}$ & $0.487\pm0.00026$\\
\bottomrule
\end{tabular}
\end{table}

\paragraph{Uniform-scale controls.}
This experiment tests whether shared homogeneity explains the uniform-scale response and whether rate compensation removes it. It crosses doses $\pm\{0.125,0.25,0.5\}$ with exact polar, FP64 NS5, Frobenius-normalized momentum, and ordinary momentum on three populated checkpoints, with zero-dose update norms matched for each logical matrix and the matching factors frozen. At $|s|=0.5$, unchanged-rule commutators agree with the homogeneous predictions within $5.33\times10^{-15}$. Table~\ref{tab:null-main} compares each branch with its matched control by 16-step endpoint KL over 32 fixed contexts. Rate compensation reduces mean KL from $4.50\times10^{-3}$ for exact polar and $4.96\times10^{-3}$ for FP64 NS5 to the numerical floor, with maximum relative discrepancy $5.77\times10^{-12}$ over weights and all buffer families. Compensation lowers KL from $0.129$ to $5.50\times10^{-4}$ for normalized momentum and from $0.607$ to $0.012$ for ordinary momentum. With BF16 NS5, compensation leaves mean $\KL_{16}=3.88\times10^{-3}$, which serves as a separate finite-precision control.

\begin{table}[!htbp]
\centering\small
\setlength{\tabcolsep}{3pt}
\caption{Uniform-scale controls at $|s|=0.5$ and $T=16$. KL entries are mean $\pm$ sample SD across three independent runs after averaging the two dose signs within run; canonicalization uses the positive dose. Weight errors are maxima over all cases, and floor means that every relevant run-level $|\mathrm{KL}|$ is below $10^{-16}$. Comp. and Canon. denote rate compensation and canonicalization, and W denotes weights.}
\label{tab:null-main}
\begin{tabular}{lrrrrr}
\toprule
Rule & Unchanged KL & Comp. W max & Comp. KL & Canon. W max & Canon. KL\\\midrule
Exact polar & $0.0045\pm0.00083$ & $6.83\times10^{-14}$ & floor & $2.88\times10^{-14}$ & floor\\
NS5 & $0.00496\pm0.001$ & $4.66\times10^{-14}$ & floor & $1.71\times10^{-14}$ & floor\\
Normalized mom. & $0.129\pm0.021$ & 0.001083 & $(5.5\pm7.3)10^{-4}$ & 0.002187 & $0.00124\pm0.0021$\\
Momentum & $0.607\pm0.064$ & 0.008159 & $0.012\pm0.018$ & $6.07\times10^{-4}$ & $(2.74\pm3)10^{-4}$\\
\bottomrule
\end{tabular}
\end{table}

\paragraph{Canonical audit.}
In exact arithmetic, the canonical control $\Psi_t=\mathcal C\circ\Phi_t\circ\mathcal C$ sends gauge-equivalent transported states to identical trajectories, so any divergence measures floating-point effects. The audit covers three independent runs and the four rules at uniform dose $0.5$ and traces $T=0,\ldots,64$ on validation windows 2048--2055. It canonicalizes control and intervened states separately and adds a branch that copies the exact canonical control state. All twelve jobs first differ at canonicalization itself ($T=0$). There, weights and Muon buffers differ by at most $2.22\times10^{-16}$ in absolute value and by $7.39$--$7.47\times10^{-17}$ in relative weight error, while auxiliary moments agree. Copies of an identical canonical state remain bitwise identical through 64 steps under all four rules, which localizes the mismatch to the initial canonicalization; the responsible floating-point operation is unresolved. Table~\ref{tab:supp-01-canonical} shows how strongly each rule amplifies this roundoff-scale difference. At $T=64$, exact polar and NS5 reach mean relative weight errors of $1.15\times10^{-6}$ and $3.65\times10^{-6}$, whereas momentum reaches $285$. The nonzero momentum residuals in Table~\ref{tab:null-main} are consistent with this amplification.
\begin{table}[!htbp]
\centering\small
\setlength{\tabcolsep}{3pt}
\caption{Canonical audit at uniform dose $0.5$ (mean $\pm$ sample SD across three independent runs). Separately canonicalized states first differ at canonicalization, and later divergence depends on the update rule. KL is averaged over eight windows within run. First is the first mismatch step, and Identical counts copies from an identical of an identical canonical state stay bitwise equal. W rel is relative weight error, and T counts continuation steps. The run-level maximum of momentum W rel at $T=64$ is 853.4.}
\label{tab:supp-01-canonical}
\begin{tabular}{lrrrrrr}
\toprule
Rule & First & W rel T0 & W rel T16 & W rel T64 & KL T64 & Identical\\\midrule
momentum & 0 & $(7.44\pm0.042)10^{-17}$ & $(2.4\pm3.2)10^{-4}$ & $285\pm4.9\times10^{2}$ & $0.332\pm0.17$ & 3/3\\
normalized & 0 & $(7.44\pm0.042)10^{-17}$ & $0.000765\pm0.0012$ & $0.184\pm0.011$ & $0.206\pm0.034$ & 3/3\\
ns5 & 0 & $(7.44\pm0.042)10^{-17}$ & $(1.46\pm0.22)10^{-14}$ & $(3.65\pm2.7)10^{-6}$ & $(1\pm1.3)10^{-9}$ & 3/3\\
polar & 0 & $(7.44\pm0.042)10^{-17}$ & $(2.46\pm0.4)10^{-14}$ & $(1.15\pm1.7)10^{-6}$ & $(5.44\pm9.3)10^{-11}$ & 3/3\\
\bottomrule
\end{tabular}
\end{table}
\FloatBarrier

\subsection{Matrix-mechanism protocol and derivative checks}
\label{app:e2}\label{app:supp-e2}
These measurements support Section~\ref{sec:mechanism}. They check each matrix derivative against finite differences, specify the coverage behind Table~\ref{tab:ns-gap}, and vary the input spectrum to identify what controls the attribution.

\paragraph{Derivative checks.}
Three fixed zero-mean unit-RMS directions are applied to twenty up/down matrices at each of three 500-step checkpoints (180 cases). At $h=5\times10^{-4}$, exact polar and NS5 agree with their own independently computed derivatives to the errors in Table~\ref{tab:spectral-checks}, whose synthetic rows isolate the special cases of Theorem~\ref{thm:polar}. On these LM cases, the matched-norm NS5--polar median relative difference is $0.612$ and the maximum exact-polar energy residual is $2.44\times10^{-12}$. Column-space motion carries a mean $72.1\%$ of the exact-polar derivative energy in Eq.~\eqref{eq:polar-energy}, a share whose denominator differs from that of the derivative-difference shares in Table~\ref{tab:ns-gap}.
\begin{table}[!htbp]
\centering\small
\setlength{\tabcolsep}{3pt}
\caption{FP64 derivative checks against finite-difference quotients at $h=5\times10^{-4}$. The first three rows are individual synthetic checks. The two LM rows report mean $\pm$ sample SD across three independent runs of the per-run median derivative error and RMS finite-difference quotient over 60 matrix--direction cases. Uniform exact polar has a zero derivative and uses absolute error; other rows use relative error.}
\label{tab:spectral-checks}
\begin{tabular}{lrr}
\toprule
Condition & Derivative error & RMS quotient norm\\\midrule
Uniform exact polar & $1.26\times10^{-12}$ & $1.26\times10^{-12}$\\
Tall, equal spectrum & $7.95\times10^{-8}$ & 1.4\\
Invariant column space & $3.41\times10^{-9}$ & 0.167\\
LM exact polar & $(1.95\pm0.0041)10^{-7}$ & $18.3\pm0.063$\\
LM NS5, own JVP & $(6.42\pm0.36)10^{-7}$ & $20.4\pm0.057$\\
\bottomrule
\end{tabular}
\end{table}

\paragraph{Coverage of the real-matrix decomposition.}
The mechanism evaluation uses three independent runs at total training cursors 500, 4500, 16500, and 50500. Each of the twelve checkpoints contributes its twenty up/down matrices, and each matrix receives 32 zero-mean unit-RMS random Gaussian directions and three structured directions. The 7680 random cases form Table~\ref{tab:ns-gap}, and 240 imbalance, 240 anti-imbalance, and 240 uniform cases bring the total to 8400. The imbalance direction is the centered, unit-RMS channel vector $\log\norm{W_{U,i:}}-\log\norm{W_{D,:i}}$, which follows the trained norm-ratio coordinate $\theta$, and anti-imbalance is its negative. Opposite directions have opposite derivatives and equal energies, so they are not independent replications. Equal RMS does not equalize the largest channel scaling, since $\norm{q}_\infty$ reaches $4.605$ for random and $6.638$ for imbalance directions, and the records therefore also store $\exp(0.125\norm{q}_\infty)$. The norm-matching coefficient $\alpha$ is frozen at zero dose. The relative derivative difference is $\norm{L_{\mathrm{NS5}}-\alpha L_{\mathcal P}}_F/\max(\norm{\alpha L_{\mathcal P}}_F,10^{-30})$.

\paragraph{Results beyond Table~\ref{tab:ns-gap}.}
Across the twelve run/checkpoint groups, the median relative derivative difference ranges from $0.5752$ to $0.9728$. Off-diagonal response accounts for $65.3$--$82.1\%$ of summed difference energy, normal motion for $9.30$--$20.31\%$, and amplitude response for $8.18$--$17.84\%$, while group mean difference energies range from $96.51$ to $130.5$ in squared Frobenius units. Pooling all random cases gives median relative difference $0.6459$ and off-diagonal share $71.49\%$. The imbalance direction yields a similar relative difference ($0.6779$) but a smaller off-diagonal share ($54.45\%$), so the attribution depends on the direction as well as on the matrix. Uniform directions give difference energy at most $3.609\times10^{-24}$, as the vanishing uniform response requires, and their relative ratios are not interpreted because the reference derivative is numerically zero. Table~\ref{tab:layer-distribution} shows that the relative difference at least doubles in layers 1--4 between cursors 500 and 50500, whereas it decreases in layers 7 and 8; Figure~\ref{fig:visual-layer} gives the corresponding off-diagonal energy fractions. These matrix-space measurements do not weight components by their predictive effect, which Appendix~\ref{app:bridge-experiment} measures separately.

\paragraph{Numerical closure.}
On random cases, the NS matrix recurrence agrees with AD within $5.04\times10^{-15}$, and the centered path-FD error at $h=10^{-5}$ is at most $2.560\times10^{-8}$. The decomposition in Eqs.~\eqref{eq:gap-main} and~\eqref{eq:gap-energy-main} closes with maximum relative reconstruction and energy residuals of $2.36\times10^{-17}$ and $2.58\times10^{-13}$, which divide by the difference norm and its square, each floored at $10^{-30}$.
\begin{table}[!htbp]
\centering\small
\setlength{\tabcolsep}{3pt}
\caption{Relative NS5--polar derivative difference by layer and total training cursor (mean $\pm$ sample SD across three independent runs). Within each run, layer, and checkpoint, the difference is reduced by the median over two matrix sides and 32 random directions (64 cases).}
\label{tab:layer-distribution}
\begin{tabular}{lrrrr}
\toprule
Layer & 500 & 4500 & 16500 & 50500\\\midrule
0 & $0.68\pm0.014$ & $0.655\pm0.027$ & $0.691\pm0.027$ & $0.702\pm0.039$\\
1 & $0.558\pm0.031$ & $0.634\pm0.013$ & $0.973\pm0.13$ & $1.14\pm0.071$\\
2 & $0.518\pm0.025$ & $0.647\pm0.037$ & $1.03\pm0.074$ & $1.31\pm0.17$\\
3 & $0.503\pm0.017$ & $0.631\pm0.014$ & $0.988\pm0.11$ & $1.29\pm0.14$\\
4 & $0.538\pm0.0047$ & $0.623\pm0.034$ & $0.842\pm0.064$ & $1.1\pm0.035$\\
5 & $0.57\pm0.0023$ & $0.575\pm0.019$ & $0.788\pm0.16$ & $0.952\pm0.061$\\
6 & $0.614\pm0.038$ & $0.563\pm0.018$ & $0.579\pm0.031$ & $0.729\pm0.067$\\
7 & $0.67\pm0.017$ & $0.554\pm0.01$ & $0.536\pm0.0051$ & $0.607\pm0.052$\\
8 & $0.732\pm0.024$ & $0.562\pm0.0099$ & $0.524\pm0.015$ & $0.513\pm0.0047$\\
9 & $0.792\pm0.046$ & $0.67\pm0.013$ & $0.674\pm0.024$ & $0.662\pm0.028$\\
\bottomrule
\end{tabular}
\end{table}

\paragraph{Controlled spectra.}
The spectral scan asks how the input spectrum controls the attribution when singular vectors are held fixed. It uses layers 0, 5, and 9 with both up and down matrices at each run's 500-step checkpoint and replaces each spectrum, rescaled to the original Frobenius norm. With $u_i$ evenly spaced on $[0,1]$, the seven spectra are the original; flat $1$; $\exp(-2u)$, $\exp(-6u)$, and $\exp(-12u)$; gap, equal to $1$ for $u<0.5$ and $0.01$ otherwise; and tail, equal to $\exp(-u)$ for $u<0.9$ and $10^{-6}$ otherwise. The scan has $3\times6\times7\times35=4410$ cases with the same 32 random and three structured directions, including 576 random cases per spectrum. Repeated values are grouped by $|\sigma_i-\sigma_j|\le10^{-10}\sigma_{\max}$ (Appendix~\ref{app:ns-matrix-jvp}).

Table~\ref{tab:scan-main} shows that the spectrum determines the source of the discrepancy. Pooling random cases within each spectrum, between-block response contributes $95.27\%$ for decay2 and $55.51\%$ for decay12, while normal response rises from $1.83\%$ to $41.9\%$. The original spectra behave most like decay6: Table~\ref{tab:scan-main} gives mean run-median relative differences of $0.681$ and $0.676$ and mean run-level between-block shares of $0.712$ and $0.741$, respectively. Flat and gapped spectra instead concentrate the difference inside repeated-value blocks ($100\%$ and $91.85\%$). Equal input singular values therefore do not remove the finite-NS response, because heterogeneous scaling can split their output amplitudes. Only the energy of a repeated block is basis invariant, so its diagonal/off-diagonal split is not interpreted. The tail spectrum, whose small values are repeated, again has substantial between-block energy ($88.71\%$).

\begin{table}[!htbp]
\centering\small
\setlength{\tabcolsep}{3pt}
\caption{NS5--polar derivative difference under controlled spectra with fixed singular vectors and Frobenius norm (mean $\pm$ sample SD across three independent runs). Each run aggregates 192 random-direction matrix cases per spectrum. Relative difference is a run-level median, and shares are ratios of energy sums. Within-block energy includes the entire repeated-value block, so singleton blocks contribute their diagonal entries. Real denotes the original spectrum.}
\label{tab:scan-main}
\begin{tabular}{lrrrr}
\toprule
Spectrum & Rel. difference & Normal & Within block & Between blocks\\\midrule
decay12 & $0.926\pm0.006$ & $0.419\pm0.0029$ & $0.0259\pm0.003$ & $0.555\pm0.00065$\\
decay2 & $1.01\pm0.0086$ & $0.0183\pm0.00028$ & $0.029\pm0.0022$ & $0.953\pm0.0019$\\
decay6 & $0.676\pm0.006$ & $0.225\pm0.0024$ & $0.0342\pm0.0029$ & $0.741\pm0.00063$\\
flat & $2.22\pm0.028$ & $(4.43\pm0.027)10^{-26}$ & $1\pm7.4\times10^{-16}$ & $0\pm0$\\
gap & $1.85\pm0.014$ & $0.0538\pm0.00072$ & $0.918\pm0.0013$ & $0.0278\pm0.00055$\\
real & $0.681\pm0.012$ & $0.212\pm0.0045$ & $0.0764\pm0.028$ & $0.712\pm0.023$\\
tail & $1.26\pm0.011$ & $0.103\pm0.00035$ & $0.0104\pm0.00024$ & $0.887\pm0.00016$\\
\bottomrule
\end{tabular}
\end{table}
\FloatBarrier

\subsection{Independent confirmation}
\label{app:e3}
This cohort tests whether the full-state response quantitatively predicts finite interventions (Section~\ref{sec:confirmation}) under a protocol fixed before execution.

\paragraph{Protocol.}
The calibration run with windows 2048--2063 forms the calibration split, and three held-out runs with windows 4096--4111 form the evaluation split. Two pre-fixed channel directions, generated as two fixed direction draws, are independently permuted, zero-mean $\pm1$ vectors in each layer and are shared by both splits. Both state conventions are evaluated at $T=1,4$ and $s\in\pm\{0.03125,0.0625,0.125\}$ with full-state AD along the fixed control trajectory (Eq.~\eqref{eq:direct-jvp}). The cohort has 3072 window--dose records including calibration, which leaves 576 evaluation records per state and horizon and 192 per evaluation run. For each state and horizon, the calibration factor is the median ratio of actual to raw predicted KL on the calibration run. It is locked before evaluation and applied to KL only. The transported/retained factors are $1.045678/1.203111$ at $T=1$ and $1.023103/1.083626$ at $T=4$. All factors exceed one, so raw predictions underestimate the median calibration KL, most strongly for retained one-step responses.

\paragraph{Results.}
Pooled recordwise median relative KL errors are $0.07365/0.05728$ for transported state and $0.1890/0.09872$ for retained state at $T=1/4$, with pooled rank correlations of $0.9574$--$0.9918$. Table~\ref{tab:confirmation-main} reports the corresponding means of run medians. The locked factors lower MAE in all four strata but do not uniformly lower median relative error, and a positive scalar factor cannot change ranking. The signed-loss readout has lower MAE than the zero predictor in all four strata (Table~\ref{tab:signed-main}). In units of $10^{-4}$ nats/token, AD roughly halves the transported one-step error ($0.219$ against $0.425$), while the retained one-step gain is small ($0.719$ against $0.756$). The recorded state-norm gain $g_{\rm state}=\norm{\xi_T}/\max(\norm{\xi_0},10^{-30})$ is approximately one in this cohort. It measures the full extended-state tangent and is distinct from the observable gain $g(\delta)$ in Eq.~\eqref{eq:directional-gain}.
\begin{table}[!htbp]
\centering\small
\setlength{\tabcolsep}{3pt}
\caption{Signed-loss readout in the independent confirmation (mean $\pm$ sample SD across three independent runs). Within each run, MAE uses 192 window--dose records. Zero predicts no loss change, and no KL calibration is applied. Units are $10^{-4}$ nats/token. C/R denote transported/retained optimizer state.}
\label{tab:signed-main}
\begin{tabular}{lrrr}
\toprule
$T$ & State & AD MAE & Zero MAE\\\midrule
1 & C & $0.219\pm0.019$ & $0.425\pm0.067$\\
1 & R & $0.719\pm0.026$ & $0.756\pm0.039$\\
4 & C & $0.653\pm0.0095$ & $1.55\pm0.33$\\
4 & R & $0.751\pm0.099$ & $1.61\pm0.22$\\
\bottomrule
\end{tabular}
\end{table}
\FloatBarrier

\subsection{Probe-set robustness}
This evaluation asks whether the confirmation result depends on its sixteen evaluation windows, and whether the Jacobian/Fisher projection outperforms calibrated scalar summaries of defect magnitude on identical probes.
\paragraph{Protocol.}
\label{app:probe-robustness}
This evaluation changes only the terminal probe set of the independent confirmation. It reuses the 500-step checkpoints of three held-out runs, their training batches, the FP64 realization, both state conventions, horizons $T=1,4$, directions 93001/93002, the six signed doses, and all four locked Jacobian/Fisher factors. Five probe draws are fixed before evaluation. Each draw samples 64 windows uniformly without replacement from the 25000-window validation split, excluding calibration windows 2048--2063 and confirmation evaluation windows 4096--4111. Its first $B\in\{1,4,16,64\}$ windows define nested budgets of 256, 1024, 4096, and 16384 tokens, and the five draws contain 320 distinct windows. Every method, independent run, direction, state, and horizon uses the same subsets, which are fixed independently of outcomes. The confirmation evaluation windows are recomputed only to verify agreement with Appendix~\ref{app:e3} and do not enter these scores.

For each independent run, state, horizon, budget, draw, direction, and dose, predicted and actual KL are first averaged over the selected windows. MAE and median relative error are then computed over the 12 direction--dose cases, with relative-error denominator $\max(|\overline K_X|,10^{-20})$, and each run's metric is the mean over its five draws. Tables~\ref{tab:probe-transported}--\ref{tab:probe-baselines} report the mean and sample SD of these run means across the three independent runs. Within-run SDs across draws (denominator $5-1$) are retained in the per-run records. The propagated state tangent does not depend on the probe set, so every draw reuses it and only the terminal readout changes.

\paragraph{Scalar proxies.}
For transported state at $T=1$, the projection is compared with two scalar summaries of defect magnitude. These are the full-weight jointly normalized $\kappa^2$ and the pulled-back squared weight-defect norm $\norm{\delta_s}^2$. Here $\kappa=2\norm{U_s-G_sU_0}/(\norm{U_s}+\norm{G_sU_0})$ uses the original joint weight-update normalization, and $\delta_s=W_1-G_{-s}W_{1,s}$ excludes optimizer buffers. Each proxy is measured for the same direction and dose as the Fisher prediction and mapped to KL by a zero-intercept coefficient $c=\sum_i x_i y_i/\sum_i x_i^2$. The coefficient is fitted once on the calibration run after actual KL is averaged over the 16 original calibration windows within each direction--dose case. The fit gives $c_\kappa=4.9272620401\times10^{-5}$ and $c_\delta=2.4951256776\times10^{-6}$. Both coefficients are locked before held-out evaluation, separately from the Fisher factors, and are never refitted for a budget or subset.
\begin{table}[!htbp]
\centering\small
\setlength{\tabcolsep}{3pt}
\caption{Probe robustness for transported state (mean $\pm$ sample SD across three independent runs). Each run averages five fixed probe draws, and each draw computes metrics over twelve direction--dose cases after averaging matched windows. Raw denotes uncalibrated predictions, and Cal. applies the locked calibration-run factor. MAE units are $10^{-7}$ nats/token.}
\label{tab:probe-transported}
\begin{tabular}{lrrrrr}
\toprule
$T$ & $B$ & Raw MAE & Raw rel. & Cal. MAE & Cal. rel.\\\midrule
1 & 1 & $0.599\pm0.18$ & $0.0775\pm0.036$ & $0.539\pm0.2$ & $0.0845\pm0.031$\\
1 & 4 & $0.591\pm0.19$ & $0.0727\pm0.036$ & $0.538\pm0.23$ & $0.0845\pm0.035$\\
1 & 16 & $0.59\pm0.16$ & $0.0736\pm0.036$ & $0.528\pm0.19$ & $0.084\pm0.038$\\
1 & 64 & $0.576\pm0.15$ & $0.0735\pm0.038$ & $0.513\pm0.18$ & $0.0838\pm0.038$\\
4 & 1 & $6.17\pm0.88$ & $0.0709\pm0.015$ & $5.95\pm1.1$ & $0.0745\pm0.01$\\
4 & 4 & $5.1\pm1.4$ & $0.0586\pm0.0063$ & $4.92\pm1.3$ & $0.0639\pm0.0067$\\
4 & 16 & $5.25\pm1.2$ & $0.0639\pm0.0013$ & $5.19\pm1$ & $0.0697\pm0.0034$\\
4 & 64 & $4.66\pm0.69$ & $0.0523\pm0.014$ & $4.61\pm0.29$ & $0.0661\pm0.014$\\
\bottomrule
\end{tabular}
\end{table}

\begin{table}[!htbp]
\centering\small
\setlength{\tabcolsep}{3pt}
\caption{Probe robustness for retained state (mean $\pm$ sample SD across three independent runs). Each run averages five fixed probe draws, and each draw computes metrics over twelve direction--dose cases after averaging matched windows. Raw denotes uncalibrated predictions, and Cal. applies the locked calibration-run factor. MAE units are $10^{-7}$ nats/token.}
\label{tab:probe-retained}
\begin{tabular}{lrrrrr}
\toprule
$T$ & $B$ & Raw MAE & Raw rel. & Cal. MAE & Cal. rel.\\\midrule
1 & 1 & $1.8\pm0.16$ & $0.193\pm0.027$ & $1.42\pm0.11$ & $0.186\pm0.021$\\
1 & 4 & $1.88\pm0.17$ & $0.19\pm0.024$ & $1.47\pm0.11$ & $0.18\pm0.03$\\
1 & 16 & $1.89\pm0.2$ & $0.186\pm0.035$ & $1.49\pm0.14$ & $0.186\pm0.017$\\
1 & 64 & $1.87\pm0.2$ & $0.185\pm0.035$ & $1.47\pm0.14$ & $0.183\pm0.013$\\
4 & 1 & $10.8\pm2.1$ & $0.0847\pm0.009$ & $8.89\pm2.1$ & $0.102\pm0.017$\\
4 & 4 & $10.5\pm2$ & $0.0795\pm0.0093$ & $8.45\pm2.3$ & $0.0944\pm0.02$\\
4 & 16 & $10.4\pm1.6$ & $0.083\pm0.0016$ & $8.03\pm1.7$ & $0.0873\pm0.019$\\
4 & 64 & $10.7\pm1.9$ & $0.0797\pm0.004$ & $8.09\pm1.8$ & $0.0827\pm0.017$\\
\bottomrule
\end{tabular}
\end{table}

\begin{table}[!htbp]
\centering\small
\setlength{\tabcolsep}{3pt}
\caption{Calibrated Jacobian/Fisher projection versus calibrated scalar proxies for transported state at $T=1$ (mean $\pm$ sample SD across three independent runs). Each run averages five fixed probe draws after matched-window averaging, and all coefficients are fitted on the calibration run only. Rel. is median relative KL error, and MAE units are $10^{-7}$ nats/token.}
\label{tab:probe-baselines}
\begin{tabular}{lrrrr}
\toprule
$B$ & Metric & Jacobian/Fisher & Cal. $\kappa^2$ & Cal. $\|\delta_s\|^2$\\\midrule
1 & Rel. & $0.0845\pm0.031$ & $0.197\pm0.099$ & $0.204\pm0.11$\\
1 & MAE ($10^{-7}$) & $0.539\pm0.2$ & $0.624\pm0.23$ & $0.626\pm0.24$\\
4 & Rel. & $0.0845\pm0.035$ & $0.155\pm0.073$ & $0.159\pm0.084$\\
4 & MAE ($10^{-7}$) & $0.538\pm0.23$ & $0.593\pm0.18$ & $0.594\pm0.18$\\
16 & Rel. & $0.084\pm0.038$ & $0.169\pm0.065$ & $0.178\pm0.073$\\
16 & MAE ($10^{-7}$) & $0.528\pm0.19$ & $0.584\pm0.14$ & $0.586\pm0.14$\\
64 & Rel. & $0.0838\pm0.038$ & $0.175\pm0.071$ & $0.182\pm0.081$\\
64 & MAE ($10^{-7}$) & $0.513\pm0.18$ & $0.564\pm0.14$ & $0.566\pm0.15$\\
\bottomrule
\end{tabular}
\end{table}

\paragraph{Probe budget.}
Increasing the budget from one to 64 windows lowers the within-run sampling SD of calibrated median relative error in all 12 run--state--horizon strata. Neither the mean error nor its SD, however, decreases monotonically at every intermediate budget. At $B=64$, the per-run five-draw means of calibrated median relative error span 0.04088--0.1116 for transported $T=1$, 0.05184--0.08059 for transported $T=4$, 0.1684--0.1926 for retained $T=1$, and 0.06816--0.1013 for retained $T=4$. The larger retained one-step error persists at the largest budget, so it does not arise from a small probe set.

\paragraph{Projection versus scalar proxies.}
For transported $T=1$, calibrated Jacobian/Fisher has lower five-draw mean median relative error than both scalar proxies in all 12 run--budget combinations (Table~\ref{tab:probe-baselines}). Across these combinations, the mean relative error spans 0.04073--0.1161 for Jacobian/Fisher, 0.07370--0.2612 for calibrated $\kappa^2$, and 0.06624--0.2750 for calibrated squared defect norm. The comparison uses draw means rather than each individual sampled subset. MAE favors Jacobian/Fisher in 10 of 12 combinations against $\kappa^2$ and in 11 of 12 against squared defect norm. One held-out run at $B=16$ and $64$ does not uniformly favor Jacobian/Fisher. At $B=64$, for example, this run has calibrated Jacobian/Fisher MAE $0.542\times10^{-7}$ against $0.531\times10^{-7}$ for calibrated $\kappa^2$. Direction information therefore lowers relative KL error consistently under probe resampling, whereas its absolute-error advantage depends on the independent run and budget.

\subsection{Larger-dose exploratory comparison}
\label{app:supp-e3}
This cohort compares the Jacobian/Fisher readout with calibrated scalar proxies at doses up to four times the confirmation maximum. Its split was imposed after execution and its metrics differ from those of the confirmation, so its results are reported separately.

\paragraph{Protocol.}
Derivatives in this cohort are computed by FP64 finite differences. A development run, one fixed direction, and sixteen windows form the development split, and two evaluation runs, two fixed directions, and sixteen disjoint windows form the evaluation split. Each state and horizon has 24 run--direction--signed-dose cells for $s\in\pm\{0.125,0.25,0.5\}$, which are dependent cases from two evaluation runs. Separate nonnegative coefficients map gauge-block $\kappa^2$ and squared defect norm to KL using development data only, and two proxy measurements from the calibration run were reconstructed retrospectively. Gauge-block $\kappa$ uses only the transformed up/down blocks, unlike the full-weight $\kappa$ in Appendix~\ref{app:probe-robustness}. At $T=1$ and $4$, maximum derivative errors against independent paired pulses at $h=10^{-5}$ are $1.35\times10^{-9}$ and $1.87\times10^{-3}$. The finite-dose KL errors below measure a different approximation (Eq.~\eqref{eq:prediction-budget}).

\paragraph{Results.}
At $T=1$, projection lowers the pooled transported median relative KL error from $1.53$ for calibrated $\kappa^2$ and $1.18$ for calibrated squared defect norm to $0.428$, and Table~\ref{tab:proxy-core} reports the corresponding means of run medians. Relative to $\kappa^2$, it also lowers median absolute error from $3.34\times10^{-6}$ to $1.93\times10^{-6}$, whereas $\kappa^2$ keeps the higher pooled rank correlation ($0.959$ against $0.919$). The calibrated commutator therefore orders cases well but misjudges their magnitude, and projection supplies this magnitude information. At $T=4$, the transported median absolute error is $8.24\times10^{-6}$ for the full-state readout against $2.91\times10^{-5}$ for squared defect norm. The probe-robustness comparison in Appendix~\ref{app:probe-robustness} uses smaller doses, a full-weight $\kappa$, and a split locked before evaluation. It shows the same direction of relative-error advantage with a smaller margin.
\begin{table}[!htbp]
\centering\small
\setlength{\tabcolsep}{3pt}
\caption{Larger-dose exploratory cohort (mean $\pm$ sample SD across the two evaluation independent runs, $n=2$). Each run metric uses two directions and six doses after averaging sixteen held-out windows. Proxy coefficients are fitted on a diagnostic run under the retrospective split. Gauge-block $\kappa^2$ uses only the transformed up/down blocks, unlike the full-weight baseline in Table~\ref{tab:probe-baselines}. Relative error is a mean of run medians with floor $10^{-12}$ and therefore differs from the pooled medians in the text. Loss MAE units are $10^{-4}$ nats/token. C/R denote transported/retained optimizer state.}
\label{tab:proxy-core}
\begin{tabular}{llrrr}
\toprule
Predictor & State/$T$ & Rel. error & $\rho$ & Loss MAE\\\midrule
Gauge-block $\kappa^2$ & C/1 & $1.47\pm0.088$ & $0.948\pm0.025$ & --\\
Squared defect & C/1 & $1.11\pm0.14$ & $0.843\pm0.025$ & --\\
Jacobian/Fisher & C/1 & $0.421\pm0.093$ & $0.94\pm0.03$ & $2.91\pm0.75$\\
Full state & C/4 & $0.266\pm0.035$ & $0.898\pm0.03$ & $8.77\pm1.7$\\
Forcing only & R/4 & $0.426\pm0.0088$ & $0.898\pm0.01$ & $4.15\pm1.4$\\
Forcing + memory & R/4 & $0.547\pm0.013$ & $0.912\pm0.01$ & $3.62\pm2.2$\\
\bottomrule
\end{tabular}
\end{table}
\FloatBarrier

\subsection{Optimizer memory and signed interference}
\label{app:supp-memory}
Retained history adds a propagated initial-memory tangent to the forcing tangent. This analysis separates how memory changes the local Fisher response from whether including it improves a finite-dose prediction.

\paragraph{Fisher decomposition.}
Let $a$ and $b$ be the forcing and initial-memory logit tangents in Eq.~\eqref{eq:memory-interference}. At the common control probabilities, $F_{\rm forcing}=\norm a_F^2$ and $F_{\rm memory}=\norm b_F^2$ are self energies, $F_{\rm cross}=2\langle a,b\rangle_F$ is the signed cross term, and $F_{\rm total}=\norm{a+b}_F^2$ is their sum. The self energies are nonnegative, whereas the cross term has either sign, so neither self energy is an additive share of KL. Because the tangents do not depend on dose, Fisher entries in the independent confirmation are deduplicated by job, horizon, and window, which leaves 96 run--direction--window records per state and horizon. The forcing means are $8.385\times10^{-5}$ at $T=1$ and $1.359\times10^{-3}$ at $T=4$ in both conventions, and transported memory is zero. Under retention, mean memory self energies are $2.977\times10^{-5}$ and $3.504\times10^{-4}$, while mean cross terms are $-4.244\times10^{-5}$ and $-4.772\times10^{-4}$. The negative cross term outweighs the memory self energy, so the mean total responses, $7.118\times10^{-5}$ and $1.232\times10^{-3}$, fall below forcing alone. The one-step cross term is negative in all 96 windows, and the four-step cross term spans $[-2.923\times10^{-3},1.077\times10^{-4}]$. Figure~\ref{fig:visual-memory} summarizes the normalized components across runs.

\paragraph{Finite-dose effect.}
Table~\ref{tab:memory-cases} compares the raw full prediction $s^2F_{\rm total}/2$ with the forcing-only prediction $s^2F_{\rm forcing}/2$ at each signed dose. At $T=1$, the full predictor is better in 74/96 cases at $s=+0.03125$ but only 11/96 at $s=-0.125$. At $T=4$, it is better in 71/96 and 75/96 cases at the two smallest doses and in 39/96 at either largest dose. Both local predictions are even in $s$, whereas actual finite-dose KL need not be, so a difference between signed doses cannot be assigned to the cross term alone. The exploratory cohort shows the same separation for retained $T=4$ responses. There, adding the initial-memory term improves pooled ranking from $0.875$ to $0.928$ and signed-loss MAE from $4.15\times10^{-4}$ to $3.62\times10^{-4}$, but worsens pooled median relative KL error from $0.432$ to $0.556$ (Table~\ref{tab:proxy-core}). The cross term thus explains how retention changes the local response. The finite-dose remainder and estimation error in Eq.~\eqref{eq:prediction-budget} determine whether the exact memory component improves a particular approximation.

\begin{table}[!htbp]
\centering\small
\setlength{\tabcolsep}{3pt}
\caption{Retained-state predictions with and without the propagated memory term in the independent confirmation. The full prediction is $s^2F_{\rm total}/2$, and the forcing prediction is $s^2F_{\rm forcing}/2$. KL MAE is mean $\pm$ sample SD across three independent runs after averaging 32 direction--window errors per run at each dose. Full better counts the 96 pooled direction--window cases in which the full prediction has strictly smaller absolute error.}
\label{tab:memory-cases}
\begin{tabular}{lrrrr}
\toprule
$T$ & $s$ & Full better & Full KL MAE & Forcing KL MAE\\\midrule
1 & -0.125 & 11/96 & $(5.81\pm1.1)10^{-7}$ & $(4.82\pm0.43)10^{-7}$\\
1 & -0.0625 & 16/96 & $(4.44\pm0.74)10^{-8}$ & $(2.47\pm0.72)10^{-8}$\\
1 & -0.03125 & 47/96 & $(4.07\pm0.41)10^{-9}$ & $(4.48\pm2.1)10^{-9}$\\
1 & 0.03125 & 74/96 & $(2.74\pm1.7)10^{-9}$ & $(7.65\pm2.8)10^{-9}$\\
1 & 0.0625 & 56/96 & $(2.89\pm0.92)10^{-8}$ & $(3.43\pm1)10^{-8}$\\
1 & 0.125 & 12/96 & $(4.35\pm0.049)10^{-7}$ & $(3.42\pm0.83)10^{-7}$\\
4 & -0.125 & 39/96 & $(3.26\pm0.29)10^{-6}$ & $(3.04\pm0.83)10^{-6}$\\
4 & -0.0625 & 57/96 & $(3.07\pm0.93)10^{-7}$ & $(4.29\pm1.6)10^{-7}$\\
4 & -0.03125 & 71/96 & $(3.43\pm1.4)10^{-8}$ & $(1.02\pm0.54)10^{-7}$\\
4 & 0.03125 & 75/96 & $(3.49\pm1.5)10^{-8}$ & $(1.09\pm0.72)10^{-7}$\\
4 & 0.0625 & 56/96 & $(2.99\pm0.94)10^{-7}$ & $(4.92\pm2.6)10^{-7}$\\
4 & 0.125 & 39/96 & $(3.28\pm0.54)10^{-6}$ & $(3.45\pm0.56)10^{-6}$\\
\bottomrule
\end{tabular}
\end{table}
\FloatBarrier

\subsection{Derivative resolution and dose range across horizons}
\label{app:convergence}
This cohort separates three checks that Eq.~\eqref{eq:prediction-budget} distinguishes. Agreement between two AD routes tests the implementation of Eq.~\eqref{eq:direct-jvp}. Agreement with actual-path finite differences tests whether the computed tangent describes the realized dynamics. The dose scan tests first-order accuracy at finite dose.

\paragraph{Protocol.}
The cohort uses a diagnostic run at step 500, direction 93001, and validation windows 2048--2051. It scans four derivative steps $h\in\{10^{-3},10^{-4},10^{-5},10^{-6}\}$ independently of six evaluation doses and five horizons $T\in\{1,4,8,16,64\}$. Discrepancies between AD routes and between path FD and AD divide by $\max(\norm{r_{\rm direct}},10^{-30})$. Step halving divides $\norm{r_{\rm pathFD}(h/2)-r_{\rm pathFD}(h)}$ by $\max(\norm{r_{\rm pathFD}(h)},10^{-30})$, and the propagated-FD JVP chain divides by $\max(\norm{\xi_{\rm AD}},10^{-30})$. AD predictions are indexed by $h$ in the records but are not computed from it.

\paragraph{Derivative resolution.}
Direct AD and explicit forcing plus memory agree within $4.96\times10^{-13}$ at every horizon through $T=64$ (Table~\ref{tab:convergence}, last column). This verifies their equivalence numerically but not their agreement with the realized path. Actual-path FD resolves the derivative through $T=8$. At $h=10^{-6}$, its error against AD is at most $1.854\times10^{-5}$, and transported/retained step-halving discrepancies are $1.634\times10^{-8}/1.956\times10^{-8}$ at $T=1$, $1.939\times10^{-6}/1.934\times10^{-6}$ at $T=4$, and $1.390\times10^{-5}/4.612\times10^{-6}$ at $T=8$. Beyond $T=8$ the derivative is unresolved. At the same step, step halving gives $0.06024/0.08491$ at $T=16$ and $1.940/1.873$ at $T=64$, and propagated-FD/AD discrepancies are $0.02199/0.04428$ at $T=16$ and approximately one at $T=64$. A separate three-run, two-state check gives median paired-pulse step-halving discrepancies of $0.0593$ and $1.83$ at $T=16$ and $64$.
\begin{table}[!htb]
\centering\small\tablestyle
\caption{Derivative resolution on a diagnostic run, checkpoint 500, direction 93001, covering all 40 state/step/horizon combinations. The four middle columns give the relative error of actual-path FD against direct AD. The final column gives the maximum discrepancy between direct and forcing-plus-memory AD over the four step sizes. C/R denote transported/retained state.}
\label{tab:convergence}
\begin{tabular*}{\linewidth}{@{\extracolsep{\fill}}ccrrrrr@{}}
\toprule
State & $T$ & $h=10^{-3}$ & $10^{-4}$ & $10^{-5}$ & $10^{-6}$ & AD routes\\\midrule
C & 1 & $1.591\!\times\!10^{-6}$ & $1.591\!\times\!10^{-8}$ & $7.79\!\times\!10^{-10}$ & $7.421\!\times\!10^{-9}$ & $0$\\
C & 4 & $0.04861$ & $0.0136$ & $2.563\!\times\!10^{-4}$ & $2.583\!\times\!10^{-6}$ & $5.452\!\times\!10^{-15}$\\
C & 8 & $0.1253$ & $0.05886$ & $0.006879$ & $1.854\!\times\!10^{-5}$ & $8.529\!\times\!10^{-15}$\\
C & 16 & $0.389$ & $0.3401$ & $0.1945$ & $0.07816$ & $2.109\!\times\!10^{-14}$\\
C & 64 & $1$ & $1$ & $1$ & $1$ & $7.903\!\times\!10^{-14}$\\
R & 1 & $4.888\!\times\!10^{-6}$ & $4.888\!\times\!10^{-8}$ & $1.036\!\times\!10^{-9}$ & $8.884\!\times\!10^{-9}$ & $8.281\!\times\!10^{-15}$\\
R & 4 & $0.0544$ & $0.01446$ & $2.558\!\times\!10^{-4}$ & $2.58\!\times\!10^{-6}$ & $7.773\!\times\!10^{-15}$\\
R & 8 & $0.1194$ & $0.04635$ & $0.00191$ & $6.149\!\times\!10^{-6}$ & $1.209\!\times\!10^{-14}$\\
R & 16 & $0.5507$ & $0.5319$ & $0.3963$ & $0.1761$ & $3.784\!\times\!10^{-14}$\\
R & 64 & $1$ & $1$ & $1$ & $1$ & $4.953\!\times\!10^{-13}$\\
\bottomrule
\end{tabular*}
\end{table}

\paragraph{Finite-dose range.}
Table~\ref{tab:dose-range} reports finite-dose accuracy separately from these derivative checks. Each entry is the minimum or maximum over the six doses of the median relative KL error across four windows. Through $T=8$, the errors lie between $0.006685$ and $0.4617$. At $T=4$, for example, they are $0.006685/0.008062$ for transported/retained state at $s=-0.03125$ and $0.07423/0.1019$ at $s=-0.125$. At $T=16$ they reach $0.5044$--$8.935$. At $T=64$, AD-based predicted KL, averaged over four windows, ranges from $7.941\times10^{13}$ to $4.758\times10^{16}$ while actual mean KL is approximately $0.036$--$0.056$, even though the two AD routes still agree. The independent confirmation uses $T=1,4$, which lie inside the resolved range.
\begin{table}[!htb]
\centering\small\tablestyle
\caption{Finite-dose accuracy over six signed doses in the convergence cohort. Each entry is the minimum or maximum over doses of the median relative KL error across four windows, recorded at the $h=10^{-4}$ index. Values at $T=16$ and $64$ mark failure of the local approximation. C/R denote transported/retained optimizer state.}
\label{tab:dose-range}
\begin{tabular*}{\linewidth}{@{\extracolsep{\fill}}crrrr@{}}
\toprule
$T$ & C min & C max & R min & R max\\\midrule
1 & $0.02158$ & $0.239$ & $0.02303$ & $0.4617$\\
4 & $0.006685$ & $0.07423$ & $0.008062$ & $0.2456$\\
8 & $0.02292$ & $0.1331$ & $0.03568$ & $0.1351$\\
16 & $0.617$ & $8.935$ & $0.5044$ & $5.183$\\
64 & $5.588\!\times\!10^{16}$ & $8.483\!\times\!10^{17}$ & $1.725\!\times\!10^{15}$ & $2.184\!\times\!10^{16}$\\
\bottomrule
\end{tabular*}
\end{table}
\subsection{Later checkpoints}
\label{app:late-checkpoints}
The checkpoint-extension validation asks whether the matrix and response diagnostics remain usable later in training. It covers 720 matrix--direction cases from nine intermediate and three later checkpoints, with median polar derivative error $1.95\times10^{-7}$. The later checkpoints come from three controls continued on a 750M-token FineWeb-Edu shard to 260k continuation updates after the 500-step prefix, approximately 5.006 cumulative input tokens per parameter. Weights and optimizer history are preserved at the shard transition, and the data cursor is reset. The new shard belongs to the same dataset configuration and has 725595 documents. The reported audit finds no complete-document token-hash matches against the earlier shard and no internal duplicate complete-document hashes. At these checkpoints, exact-polar derivatives remain accurate, whereas response sensitivities lose convergence beyond the shortest horizon. These results extend training-stage coverage within the same model, and the available records report them without a per-run error breakdown.

\subsection{Numerical controls and implementation scope}
\label{app:e4}\label{app:supp-scope}
The numerical controls measure the endpoint difference that arithmetic alone produces at each precision. This gives the numerical null against which a pulse response is compared.

\paragraph{Protocol.}
Each precision stratum runs the following branches for 64 steps. These are duplicate, zero-dose sham, pulse--inverse round-trip, three norm-matched random-direction, rate-compensated, canonicalized, and unchanged-rule branches. All 108 short continuations have finite updates. Random perturbations match each stored tensor's round-trip error norm, not the predictive-error distribution. BF16 and FP16 runs store parameters and optimizer state in FP32 and use low-precision NS5 with autocast, and the FP32-state controls include a high-precision RMSNorm reference. Each nonrandom row of Table~\ref{tab:precision-main} averages three paired runs over 32 fixed contexts, and random directions are first averaged within run.

\paragraph{Results.}
Duplicate and zero-dose sham branches give endpoint KL below $10^{-15}$. A pulse--inverse round trip, in contrast, changes the numerical path although it preserves the exact function. At $T=64$, the round-trip KL is $3.17\times10^{-9}$ in FP64 against $0.0458$ for the unchanged-rule pulse, but in BF16 these values are $0.0402$ and $0.0465$. A low-precision endpoint difference can therefore be comparable to a numerical null and cannot by itself establish the heterogeneous mechanism. The FP64 matrix-derivative checks provide independent evidence for that mechanism. Compensated and canonicalized branches change the update rule, and random controls match only error norms. Their endpoints are therefore distinct comparisons rather than additive components to subtract from the pulse response. Eq.~\eqref{eq:finite-bound} shows why perturbations with equal error norms but different directions can amplify differently.

\begin{table}[!htbp]
\centering\small
\setlength{\tabcolsep}{3pt}
\caption{Endpoint KL at $T=64$ for numerical and implementation controls in each precision (mean $\pm$ sample SD across three independent runs). KL is averaged over probe windows within run, and the matched-random row also averages three directions. Cells marked $<10^{-15}$ have all three run means below $10^{-15}$ in magnitude.}
\label{tab:precision-main}
\begin{tabular}{lrrrr}
\toprule
Control & FP64 & FP32 & BF16 & FP16\\\midrule
Duplicate & $<10^{-15}$ & $<10^{-15}$ & $<10^{-15}$ & $<10^{-15}$\\
Zero-dose sham & $<10^{-15}$ & $<10^{-15}$ & $<10^{-15}$ & $<10^{-15}$\\
Pulse--inverse & $(3.17\pm3.9)10^{-9}$ & $0.0168\pm0.0048$ & $0.0402\pm0.0017$ & $0.0492\pm0.0083$\\
Matched random & $(1.14\pm1.8)10^{-8}$ & $0.0175\pm0.0042$ & $0.0404\pm0.0021$ & $0.048\pm0.005$\\
Rate compensated & $(3.03\pm5.2)10^{-8}$ & $0.0169\pm0.0023$ & $0.0415\pm0.00042$ & $0.0473\pm0.0055$\\
Canonicalization & $(4.09\pm7.1)10^{-11}$ & $0.0138\pm0.0026$ & $0.0397\pm0.0017$ & $0.051\pm0.0026$\\
Unchanged rule & $0.0458\pm0.002$ & $0.0451\pm0.0017$ & $0.0465\pm0.0027$ & $0.0584\pm0.0074$\\
\bottomrule
\end{tabular}
\end{table}

\paragraph{Numerical floors.}
The round-trip initial maximum relative error across weight and buffer families is $3.56\times10^{-17}$ in FP64 and $2.13\times10^{-8}$ with FP32 state. Immediate relative logit errors are $3.86\times10^{-16}$ (FP64), $1.89\times10^{-7}$ (FP32), $1.65\times10^{-3}$ (BF16), and $2.10\times10^{-4}$ (FP16). The FP64 implementation floor uses sixteen-step repeats from a diagnostic run at step 500 and from three independent runs at step 16500. These repeats give exactly equal duplicate states and KL at all 64 recorded steps, with original-versus-functional weight discrepancy at most $2.961\times10^{-14}$.

\paragraph{Branch conditions.}
The derivative statements require smooth branches, which the following checks cover. The exact-polar rank margin $\sigma_{\min}/(\sigma_{\max}\max(m,n)\epsilon_{\rm FP64})$ has minimum $2.209\times10^7$ over the real-matrix groups. The minimum distance to the NS normalization floor is $0.001292$, and no sampled $\pm h$ pair crosses the floor. Forty-five NS tests at repeated spectra, rank deficiency, and below-floor inputs give maximum recurrence/AD relative discrepancy $1.177\times10^{-15}$. Twenty-four full-step functional-map checks give maximum relative discrepancy $8.422\times10^{-17}$. For auxiliary Adam entries with zero second moment, the implementation assigns derivative zero along the identically zero state and rejects any tangent that leaves this stratum. This restricted directional convention does not imply ambient differentiability of $\sqrt v$ at zero. The recorded branch checks cover the NS floor and these second-moment tangents rather than every operator throughout training. Smooth derivative statements refer to the high-precision realization, and quantized execution is assessed by the paired finite-precision controls above.
\FloatBarrier

\subsection{Cross-model and optimizer-variant compatibility check}
\label{app:variant-check}
We run a small exploratory extension to test whether the state-resolved response construction adapts beyond the main SwiGLU--Muon--NS5 setting. The protocol follows the main SwiGLU--Muon setup. We vary the gated activation and the Muon update branch, giving GEGLU with Muon--NS5, SwiGLU with Muon--NS3, GEGLU with Muon--NS3, and SwiGLU with Muon without Nesterov.

\begin{table}[!htbp]
\centering
\small
\caption{Exploratory compatibility check across model and Muon variants. Relative KL errors are recordwise medians and means over the $5\times5$ one-step pilot. The final columns report numerical checks of function preservation and the implemented response map.}
\label{tab:variant-compatibility}
\begin{tabular}{lrrrrr}
\toprule
Model and update & $n$ & Med. rel. KL & Mean rel. KL & Map parity & Max inv. \\
\midrule
GEGLU + NS5 & 50 & 3.15\% & 3.47\% & $6.4\times10^{-17}$ & $2.5\times10^{-14}$ \\
SwiGLU + NS3 & 50 & 1.22\% & 1.86\% & $2.4\times10^{-17}$ & $2.1\times10^{-14}$ \\
GEGLU + NS3 & 50 & 2.30\% & 2.32\% & $2.5\times10^{-17}$ & $2.5\times10^{-14}$ \\
SwiGLU + no Nesterov & 50 & 2.86\% & 3.24\% & $5.1\times10^{-17}$ & $2.5\times10^{-14}$ \\
\bottomrule
\end{tabular}
\end{table}

All four branches preserve the initial function to at most $2.5\times10^{-14}$ in maximum absolute logit error. Automatic-differentiation map parity is below $6.4\times10^{-17}$, and centered finite-difference checks remain below $1.5\times10^{-7}$ under step halving. The pilot relative KL errors range from $1.22\%$ to $3.15\%$ in the recordwise median. These results show that Libra's state propagation and local readout remain usable across different neural-network and Muon optimizer variants.

\subsection{Synthetic algebra checks}
\label{app:synthetic}
Deterministic NumPy float64 checks with a fixed algebra-check draw test the algebraic identities on small matrices and a two-factor scalar model (Table~\ref{tab:checks}).

\begin{table}[!htbp]
\centering\small\tablestyle
\caption{Deterministic \emph{synthetic} algebra checks in float64 on small matrices and a scalar model. FD denotes centered finite differences.}
\label{tab:checks}
\begin{tabularx}{\linewidth}{@{}Yr@{}}\toprule
\bfseries Check & \bfseries observed error\\\midrule
Homogeneity identity, maximum absolute error & $3.47\times10^{-16}$\\
Heterogeneous polar derivative, maximum relative FD error & $3.78\times10^{-10}$\\
Polar energy decomposition, maximum absolute error & $2.66\times10^{-15}$\\
Overall-scale invariance of polar response, relative error & $1.11\times10^{-15}$\\
Uniform polar derivative, norm & $1.61\times10^{-15}$\\
Finite-horizon covariant response, relative error & $8.40\times10^{-11}$\\
Finite-horizon retained response, relative error & $2.04\times10^{-10}$\\
Uniform compensated trajectory, maximum relative error & $6.84\times10^{-16}$\\
Canonicalized trajectory, maximum relative error & $2.43\times10^{-17}$\\
Bilinear Taylor remainder identity, absolute error & $7.51\times10^{-17}$\\
KL quadratic coefficient at dose $10^{-3}$, relative error & $1.87\times10^{-2}$\\\bottomrule
\end{tabularx}
\end{table}
All rows except the last test exact identities and attain roundoff or finite-difference precision. The KL quadratic coefficient is instead a finite-dose asymptotic approximation, and its error decreases across the tested small-dose sequence. The scalar counterexample reproduces log-log slopes of 2 and 1.03 for function change and of 4 and 2.07 for KL in the balanced and imbalanced cases, matching the orders in Proposition~\ref{prop:counterexample}.

\FloatBarrier

\section{Component Propagation, Finite-Dose Range, and Cost}
\label{app:bridge-experiment}
Section~\ref{sec:mechanism} splits the NS5--polar derivative difference into normal, amplitude, and off-diagonal energy, but matrix energy does not reveal which of these differences reach the model's predictions. This appendix propagates each component separately along one fixed NS5 trajectory to answer three questions. How does observable projection redistribute the components? How much local predictive information does each component carry? Over which doses and checkpoints does the complete local response predict finite interventions? The final subsection measures the cost of the diagnostic itself.

\subsection{Component interventions on a fixed trajectory}
All variants share the NS5 control states $S_t$, state Jacobians $A_t$, training batches, scalar learning rates, and terminal probe windows, so they differ only in the forcing they inject. For each up/down matrix at each control step, the polar comparator is matched to NS5 by
\[
 \alpha_t=\frac{\|\mathcal N_5(Z_t)\|_F}{\|\mathcal P(Z_t)\|_F}
\]
and held fixed under the channel perturbation. This zero-dose match removes the norm difference at every local control point, while the reference trajectory remains NS5 throughout.

Let $\Delta_{N,t},\Delta_{A,t},\Delta_{O,t}$ denote the normal, amplitude, and off-diagonal components of $L_{\mathrm{NS5},t}-\alpha_t L_{\mathcal P,t}$. After the transposed down-side convention and the actual matrix learning rate are applied, component $j$ injects the weight forcing $c_{j,t}^W=-\eta_t\Delta_{j,t}$ and no direct buffer forcing. Each component is then propagated as a separate tangent,
\begin{equation}
 r_{j,0}=0,\qquad r_{j,t+1}=A_t r_{j,t}+c_{j,t},\qquad
 g_j=Dz(S_T)r_{j,T},\quad j\in\{N,A,O\}.
 \label{eq:bridge-component-propagation}
\end{equation}
A component without direct buffer forcing still reaches the optimizer buffers at later steps through $A_t$. At every step, the sum of the analytic original-rule forcing blocks is checked against $A_tK_qS_t-K_qS_{t+1}$, the forcing $b_t(q)$ of Theorem~\ref{thm:response}.

The component tangents define the surrogates. Let $g_{\rm tr}$ be the complete transported logit tangent, let $g_{\rm mem}=g_{\rm ret}-g_{\rm tr}$ be the propagated initial-memory difference, and define
\[
 g_B=g_{\rm tr}-g_N-g_A-g_O.
\]
The base tangent $g_B$ keeps the NS5 outer pullback but replaces the local shape derivative by the norm-matched polar derivative, so it serves as the polar-shape surrogate (P). Adding $g_A$ gives the polar-plus-amplitude surrogate (P+A), and subtracting $g_N$, $g_A$, or $g_O$ from the complete response gives the component omissions (No N, No A, No O). Retained versions add the same $g_{\rm mem}$ to every surrogate, so no comparison alters the initial-history convention. The original-rule polar surrogate (P rule) further subtracts the propagated forcing $\eta_t D[\mathcal N_5(Z_t)-\alpha_t\mathcal P(Z_t)]$ from $g_B$ in the signed tall-matrix convention, which replaces both terms of Eq.~\eqref{eq:bridge-original} by their matched-polar counterparts. Every surrogate still uses the NS5 control states and Jacobians, so P rule is a local forcing comparison rather than the endpoint of a separately trained polar optimizer.

Combining the components retains all of their interference. For $i,j\in\{B,N,A,O,\mathrm{mem}\}$, the full signed Gram matrix is
\[
 H_{ij}=\frac1{|\mathcal X|}\sum_{x\in\mathcal X}g_i(x)^\top F_xg_j(x).
\]
The transported response sums the $B,N,A,O$ block, and the retained response sums all five rows and columns. When only the upper triangle is displayed, each cross term is counted twice. The self-energy shares $H_{jj}/\sum_{k\in\{N,A,O\}}H_{kk}$ describe how projected self energy is distributed among the three gap components. Their denominator excludes cross terms, so they are not additive contributions to KL.

For the one-step forcing shares in Figure~\ref{fig:component-bridge}a, the preprojection energies are $\|c_{j,0}^W\|_F^2$, summed over matrices after the actual learning rates. Because the rates enter before the comparison, matrix-rate weighting cannot explain how the shares change under the terminal Jacobian/Fisher map. Multi-step component responses additionally contain state propagation and cross-time interference.

\subsection{Coverage, error measures, and derivative checks}
The study reuses the independent 500-step checkpoints of three held-out runs and the 16500-step checkpoints of three independent runs. Each checkpoint receives four new balanced Rademacher channel directions, generated as four fixed direction draws by the per-layer construction of the independent confirmation and unused by any calibration. Both state conventions are evaluated at $T\in\{1,4\}$ and $s\in\pm\{0.03125,0.0625,0.125\}$ on validation windows 8192--8207, which are disjoint from the calibration, confirmation, and earlier probe-resampling windows. No coefficient is fitted on these outcomes, so every KL prediction is raw. Because the two checkpoint groups also differ in independent run, their comparison extends coverage across training stages but does not isolate training time as a cause. A calibration-run, direction-95000 smoke case served only for implementation checks and is excluded from evaluation.

Two error measures separate local information loss from finite-dose accuracy. The first compares a surrogate logit tangent $\widehat g$ with the complete tangent $g$ under the same state convention,
\begin{equation}
 E_F(\widehat g)=
 \sqrt{\frac{\mathbb E_x[(\widehat g-g)^\top F_x(\widehat g-g)]}
 {\mathbb E_x[g^\top F_xg]}},
 \label{eq:bridge-fisher-error}
\end{equation}
where the expectation covers all tokens in the sixteen windows. The second compares raw predicted and measured KL. For each run--direction--dose case, both are averaged over the sixteen windows before median relative error with denominator $\max(|\mathrm{KL}|,10^{-20})$, MAE, and Spearman correlation are computed. Signed-loss error is compared with a zero predictor. Tables report the mean and sample SD of three run-level summaries because the four directions and sixteen windows are dependent cases within each run. Values called pooled in the text are instead medians over all 72 run--direction--dose cases. Because KL is averaged over windows before relative error is formed, they are not directly comparable with the recordwise pooled confirmation errors in Section~\ref{sec:confirmation}. The experiment record keeps the run-level and recordwise summaries together with the unweighted matrix derivative energies.

Logit derivative error is $\norm{v_{\rm FD}-v_{\rm AD}}_2/\max(\norm{v_{\rm AD}}_2,10^{-30})$ within each window. The main protocol checks centered actual-path derivatives at $h=10^{-4}$ and $h/2$, independently of the intervention doses. Some four-step cases retained appreciable truncation error at this resolution, so a follow-up check fixed after that observation tests all 24 prespecified checkpoint--direction combinations at $h\in\{10^{-5},10^{-6}\}$ on the first four probe windows. The twelve late checkpoint--direction cases receive a further check at $h\in\{10^{-7},10^{-8}\}$. These follow-up checks leave the intervention doses unchanged, select no case by prediction quality, and keep every unresolved derivative in the records.

\subsection{Findings}
\paragraph{Projection reweights the gap components.}
The terminal Jacobian/Fisher map makes normal forcing nearly invisible and amplitude forcing more prominent. At 500 steps, pooled over runs and directions, the normal component carries 21.9\% of summed one-step weight-forcing energy but only 0.05\% of projected self energy, while the amplitude share rises from 10.1\% to 50.8\% (Figure~\ref{fig:component-bridge}a). The run-level shares in Table~\ref{tab:bridge-components} agree, and at 16500 steps the off-diagonal component holds the largest one-step share ($75.7\pm0.87\%$). The signed cross terms change sign across checkpoint groups and horizons, from $-2.99\%$ at 500 steps to $12.5\%$ at 16500 steps for $T=1$, so the components interfere in ways that self-energy shares alone do not record.

\paragraph{Amplitude correction alone does not recover the NS5 tangent.}
Table~\ref{tab:bridge-surrogates} measures how much local information each component carries. Omitting normal forcing costs little, with relative Fisher errors of $0.912\%$ for transported one-step responses at 500 steps and $2.47\%$ at 16500 steps. Omitting amplitude or off-diagonal forcing costs far more, $27.9\%$ and $29\%$ at 500 steps. The polar-shape surrogate errs by $39.6\%$, and adding the amplitude correction lowers this only to $29.1\%$. P+A and No O differ only by $g_N$, so their nearly equal errors follow from the small projected normal component and show that correcting spectral amplitudes leaves the off-diagonal vector response missing. At 16500 steps, omitting off-diagonal forcing still costs $25.7\pm12\%$. P rule, which also replaces the second term of Eq.~\eqref{eq:bridge-original}, has the largest early error ($42.4\%$).

\begin{table}[!htbp]
\centering\small
\setlength{\tabcolsep}{3pt}
\caption{Projected Fisher self-energy shares of the NS5--polar gap components, in \% (mean $\pm$ sample SD across three independent runs). Within each run and horizon, Gram entries are averaged over sixteen windows and four directions before each share is computed. N, A, and O divide each self energy by the sum of the three, and Cross divides the signed doubled cross-term sum by the same denominator, so the columns are not additive KL contributions. N, A, and O denote the normal, amplitude, and off-diagonal components.}
\label{tab:bridge-components}
\begin{tabular}{lrrrrr}
\toprule
Step & $T$ & N & A & O & Cross\\\midrule
500 & 1 & $0.0503\pm0.0096$ & $49.9\pm9.1$ & $50\pm9$ & $-2.99\pm8.3$\\
500 & 4 & $0.0579\pm0.0091$ & $42.9\pm6.7$ & $57.1\pm6.7$ & $3.45\pm4.3$\\
16500 & 1 & $0.848\pm0.62$ & $23.4\pm0.58$ & $75.7\pm0.87$ & $12.5\pm7.4$\\
16500 & 4 & $0.758\pm0.46$ & $28.4\pm23$ & $70.8\pm23$ & $-8.52\pm16$\\
\bottomrule
\end{tabular}
\end{table}
\begin{table}[!htbp]
\centering\small
\setlength{\tabcolsep}{3pt}
\caption{Local information loss of component surrogates, measured by the relative Fisher error of Eq.~\eqref{eq:bridge-fisher-error} against the complete tangent, in \% (mean $\pm$ sample SD across three independent runs). Each direction averages sixteen-window energies before the ratio is taken, and each run takes the median over four directions. P keeps the NS5 pullback with the matched polar shape derivative, P+A adds the amplitude correction, and P rule replaces both local original-rule terms. No N, No A, and No O omit the normal, amplitude, and off-diagonal components. Retained variants share one memory term. C/R denote transported/retained optimizer state.}
\label{tab:bridge-surrogates}
\begin{tabular}{lrrrrrrrr}
\toprule
Step & State & $T$ & P & P+A & No N & No A & No O & P rule\\\midrule
500 & C & 1 & $39.6\pm2.1$ & $29.1\pm0.6$ & $0.912\pm0.029$ & $27.9\pm4.5$ & $29\pm0.62$ & $42.4\pm2.7$\\
500 & C & 4 & $31.4\pm0.97$ & $23.9\pm2.2$ & $0.761\pm0.044$ & $20.3\pm1.9$ & $23.7\pm2$ & $34.1\pm1.7$\\
500 & R & 1 & $42.1\pm2.6$ & $31.1\pm1.1$ & $0.979\pm0.053$ & $29.5\pm5.2$ & $31\pm1.1$ & $45.7\pm2.5$\\
500 & R & 4 & $34\pm3.8$ & $25.5\pm3.1$ & $0.823\pm0.043$ & $21.6\pm3.8$ & $25.4\pm3$ & $36.9\pm4.9$\\
16500 & C & 1 & $29\pm13$ & $26.1\pm12$ & $2.47\pm0.2$ & $14.2\pm5.9$ & $25.7\pm12$ & $32.5\pm16$\\
16500 & C & 4 & $31.6\pm11$ & $25.6\pm12$ & $2.96\pm1.6$ & $20.8\pm12$ & $23\pm10$ & $47.8\pm34$\\
16500 & R & 1 & $39\pm20$ & $34.3\pm17$ & $3.24\pm0.46$ & $20\pm9.7$ & $33.6\pm17$ & $45\pm23$\\
16500 & R & 4 & $34.9\pm19$ & $35.5\pm21$ & $4.08\pm2.6$ & $39.4\pm31$ & $34.7\pm25$ & $53.3\pm22$\\
\bottomrule
\end{tabular}
\end{table}

\paragraph{Finite-dose accuracy depends on dose and checkpoint.}
At 500 steps, the complete transported prediction has pooled median relative KL errors of $0.0592$ at $T=1$ and $0.0433$ at $T=4$, compared with $0.233$ and $0.183$ for P. Table~\ref{tab:bridge-finite-dose} shows the same ordering in means of run medians ($0.0643$ and $0.0429$ versus $0.238$ and $0.179$). Under retention at $T=1$, pooled medians for all variants lie between $0.206$ and $0.228$, so finite-dose error no longer separates the components. The dose dependence in Table~\ref{tab:bridge-dose-covector} explains why the tested range matters. Transported one-step error rises from $0.0264$ and $0.0329$ at $s=-0.03125$ and $+0.03125$ to $0.134$ and $0.212$ at $s=-0.125$ and $+0.125$, showing a strong dose dependence; the local expansion in Eq.~\eqref{eq:kl-response} does not guarantee accuracy throughout this range. Retained one-step errors follow the same trend at 2.5 to 3.5 times the transported level.

The 16500-step checkpoints mark the limit of the local approximation. The complete one-step prediction has pooled median $0.4026$ but a mean of run medians of $1.6\pm2.4$, and four-step errors reach order $10^5$ to $10^6$ for every variant. In this regime surrogate rankings become unstable. The transported polar-shape surrogate has a lower pooled one-step median than the complete prediction ($0.3690$ versus $0.4026$), although Table~\ref{tab:bridge-surrogates} still assigns it a local Fisher error of $29\pm13\%$. Finite-dose error therefore cannot show which components matter, and $E_F$ remains the measure of local information loss.

\begin{table}[!htbp]
\centering\small
\setlength{\tabcolsep}{3pt}
\caption{Finite-dose accuracy of raw KL predictions, measured by median relative KL error (mean $\pm$ sample SD across three independent runs). Each run median covers four directions and six doses after sixteen-window averaging, so entries are means of run medians and differ from the pooled medians quoted in the text. Full uses the complete state response, and P, P+A, No O, and P rule are the surrogates of Table~\ref{tab:bridge-surrogates}. C/R denote transported/retained optimizer state.}
\label{tab:bridge-finite-dose}
\begin{tabular}{lrrrrrrr}
\toprule
Step & State & $T$ & Full & P & P+A & No O & P rule\\\midrule
500 & C & 1 & $0.0643\pm0.014$ & $0.238\pm0.023$ & $0.152\pm0.04$ & $0.15\pm0.04$ & $0.316\pm0.018$\\
500 & C & 4 & $0.0429\pm0.0096$ & $0.179\pm0.022$ & $0.141\pm0.029$ & $0.139\pm0.028$ & $0.236\pm0.016$\\
500 & R & 1 & $0.207\pm0.022$ & $0.206\pm0.027$ & $0.209\pm0.052$ & $0.21\pm0.051$ & $0.22\pm0.027$\\
500 & R & 4 & $0.0853\pm0.02$ & $0.142\pm0.028$ & $0.13\pm0.021$ & $0.128\pm0.021$ & $0.176\pm0.024$\\
16500 & C & 1 & $1.6\pm2.4$ & $1.64\pm2.4$ & $1.61\pm2.4$ & $1.67\pm2.5$ & $1.52\pm2.1$\\
16500 & C & 4 & $(7.57\pm8.5)10^{5}$ & $(5.2\pm4.6)10^{5}$ & $(5.47\pm5.8)10^{5}$ & $(5.56\pm5.7)10^{5}$ & $(4.11\pm3.5)10^{5}$\\
16500 & R & 1 & $1.27\pm1.9$ & $1.26\pm1.8$ & $1.29\pm1.9$ & $1.28\pm1.9$ & $1.27\pm1.7$\\
16500 & R & 4 & $(3.39\pm3)10^{5}$ & $(3.67\pm2.6)10^{5}$ & $(3.48\pm2.8)10^{5}$ & $(3.8\pm2.9)10^{5}$ & $(3.3\pm2.6)10^{5}$\\
\bottomrule
\end{tabular}
\end{table}
\begin{table}[!htbp]
\centering\small
\setlength{\tabcolsep}{3pt}
\caption{Dose dependence of the complete raw prediction (mean $\pm$ sample SD across three independent runs). At each signed dose, each run takes the median relative KL error over four directions after sixteen-window averaging. Spearman $\rho$ is computed within run over the same four directions and is therefore only descriptive. C/R denote transported/retained optimizer state.}
\label{tab:bridge-dose-covector}\label{tab:bridge-dose-retained}
\begin{tabular}{lrrrrrr}
\toprule
Step & $T$ & $s$ & C rel. error & R rel. error & C $\rho$ & R $\rho$\\\midrule
500 & 1 & -0.125 & $0.134\pm0.032$ & $0.4\pm0.032$ & $-0.0667\pm0.42$ & $-0.267\pm0.23$\\
500 & 1 & -0.0625 & $0.0578\pm0.0047$ & $0.2\pm0.047$ & $0.733\pm0.12$ & $0.267\pm0.31$\\
500 & 1 & -0.03125 & $0.0264\pm0.0033$ & $0.0857\pm0.045$ & $0.933\pm0.12$ & $0.867\pm0.12$\\
500 & 1 & 0.03125 & $0.0329\pm0.011$ & $0.111\pm0.019$ & $1\pm0$ & $0.867\pm0.12$\\
500 & 1 & 0.0625 & $0.0781\pm0.026$ & $0.264\pm0.016$ & $0.933\pm0.12$ & $0.8\pm0$\\
500 & 1 & 0.125 & $0.212\pm0.04$ & $0.528\pm0.003$ & $0.6\pm0.35$ & $0.8\pm0$\\
500 & 4 & -0.125 & $0.0906\pm0.047$ & $0.223\pm0.051$ & $0.733\pm0.31$ & $0.667\pm0.23$\\
500 & 4 & -0.0625 & $0.0491\pm0.023$ & $0.0603\pm0.019$ & $0.867\pm0.12$ & $0.733\pm0.31$\\
500 & 4 & -0.03125 & $0.0247\pm0.0089$ & $0.0331\pm0.0038$ & $1\pm0$ & $0.933\pm0.12$\\
500 & 4 & 0.03125 & $0.0291\pm0.016$ & $0.0676\pm0.025$ & $1\pm0$ & $1\pm0$\\
500 & 4 & 0.0625 & $0.0573\pm0.037$ & $0.121\pm0.053$ & $0.933\pm0.12$ & $0.933\pm0.12$\\
500 & 4 & 0.125 & $0.124\pm0.095$ & $0.264\pm0.13$ & $0.8\pm0$ & $0.667\pm0.42$\\
16500 & 1 & -0.125 & $2.83\pm4.1$ & $2.04\pm3.2$ & $-0.133\pm0.61$ & $-0.133\pm0.76$\\
16500 & 1 & -0.0625 & $1.79\pm2.6$ & $1.28\pm2$ & $0\pm0.8$ & $-7.4\times10^{-17}\pm0.53$\\
16500 & 1 & -0.03125 & $1.21\pm1.8$ & $0.886\pm1.3$ & $0.4\pm0.69$ & $0.733\pm0.31$\\
16500 & 1 & 0.03125 & $1.02\pm1.4$ & $0.661\pm0.96$ & $0.933\pm0.12$ & $0.733\pm0.31$\\
16500 & 1 & 0.0625 & $1.98\pm2.9$ & $1.63\pm2.5$ & $0.8\pm0.35$ & $0.667\pm0.23$\\
16500 & 1 & 0.125 & $2.78\pm4.5$ & $2.56\pm3.9$ & $0.733\pm0.31$ & $0.8\pm0$\\
16500 & 4 & -0.125 & $(4.01\pm5.3)10^{6}$ & $(1.32\pm1.2)10^{6}$ & $0.0667\pm0.64$ & $3.7\times10^{-17}\pm0.69$\\
16500 & 4 & -0.0625 & $(1.07\pm1.5)10^{6}$ & $(4.44\pm3.7)10^{5}$ & $-0.0667\pm0.95$ & $0.2\pm0.2$\\
16500 & 4 & -0.03125 & $(2.95\pm3.8)10^{5}$ & $(1.07\pm0.86)10^{5}$ & $-0.0667\pm0.76$ & $0.333\pm0.64$\\
16500 & 4 & 0.03125 & $(2.6\pm2.9)10^{5}$ & $(1.05\pm0.67)10^{5}$ & $0.0667\pm0.76$ & $0.4\pm0.4$\\
16500 & 4 & 0.0625 & $(1.03\pm1.4)10^{6}$ & $(3.34\pm3.1)10^{5}$ & $0.267\pm0.23$ & $0.267\pm0.23$\\
16500 & 4 & 0.125 & $(3.6\pm4.5)10^{6}$ & $(1.37\pm1.1)10^{6}$ & $-0.0667\pm0.64$ & $-0.467\pm0.58$\\
\bottomrule
\end{tabular}
\end{table}

\paragraph{Numerical resolution.}
Table~\ref{tab:bridge-fd} checks the four-step tangent itself. At the 500-step checkpoints, the maximum logit derivative errors at $h=10^{-6}$ are $1.51\times10^{-7}$ and $3.72\times10^{-6}$ for transported and retained state. The later checkpoints are more sensitive. At $h=10^{-7}$ their maxima are $0.003045$ and $9.74\times10^{-4}$, but decreasing the step to $10^{-8}$ raises them to $0.0256$ and $0.009046$, consistent with the arithmetic term of Eq.~\eqref{eq:fd-resolution}. The smallest tested step is therefore not the most accurate reference. Because these checks use four windows per case and steps far below the intervention doses, they validate the local tangent rather than the finite-dose predictions. At the late checkpoints the two diverge, with mean run-median derivative errors of $2.55\times10^{-4}$ and $1.91\times10^{-4}$ at $h=10^{-7}$ while the four-step predictions fail, which points to the finite-dose remainder of Eq.~\eqref{eq:prediction-budget}.

\begin{table}[!htbp]
\centering\small
\setlength{\tabcolsep}{3pt}
\caption{Four-step FD resolution. The central logit statistic is mean $\pm$ sample SD across three run medians; each run median uses four directions and four windows. The last two columns retain global maxima over all twelve checkpoint--direction cases and four windows, so worst-case errors are not averaged away. C/R denote transported/retained.}
\label{tab:bridge-fd}
\begin{tabular}{lrrrrr}
\toprule
Step & State & $h$ & Mean run median & Max logit & Max Fisher\\\midrule
500 & C & $1.00\times10^{-6}$ & $(6.3\pm1.7)10^{-8}$ & $1.51\times10^{-7}$ & $1.76\times10^{-7}$\\
500 & C & $1.00\times10^{-5}$ & $(0.682\pm1.2)10^{-6}$ & $1.42\times10^{-5}$ & $1.81\times10^{-5}$\\
500 & R & $1.00\times10^{-6}$ & $(2.06\pm2.6)10^{-7}$ & $3.72\times10^{-6}$ & $5.24\times10^{-6}$\\
500 & R & $1.00\times10^{-5}$ & $(1.66\pm2.9)10^{-5}$ & $3.68\times10^{-4}$ & $5.18\times10^{-4}$\\
16500 & C & $1.00\times10^{-8}$ & $0.002\pm0.0015$ & 0.0256 & 0.02887\\
16500 & C & $1.00\times10^{-7}$ & $(2.55\pm1.5)10^{-4}$ & 0.003045 & 0.002269\\
16500 & C & $1.00\times10^{-6}$ & $0.0146\pm0.023$ & 0.5774 & 0.7977\\
16500 & C & $1.00\times10^{-5}$ & $0.393\pm0.47$ & 3.392 & 2.878\\
16500 & R & $1.00\times10^{-8}$ & $0.00284\pm0.0017$ & 0.009046 & 0.008074\\
16500 & R & $1.00\times10^{-7}$ & $(1.91\pm0.79)10^{-4}$ & $9.74\times10^{-4}$ & $9.93\times10^{-4}$\\
16500 & R & $1.00\times10^{-6}$ & $0.00557\pm0.0072$ & 0.09959 & 0.1092\\
16500 & R & $1.00\times10^{-5}$ & $0.332\pm0.4$ & 9.468 & 4.094\\
\bottomrule
\end{tabular}
\end{table}

\subsection{Measured diagnostic cost}
\label{app:bridge-cost}
Full-state sensitivity adds roughly an order of magnitude to ordinary continuation. On host A, four control steps take a median $0.488$ s without sensitivity and $6.183$ s with one-direction sensitivity, and peak allocated memory grows from $12.64$ to $18.43$ GiB (Table~\ref{tab:bridge-overhead}). The time ratio is about $12.7$ on host A and between $14.1$ and $14.7$ on host B at every horizon. Both costs grow linearly with $T$, so one-direction sensitivity over 64 steps takes $99.18$ s on host A. Peak memory is essentially constant beyond $T=4$, and a single-window readout takes $0.0456$ s. The table extends to $T=64$ to show this scaling, whereas local predictions are validated only through $T=4$.

\begin{table}[!htbp]
\centering
\caption{Measured FP64 diagnostic cost on two H200 hosts. Times are median synchronized seconds over $n$ repetitions, and checkpoint preparation is observed once. Peak is the maximum allocated GiB across repetitions and both hosts and includes resident tensors. Trajectory rows include ordinary continuation, and JVP rows propagate one direction.}
\label{tab:bridge-overhead}
\small
\setlength{\tabcolsep}{4pt}
\begin{tabular}{lrrrrr}
\toprule
Phase & $T$ & $n$ & Host A (s) & Host B (s) & Peak (GiB)\\
\midrule
Checkpoint preparation & -- & 1 & 4.64 & 6.964 & 4.88\\
Ordinary step & -- & 5 & 0.123 & 0.1468 & 10.62\\
Ordinary trajectory & 1 & 5 & 0.1223 & 0.1464 & 10.62\\
Ordinary trajectory & 4 & 5 & 0.4884 & 0.5852 & 12.64\\
Ordinary trajectory & 8 & 5 & 0.9732 & 1.196 & 12.65\\
Ordinary trajectory & 16 & 5 & 1.949 & 2.339 & 12.65\\
Ordinary trajectory & 64 & 5 & 7.793 & 9.499 & 12.65\\
One-window readout & -- & 5 & 0.04556 & 0.05813 & 5.32\\
One-direction JVP & -- & 5 & 1.435 & 1.979 & 14.38\\
Trajectory + JVP & 1 & 5 & 1.547 & 2.109 & 14.37\\
Trajectory + JVP & 4 & 5 & 6.183 & 8.601 & 18.43\\
Trajectory + JVP & 8 & 5 & 12.36 & 16.93 & 18.43\\
Trajectory + JVP & 16 & 5 & 24.84 & 33.54 & 18.43\\
Trajectory + JVP & 64 & 5 & 99.18 & 134.2 & 18.44\\
\bottomrule
\end{tabular}
\end{table}

The overhead comes from the JVP through each full training step, which takes $1.435$ s against $0.123$ s for an ordinary step on host A. To bound activation memory, sensitivity accumulates per-example gradients over the same eight training sequences, whereas ordinary continuation evaluates the full batch. A computed logit tangent serves all six scalar doses, but each additional direction requires its own propagation and each additional probe set its own readout.

The timings use deterministic FP64 arithmetic on the same 106.57M checkpoint, with synchronized wall time, warm-up, and five repetitions per repeated phase on one H200 in each of two hosts. Checkpoint preparation is observed once per host. The target GPU ran no compute process before the benchmark and only the benchmark process at completion, but no continuous occupancy trace was recorded, and other GPUs on each host could remain occupied. The component experiment carries several additional tangents and validation dose branches on shared GPUs, so its job durations are not used as cost measurements.

\FloatBarrier
\section{Two-Dimensional Intervention Planes}
\label{app:response-plane}
\paragraph{Model and fixed plane.}
We train three new 106.57M-parameter prefixes with three independent runs for 500 steps on the original 128M-token shard, preserving all optimizer buffers and the sequential data cursor. The architecture and Muon/auxiliary Adam settings are those of Appendix~\ref{app:core-experiments}. Prefixes use BF16 autocast with FP32 state; all interventions and response calculations use FP64, the high-precision RMSNorm realization, deterministic math attention, and disabled TF32. The two basis directions are balanced Rademacher channel vectors with unit RMS on block 0 or block 9, generated with two fixed direction draws under the common direction generator. The basis is fixed across independent runs. All branches use transported optimizer history, the unchanged learning rule, and the same next training batch, and are evaluated after one update.

\begin{figure}[!htbp]
\centering
\includegraphics[width=.93\linewidth]{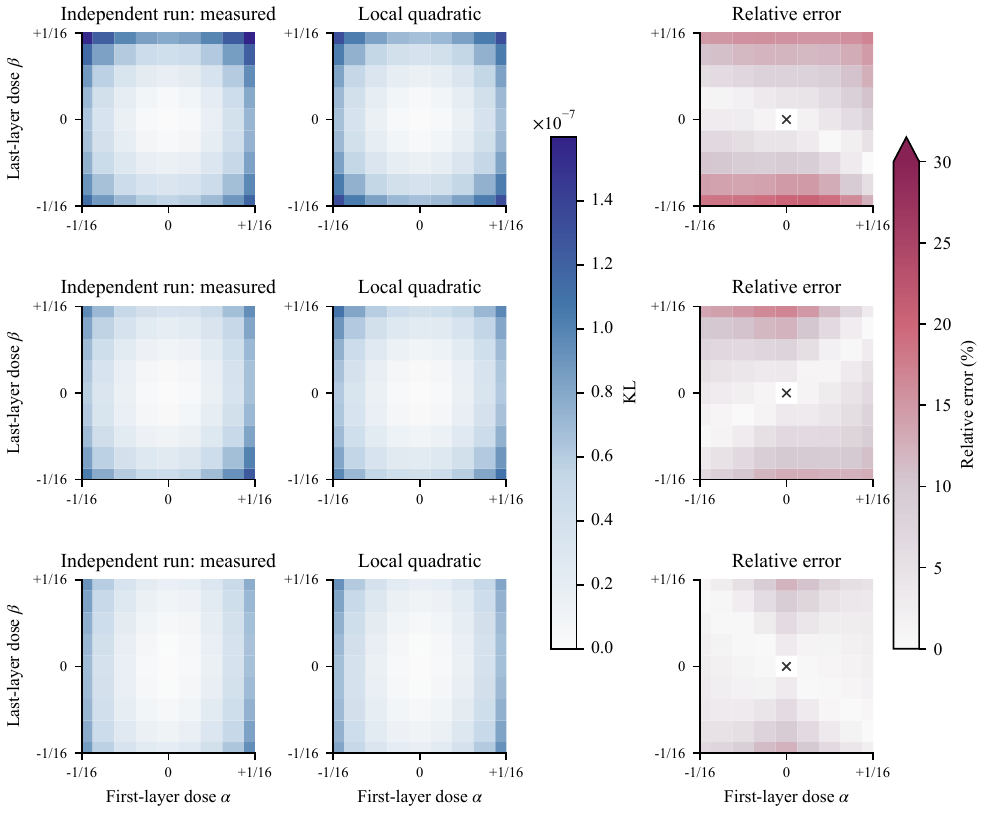}
\caption{All three measured response planes, raw quadratic predictions, and relative errors from independent training runs. Actual and predicted KL share one color range across all rows; errors use a common scale in \%. Each cell is a measured grid coordinate averaged over the four fixed evaluation windows, or its corresponding analytical prediction. The zero-dose relative error is undefined and marked by a cross. Color above $30\%$ would saturate at the indicated upper limit. Absolute differences across runs reflect training randomness; the common comparison is the direction-dependent variation under matched defect norm.}
\label{fig:response-plane-repetitions}
\end{figure}

\paragraph{Grid and observable.}
The grid has nine equally spaced doses per axis in $[-0.0625,0.0625]$, including zero. Probe windows 16384--16387 support local checks, and the plotted predictive changes use windows 16388--16391. For each latter window, two full-state JVPs give logit tangents $v_1,v_2$ and the complete matrix $(M_1)_{ij}=\langle v_i,v_j\rangle_F$. The prediction at $a=(\alpha,\beta)^\top$ is $a^\top M_1a/2$, without a fitted coefficient. Both actual and predicted KL are first averaged over the four windows; the relative error is then computed at each coordinate. The zero-dose coordinate has no relative-error interpretation and is marked separately in Figure~\ref{fig:response-plane-repetitions}. Independent runs are the replication unit; the eighty nonzero coordinates per run are dependent cases.

\paragraph{Matching the actual defect norm.}
Let $B=[\dot\delta_1,\dot\delta_2]$ concatenate the zero-dose one-step weight-defect derivatives and let $G=B^\top B$. A finite transported intervention has pulled-back weight displacement $-\delta_s$ relative to the control update, so we measure its norm directly over all parameter blocks. In each run, the reference intervention $(\alpha,\beta)=(0.03125,0)$ defines the target norm. Sixteen angles $\theta=2\pi j/16$ are fixed in advance. For $u=(\cos\theta,\sin\theta)^\top$, $a=ru/\sqrt{u^\top Gu}$ initializes the radius, where $r$ is the target norm. We then rescale the radius using the measured norm until its relative mismatch is at most $10^{-3}$, allowing at most ten iterations. This matching uses no observed KL. The final maximum mismatches appear in Table~\ref{tab:response-plane}. Along the ring, the local directional gain depends on $M_1$ relative to $G$; its generalized eigenvalue ratios are $1.12$, $1.36$, $3.06$ for the three independent runs.

\begin{table}[!htbp]
\centering\tablestyle
\caption{Response-plane results by independent run. Grid errors are relative errors after averaging KL over four windows, summarized over eighty nonzero coordinates. Ring contrast is the maximum measured KL divided by its minimum over sixteen norm-matched directions. Norm mismatch is the maximum relative deviation from that run's target defect norm.}
\label{tab:response-plane}
\begin{tabular}{rrrrr}
\toprule
Run & Median error (\%) & Max. error (\%) & Ring contrast & Norm mismatch (\%)\\
\midrule
210 & 9.51 & 20.62 & 1.26 & 0.0253 \\
211 & 6.64 & 16.78 & 1.50 & 0.0504 \\
212 & 2.98 & 12.41 & 3.28 & 0.0391 \\
\bottomrule
\end{tabular}
\end{table}

\paragraph{Numerical checks and execution.}
The maximum relative discrepancy between the functional and implemented full-state update maps is below $6.5\times10^{-17}$. At a fixed probe window, the two AD logit tangents are compared with centered actual-path differences at $h=10^{-4}$ and $h/2$; the maximum relative error in the Fisher norm is below $1.5\times10^{-8}$. The initial transformed functions agree within the recorded FP64 logit tolerance. Diagnostics use PyTorch 2.8.0+cu128 on NVIDIA H20 and RTX 4080 SUPER; all three prefixes are trained on H20. A same-checkpoint audit of run 3 at four fixed coordinates on both GPU families gives maximum absolute KL disagreement below $3.7\times10^{-17}$ and nonzero relative disagreement below $6.4\times10^{-9}$ over the four plotted windows. The archived records contain each measured grid cell, norm-matching iterate, source/checkpoint/data hashes, and the runtime metadata.
\FloatBarrier
\section{Additional Experimental Results}
\label{app:additional-experiment-results}

\subsection{Matrix response across training checkpoints}
\begin{table}[!htbp]
\centering\small
\setlength{\tabcolsep}{3pt}
\caption{NS5--polar derivative difference by checkpoint step under zero-mean random channel directions. Within each independent run, Rel. difference is the median over 640 cases (20 up/down matrices and 32 directions), and Normal, Amplitude, and Off-diagonal are fractions of summed difference energy (Eq.~\eqref{eq:gap-energy-main}). Matching $\alpha$ is frozen at zero dose. Entries are mean $\pm$ sample SD over three independent runs.}
\label{tab:ns-gap}
\begin{tabular}{lrrrr}
\toprule
Step & Rel. difference & Normal & Amplitude & Off-diagonal\\\midrule
500 & $0.602\pm0.027$ & $0.19\pm0.003$ & $0.0951\pm0.011$ & $0.714\pm0.012$\\
4500 & $0.606\pm0.0073$ & $0.0981\pm0.0054$ & $0.1\pm0.016$ & $0.802\pm0.016$\\
16500 & $0.758\pm0.05$ & $0.155\pm0.017$ & $0.148\pm0.027$ & $0.696\pm0.042$\\
50500 & $0.897\pm0.066$ & $0.198\pm0.008$ & $0.137\pm0.00041$ & $0.664\pm0.0082$\\
\bottomrule
\end{tabular}
\end{table}
\FloatBarrier

\subsection{Independent prediction and calibrated comparisons}
\begin{table}[!htbp]
\centering\small
\setlength{\tabcolsep}{3pt}
\caption{Independent confirmation on three held-out runs. Cal. applies the KL factor locked on the calibration run, and Raw uses factor 1. Each run contributes 192 window--dose records from two directions, sixteen windows, and six doses, and entries are mean $\pm$ sample SD over runs. Rel. error averages run-level median relative KL errors and therefore differs from the pooled medians in the text, and $\rho$ averages within-run Spearman correlations. KL MAE is in $10^{-7}$ nats/token. Transported state maps weights and optimizer history, whereas retained state maps weights only.}
\label{tab:confirmation-main}
\begin{tabular}{rcclrrr}
\toprule
$T$ & State & Mode & Factor & KL MAE & Rel. error & $\rho$\\\midrule
1 & Transported & Cal. & 1.046 & $0.513\pm0.14$ & $0.0788\pm0.031$ & $0.97\pm0.011$\\
1 & Transported & Raw & 1 & $0.571\pm0.11$ & $0.073\pm0.028$ & $0.97\pm0.011$\\
1 & Retained & Cal. & 1.203 & $1.44\pm0.12$ & $0.184\pm0.021$ & $0.955\pm0.0051$\\
1 & Retained & Raw & 1 & $1.83\pm0.17$ & $0.193\pm0.019$ & $0.955\pm0.0051$\\
4 & Transported & Cal. & 1.023 & $5.92\pm1.2$ & $0.0615\pm0.0086$ & $0.983\pm0.0043$\\
4 & Transported & Raw & 1 & $6.02\pm1$ & $0.0572\pm0.0036$ & $0.983\pm0.0043$\\
4 & Retained & Cal. & 1.084 & $10.2\pm2.2$ & $0.101\pm0.02$ & $0.98\pm0.0049$\\
4 & Retained & Raw & 1 & $12\pm1.7$ & $0.0966\pm0.0089$ & $0.98\pm0.0049$\\
\bottomrule
\end{tabular}
\end{table}
\begin{table}[!htbp]
\centering\small
\setlength{\tabcolsep}{3pt}
\caption{Projection versus scalar defect proxies for transported state at $T=1$ and probe budget $B=64$. Each predictor uses one coefficient fitted on the calibration run and locked, with the confirmation factor for Jacobian/Fisher. Here $\kappa^2$ is the squared full-weight commutator and $\|\delta_s\|^2$ the squared pulled-back weight defect. For each held-out run, metrics are computed over twelve direction--dose cases after averaging predicted and actual KL over matched windows and are then averaged over five fixed probe draws. Entries are mean $\pm$ sample SD over three held-out runs. Rel. error is median relative KL error, and MAE is in $10^{-7}$ nats/token.}
\label{tab:probe-main}
\begin{tabular}{lrrr}
\toprule
Metric & Jacobian/Fisher & Cal. $\kappa^2$ & Cal. $\|\delta_s\|^2$\\\midrule
Rel. error & $0.0838\pm0.038$ & $0.175\pm0.071$ & $0.182\pm0.081$\\
MAE ($10^{-7}$) & $0.513\pm0.18$ & $0.564\pm0.14$ & $0.566\pm0.15$\\
\bottomrule
\end{tabular}
\end{table}

\begin{figure}[!htbp]
\centering
\includegraphics[width=\linewidth]{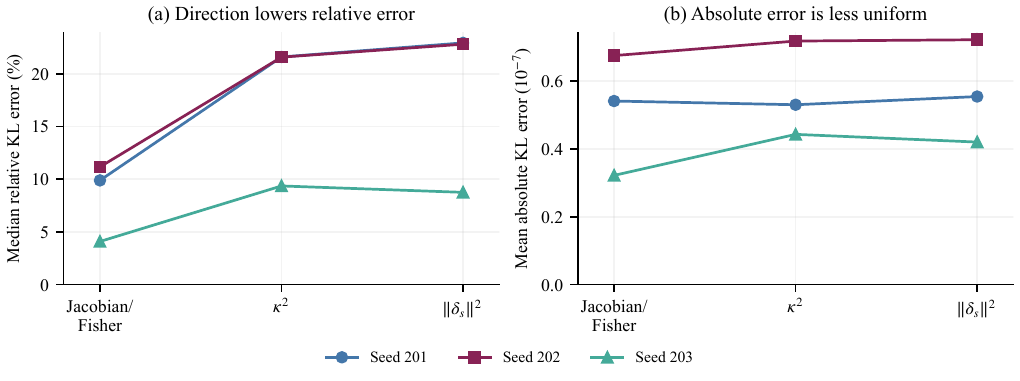}
\caption{Direction-sensitive prediction within each independent run. All predictors are calibrated separately on the calibration run and evaluated on identical transported one-step cases at $B=64$. Points average each run's metric over five probe draws, and lines connect summaries from the same independent run. Relative error is a median over twelve direction--dose cases after averaging KL over probe windows. Jacobian/Fisher lowers relative error in all three independent runs; the absolute-error advantage is smaller, and one held-out run favors the commutator.}
\label{fig:v9-direction}
\end{figure}
\FloatBarrier

\subsection{Local memory interaction and finite-dose benefit}
\begin{figure}[!htbp]
\centering
\includegraphics[width=.97\linewidth]{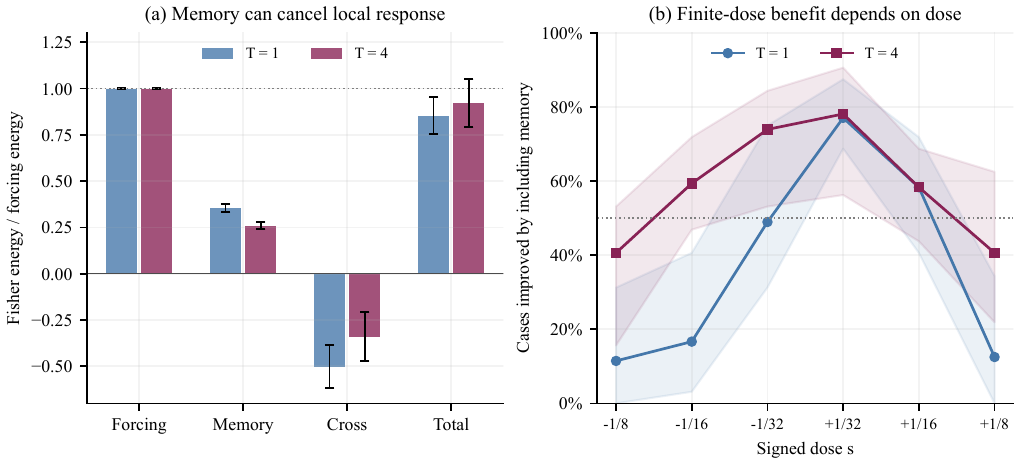}
\caption{Optimizer memory in the predictive response. (a) Forcing, memory, their signed cross term, and total Fisher energy, normalized within each run by forcing energy. Bars average three independent runs; error bars show sample SD. (b) Fractions of finite-dose cases improved by including memory; bands span the three-run fractions. Each run contributes 32 unique direction--window tangents per horizon to (a) and 32 direction--window cases at each signed dose to (b). The retained-state confirmation protocol is given in Appendix~\ref{app:supp-memory}.}
\label{fig:v9-memory-finite}
\end{figure}
\FloatBarrier

\subsection{Derivative resolution and finite-dose range}
\begin{figure}[!htbp]
\centering
\includegraphics[width=.97\linewidth]{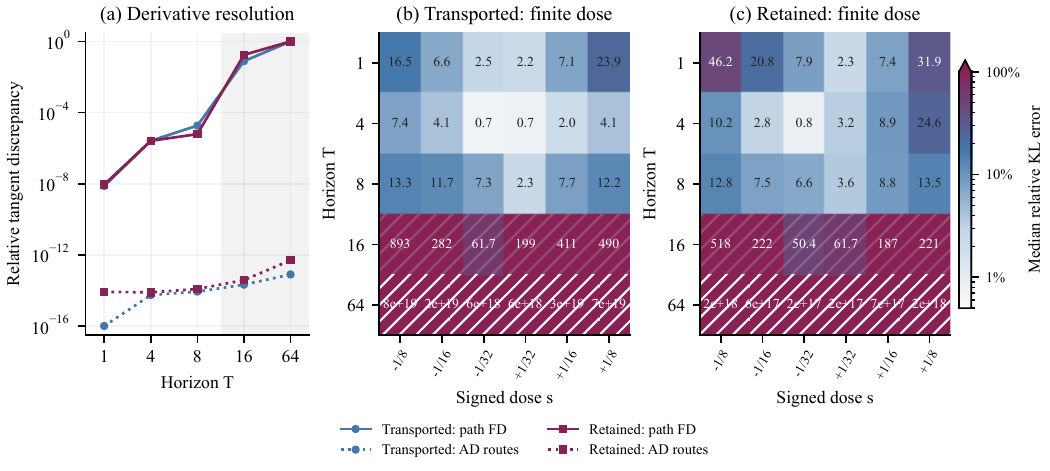}
\caption{Derivative resolution and finite-dose prediction across horizons. This cohort uses a diagnostic run at step 500, direction 93001, and four probe windows. (a) Direct AD versus actual-path centered FD at $h=10^{-6}$ (solid) and versus explicit forcing-plus-memory AD (dotted); zero discrepancy is drawn at $10^{-16}$. (b,c) Median relative KL error over four windows, in \%, at each signed dose and horizon. Colors saturate at $100\%$, while printed values remain uncapped. Hatching marks $T=16,64$, where the path derivative is unresolved in the scanned step sizes. AD predictions are independent of the FD step.}
\label{fig:v9-range}
\end{figure}
\FloatBarrier

\section{Related Work and Discussion}
	\label{app:related}\label{sec:related}
	\subsection{Related work}
	
	\paragraph{Parameter symmetries and balancing.}
	Path-SGD studies the consequences of rescaling-equivalent representations and designs a rescaling-invariant update \citep{neyshabur2015path}. Balancedness identities and their broken conservation laws under discrete updates, momentum, and decay are developed by \citet{du2018balanced} and \citet{kunin2021mechanics}; function-preserving weight balancing is studied by \citet{saul2023weight}. The SwiGLU reciprocal symmetry used here is explicitly given in DDC \citep[Appendix A.6]{shirodkar2026ddc}. Soft gauge fixing instead penalizes redundant scale coordinates \citep{terin2026soft}. These results provide the basis for the interventions studied here \citep[see also][]{dinh2017sharp,neyshabur2016data}.
	
\paragraph{Relation to state-aware teleportation.}
\citet{zhao2024improving} compare transforming parameters and momentum, transforming parameters alone, and resetting momentum. Their experiments evaluate optimization after a selected teleportation. Libra instead fixes the treatment at a populated checkpoint and compares the analogous transported and retained states, with the covector map of Eq.~\eqref{eq:state-map}, to separate the transported recurrence, the update commutator, its observable projection, and the paired continuation.

	\paragraph{Symmetry-compatible optimizers.}
	DDC explicitly distinguishes Muon's rotation-compatible polar map from its incompatibility with per-channel scaling. Intrinsic Muon studies representative dependence for factor-wise spectral updates on low-rank quotient manifolds \citep{li2026intrinsic}. The SwiGLU analysis of \citet{lau2026symmetry} studies intermediate-neuron permutations, a discrete symmetry complementary to the continuous reciprocal action used here. SIB uses function-preserving reparameterization before supervised fine-tuning \citep{catalantatjer2026sib}. Libra measures a specified optimizer with unchanged-rule branches and isolates mechanisms with compensated and canonicalized controls.
	
\paragraph{Which implementation changes enter Libra.}
The finite NS polynomial and its normalization/precision choices specify the matrix map $\mathcal A$ \citep{jordan2024muon}; the scalable Muon implementation adds matrix-size update scaling and an auxiliary Adam parameter group \citep{liu2025muon}. Fixed size factors enter $\gamma$ or the block learning rates, while auxiliary history belongs to $S$ and must be propagated. Alternative update spectra \citep{shumaylov2026special} change the output amplitudes and hence the finite-map derivative; Intrinsic Muon \citep{li2026intrinsic} changes the geometric setting and representative handling. Libra tests a chosen state action and complete update map rather than transferring an exact-polar derivative unchanged to each variant. A changed state definition requires its own $\rho_s$, and changed normalization or quantized arithmetic requires its own branch or finite-precision checks.

	\paragraph{Sensitivity and matrix calculus.}
	Differentiating an optimizer through time is standard in hyperparameter optimization \citep{maclaurin2015reversible,franceschi2017forward,franceschi2018bilevel}. Flow commutation and Lie brackets already appear in the teleportation analysis of \citet[Section 3.3]{zhao2024improving}. The Fr\'echet derivative of the polar decomposition, including its Sylvester-equation representation, is classical \citep{kenney1991polar,gawlik2016polar}. We specialize these tools to gauge interventions and derive an observable response and a scale-compensated spectral identity. Recent comparisons of alternative update spectra also caution against identifying a particular spectral construction with a performance benefit \citep{shumaylov2026special}. Libra uses the local predictive readout to connect update geometry to the observed response.
\subsection{Discussion}
\label{app:discussion}
Separating scale homogeneity, matrix response, full-state propagation, and observable projection changes how Muon's response to reparameterization should be read. Uniform-scale behavior alone cannot identify a polar-specific mechanism, and finite NS can change vector response as well as spectral amplitudes under heterogeneous scaling. The predictive importance of this discrepancy also depends on state propagation and observable projection: the component experiment suppresses some matrix directions while retaining substantial amplitude and off-diagonal effects. Optimizer history is part of this dynamical description, since memory can reinforce or cancel forcing in prediction space.

These conclusions concern a specified control trajectory, history convention, probe set, and implemented rule. Independent predictive confirmation covers one and four steps on three held-out independent runs in the 106.57M SwiGLU setting; longer-horizon path checks leave derivatives unresolved and finite-dose predictions fail. Exact-polar analysis assumes full rank, finite NS uses a fixed normalization branch, and auxiliary Adam follows the directional convention in Appendix~\ref{app:supp-scope}. Within this local scope, Libra connects update geometry to functional response without treating matrix energy as predictive importance.

Recent studies have clarified several important aspects of Muon. The original optimizer and subsequent large language model studies establish the practical role of momentum orthogonalization and its scalability \citep{jordan2024muon,liu2025muon}. Convergence analyses characterize stationarity guarantees, finite Newton--Schulz approximation error, and failure regimes \citep{kim2026muonns,do2026muon}. The symmetry-compatible optimizer principle derives update rules whose equivariance matches the symmetry of each parameter block \citep{lau2026symmetry}. Symmetry teleportation studies how function-preserving transformations can alter optimization trajectories \citep{zhao2022teleportation,zhao2024improving}. Complementary analyses examine the quadratic behavior of polar updates and the role of optimizer memory \citep{shulgin2026quadratic,hu2026memory}. These works provide complementary ingredients, while their combination leaves the intervention dose, optimizer-state convention, control continuation, and predictive observable unspecified.

Libra starts from a different estimand. Given a populated checkpoint state $S_0$, a function-preserving intervention direction $q$, a fixed continuation, and an observable $z$, we study the local response
\begin{equation}
\mathcal{R}_{q,T}^{z}
=
\left.
\frac{\partial}{\partial s}
z\!\left(\widehat{S}_T(s)\right)
\right|_{s=0},
\end{equation}
where $\widehat{S}_T(s)$ is the parameter--optimizer state reached after applying an intervention of dose $s$ and following the same continuation for $T$ steps. The intervention preserves the current network function, so the response isolates how representation changes affect subsequent dynamics and predictions. The optimizer state is part of the dynamical state because its treatment changes the initial tangent even when the current logits remain identical.

This estimand determines the design of Libra. We construct paired branches under reciprocal channel scaling and explicitly distinguish transported from retained optimizer history. We remove the shared response predicted by update homogeneity before analyzing heterogeneous scaling. We then decompose the derivative gap between exact-polar and finite Newton--Schulz updates into normal, amplitude, and off-diagonal components. Each component is converted into an original-rule update defect and propagated through the complete parameter--optimizer state along a matched control trajectory. Finally, the propagated tangent is projected through the network Jacobian and predictive Fisher or loss-gradient readouts to obtain local logit, KL, and signed-loss responses. The method therefore follows from the target response quantity rather than assembling independent matrix and optimizer analyses.

The distinction determines the boundary of the contribution. Convergence results describe optimization error and stationarity. Equivariance principles describe admissible update transformations. Teleportation studies trajectory modification under parameter symmetries. Quadratic analyses explain polar-update geometry under specialized objectives. Memory models describe how momentum history affects optimizer behavior. Libra connects these mechanisms under a paired, function-preserving intervention and evaluates their consequences at the observable level. In particular, it separates the initial history mismatch from the forcing induced by update non-equivariance, then measures how their effects reinforce or cancel after state propagation. A matrix-level defect norm, an equivariance condition, a convergence rate, or a memory model alone leaves this state-resolved predictive response undefined.

Libra consequently contributes a local analysis framework for representation-dependent optimization dynamics. Muon serves as an analytically rich case study because its polar and finite Newton--Schulz maps expose distinct geometric responses. The main experiments use SwiGLU language models, while the appendix evaluates GEGLU and additional Muon variants.

\paragraph{Relevance to visual learning.}
Although our primary experiments use language models, the questions studied by Libra are not specific to language modeling. They concern how parameter symmetries, optimizer geometry, and optimization history jointly determine the evolution of a neural network's predictions. These mechanisms are also relevant to visual architectures, particularly vision transformers and other networks with structured matrix-valued transformations and function-preserving parameter redundancies. In such models, equivalent parameter representations can induce different optimization trajectories, while matrix-level update discrepancies need not translate proportionally into changes in classification scores or other task outputs. Libra provides a theoretical and computational framework for analyzing this gap: full-state sensitivity propagates representation-dependent perturbations through the optimizer dynamics, while Jacobian and Fisher projections quantify their effects on task-level predictions. This perspective connects optimization geometry with statistical learning through the local sensitivity of predictive functions, and provides a basis for studying optimizer behavior, representation dependence, and prediction stability in visual learning systems. Our cross-architecture checks with SwiGLU and GEGLU further support the relevance of the underlying analysis beyond a single gated-network implementation, although a systematic evaluation on vision benchmarks remains an important direction for future work.

The resulting claims concern the tested local and short-horizon responses, with the analysis identifying when matrix-level differences survive observable projection and when optimizer history changes their predictive effect. More broadly, Libra offers a framework for studying how representation symmetries and optimizer dynamics shape predictive sensitivity in neural networks, providing a theoretical perspective that extends to optimization and statistical learning in vision.